\PassOptionsToPackage{unicode}{hyperref}
\PassOptionsToPackage{hyphens}{url}
\PassOptionsToPackage{dvipsnames,svgnames,x11names}{xcolor}
\documentclass[12pt]{article}

\usepackage{amsmath,amssymb,amsthm}
\usepackage{needspace}
\usepackage{threeparttable}
\usepackage{mathtools}
\usepackage{iftex}
\ifPDFTeX
  \usepackage[T1]{fontenc}
  \usepackage[utf8]{inputenc}
  \usepackage{textcomp}
\else
  \usepackage{unicode-math}
  \defaultfontfeatures{Scale=MatchLowercase}
  \defaultfontfeatures[\rmfamily]{Ligatures=TeX,Scale=1}
\fi
\usepackage{lmodern}

\IfFileExists{upquote.sty}{\usepackage{upquote}}{}
\IfFileExists{microtype.sty}{%
  \usepackage[]{microtype}
  \UseMicrotypeSet[protrusion]{basicmath}
}{}

\makeatletter
\@ifundefined{KOMAClassName}{%
  \IfFileExists{parskip.sty}{%
    \usepackage{parskip}
  }{%
    \setlength{\parindent}{0pt}
    \setlength{\parskip}{6pt plus 2pt minus 1pt}}
}{%
  \KOMAoptions{parskip=half}}
\makeatother

\usepackage{xcolor}

\DeclareRobustCommand{\cblue}[1]{\textcolor{black}{#1}}
\DeclareRobustCommand{\ccblue}[1]{\textcolor{black}{#1}}
\DeclareRobustCommand{\cccblue}[1]{\textcolor{blue}{#1}}
\newcommand{\factoridx}[1]{{\scriptscriptstyle #1}}

\colorlet{blue}{black}
\colorlet{Blue}{black}
\colorlet{red}{black}

\usepackage[normalem]{ulem}
\usepackage{cancel}

\makeatletter
\ifx\paragraph\undefined\else
  \let\oldparagraph\paragraph
  \renewcommand{\paragraph}{%
    \@ifstar
      \xxxParagraphStar
      \xxxParagraphNoStar
  }
  \newcommand{\xxxParagraphStar}[1]{\oldparagraph*{#1}\mbox{}}
  \newcommand{\xxxParagraphNoStar}[1]{\oldparagraph{#1}\mbox{}}
\fi
\ifx\subparagraph\undefined\else
  \let\oldsubparagraph\subparagraph
  \renewcommand{\subparagraph}{%
    \@ifstar
      \xxxSubParagraphStar
      \xxxSubParagraphNoStar
  }
  \newcommand{\xxxSubParagraphStar}[1]{\oldsubparagraph*{#1}\mbox{}}
  \newcommand{\xxxSubParagraphNoStar}[1]{\oldsubparagraph{#1}\mbox{}}
\fi
\makeatother

\usepackage{longtable,booktabs,array}
\usepackage{calc}
\usepackage{etoolbox}
\makeatletter
\patchcmd\longtable{\par}{\if@noskipsec\mbox{}\fi\par}{}{}
\makeatother
\IfFileExists{footnotehyper.sty}{\usepackage{footnotehyper}}{\usepackage{footnote}}
\makesavenoteenv{longtable}
\usepackage{graphicx}
\graphicspath{{../}}
\makeatletter
\def\maxwidth{\ifdim\Gin@nat@width>\linewidth\linewidth\else\Gin@nat@width\fi}
\def\maxheight{\ifdim\Gin@nat@height>\textheight\textheight\else\Gin@nat@height\fi}
\makeatother
\setkeys{Gin}{width=\maxwidth,height=\maxheight,keepaspectratio}
\makeatletter
\def\fps@figure{htbp}
\makeatother

\makeatletter
\@ifpackageloaded{caption}{}{\usepackage{caption}}
\AtBeginDocument{%
\ifdefined\contentsname
  \renewcommand*\contentsname{Table of contents}
\else
  \newcommand\contentsname{Table of contents}
\fi
\ifdefined\listfigurename
  \renewcommand*\listfigurename{List of Figures}
\else
  \newcommand\listfigurename{List of Figures}
\fi
\ifdefined\listtablename
  \renewcommand*\listtablename{List of Tables}
\else
  \newcommand\listtablename{List of Tables}
\fi
\ifdefined\figurename
  \renewcommand*\figurename{Figure}
\else
  \newcommand\figurename{Figure}
\fi
\ifdefined\tablename
  \renewcommand*\tablename{Table}
\else
  \newcommand\tablename{Table}
\fi
}
\@ifpackageloaded{float}{}{\usepackage{float}}
\floatstyle{ruled}
\@ifundefined{c@chapter}{\newfloat{codelisting}{h}{lop}}{\newfloat{codelisting}{h}{lop}[chapter]}
\floatname{codelisting}{Listing}

\makeatother

\makeatletter
\@ifpackageloaded{caption}{}{\usepackage{caption}}
\@ifpackageloaded{subcaption}{}{\usepackage{subcaption}}
\makeatother
\usepackage{bbm}        
\usepackage{multirow}   
\usepackage{makecell}   
\usepackage{tabularx}   
\usepackage{lscape}     
\usepackage{algorithm}
\usepackage{algpseudocode}
\usepackage[many]{tcolorbox}

\newtcolorbox{breakablealgorithm}[3][]{
    enhanced,
    breakable,
    blanker,
    boxsep=0pt,
    left=0pt,
    right=0pt,
    top=0pt,
    bottom=0pt,
    before upper={%
      \refstepcounter{algorithm}%
      \label{#3}%
      \addcontentsline{loa}{algorithm}{\protect\numberline{\thealgorithm}{#2}}%
      \hrule height 0.8pt depth 0pt\kern2pt
      \noindent\textbf{Algorithm~\thealgorithm}\ #2\par
      \kern2pt\hrule\kern2pt
    },
    after upper={\kern2pt\hrule},
    #1
}

\ifLuaTeX
  \usepackage{selnolig}
\fi

\theoremstyle{plain}

\newtheorem{theorem}{Theorem}[section]
\newtheorem{lemma}[theorem]{Lemma}

\theoremstyle{plain}
\newtheorem{definition}[theorem]{Definition}
\newtheorem{assumption}{Condition}
\newtheorem{proposition}[theorem]{Proposition}
\newtheorem{corollary}[theorem]{Corollary}

\newtheorem{remark}{Remark}
\newtheorem{example}[theorem]{Example}

\def\i[#1]{\textit{#1}}
\def\b[#1]{\textbf{#1}}

\def\cA{{\cal A}}
\def\hA{\widehat{A}}

\def\bb{{\boldsymbol b}}

\def\hB{\widehat{B}}

\def\BS{B^{\mathrm{S}}}

\def\hC{{\widehat C}}

\def\cD{{\cal D}}
\def\hD{\widehat{D}}

\def\be{{\boldsymbol e}}

\def\cE{{\cal E}}
\def\hE{\widehat{E}}

\def\bff{{\boldsymbol f}}
\def\hbf{\hat{{\boldsymbol f}}}

\def\cF{{\cal F}}
\def\mbF{\mathbf{F}}

\def\hg{{\hat{g}}}

\def\cG{{\cal G}}

\def\hh{\hat{h}}

\def\cH{{\cal H}}

\def\hH{\widehat{H}}

\def\mbI{\mathbf{I}}
\def\rI{\mathrm{I}}

\def\hL{\widehat{L}}

\def\hm{\hat{m}}

\def\hM{\widehat{M}}
\def\cN{{\cal N}}

\def\rP{\mathrm P}
\def\hP{\widehat P}

\def\hQ{\widehat{Q}}
\def\bfr{{\boldsymbol r}}

\def\hr{\hat{r}}

\def\bR{\mathbb{R}}
\def\hR{\widehat{R}}
\def\cR{\mathcal{R}}

\def\bs{{\boldsymbol s}}
\def\hs{\widehat{ s}}
\def\cS{{\mathcal S}}

\def\hs{\hat{s}}

\def\hS{\widehat{S}}

\def\rS{\mathrm{S}}

\def\bu{{\boldsymbol u}}

\def\mbU{\mathbf{U}}

\def\rU{\mathrm{U}}
\def\bv{{\boldsymbol v}}

\def\hV{{\widehat{V}}}

\def\bx{{\boldsymbol{x}}}

\def\bz{{\boldsymbol z}}

\def\mbX{\mathbf{X}}

\def\bz{\boldsymbol{z}}

\def\hbz{\hat{\boldsymbol z}}

\def\sig{\mathrm{sig}}
\def\op{\mathrm{op}}
\def\raw{\mathrm{raw}}

\def\hF{\hat{F}}

\def\bbeta{\boldsymbol \beta}
\def\hbbeta{\hat{\boldsymbol \beta}}

\def\hGamma{\widehat{\Gamma}}

\def\hLambda{\widehat{\Lambda}}
\def\hlambda{\hat{\lambda}}

\def\hOmega{\widehat{\Omega}}

\def\hSigma{\widehat{\Sigma}}

\def\tr{\mathrm{tr}}

\def\col{\operatorname{col}}

\def\type1{\mbox{Type-\uppercase\expandafter{\romannumeral1}}}

\DeclareMathOperator{\E}{\mathbb{E}}
\DeclareMathOperator{\Var}{\mbox{Var}}

\providecommand{\abs}[1]{\left\lvert#1\right\rvert}
\providecommand{\norm}[1]{\left\lVert#1\right\rVert}

\def\argmin{\mathop{\rm argmin}}

\renewcommand{\BS}{B^{\factoridx{\mathrm{S}}}}

\usepackage[]{natbib}
\usepackage{bibunits}
\defaultbibliographystyle{abbrvnat}
\defaultbibliography{citation}

\IfFileExists{xurl.sty}{\usepackage{xurl}}{}
\usepackage{hyperref}
\usepackage{bookmark}

\hypersetup{
    pdftitle={Anchor-Based Factor Alignment for Transfer Learning with Heterogeneous Covariates},
  pdfauthor={Yuwen Long, Yin Xia},
  pdfkeywords={Deep ReLU networks; Factor augmented regression; Minimax rates; Multi-source factor models; Representation transfer learning},
  colorlinks=true,
  linkcolor={black},
  filecolor={black},
  citecolor={black},
  urlcolor={black},
  pdfcreator={LaTeX}
}

\newcommand{\anon}{1}

\newcommand{\spacingset}[1]{\renewcommand{\baselinestretch}{#1}\small\normalsize}

\begin{document}

\spacingset{1}


\title{\bfseries Anchor-Based Factor Alignment for Transfer Learning with Heterogeneous Covariates}
\if1\anon
  \author{Yuwen Long \and Yin Xia}
\else
  \author{}
\fi
\date{}
\maketitle

\begin{bibunit}[abbrvnat]

\begin{abstract}
We study transfer learning under multi-source factor models in which high-dimensional covariates may differ in both dimension and meaning across datasets. Although the underlying factors may share a common coordinate system, their separately estimated counterparts generally do not, which can hinder the learning of a shared nonlinear representation. We propose \textbf{A}nchor-based \textbf{F}actor \textbf{A}lignment for \textbf{T}ransfer \textbf{L}earning (AFA-TL). Using anchor features whose loadings are approximately shared across datasets, we align factors estimated by principal component analysis while correcting sparse loading deviations. We then use deep ReLU networks to learn a shared nonlinear representation from the aligned source factors and combine it with the aligned target factors to predict responses when target labels are scarce. We establish uniform bounds on alignment error relative to a common invertible transformation and show that unaligned factors can incur persistent approximation error within the shared representation model, even with unlimited source labels. Under source diversity and distributional coverage conditions, we derive non-asymptotic bounds on target prediction error and obtain explicit convergence rates under hierarchical composition regularity. These rates identify conditions under which source data yield a better convergence bound than target-only learning. We further establish matching minimax bounds up to logarithmic factors in a shared-signal model. Simulations demonstrate improvements in factor alignment and target prediction, while an application to the Communities and Crime data illustrates the benefits of AFA-TL with limited target labels.
\end{abstract}

\noindent%

\vfill

\spacingset{1.2} 


\section{Introduction}

\subsection{Motivation}
\label{sec:motivation}
  Humans can recognize common structure across seemingly different examples and use this knowledge to solve new problems \citep{gick1983schema,gentner2003learning}. Transfer learning follows a similar principle by using shared structure across datasets to improve prediction in a target dataset. However, the observed variables may differ across datasets, making this shared structure \ccblue{hard} to identify directly. For example, the \cccblue{economic} indicators collected and reported by different countries can vary in availability, definition, and construction \citep{marcellino2003macroeconomic}, yet studies of international business cycles have found that these indicators can reflect common latent sources of economic variation \citep{kose2003international}. We therefore study transfer learning under multi-source factor models with heterogeneous loadings, allowing the observed covariates to differ in both dimension and meaning across datasets.
  
  Specifically, suppose we observe $K$ source datasets $\cD_k=\{(\bx^{\factoridx{k}}_i, y^{\factoridx{k}}_i)\}_{i=1}^{n_k}$ for $k=1,\ldots,K$, each containing a sufficiently large sample. Here, $\bx^{\factoridx{k}}_i\in\bR^{p_k}$ is a $p_k$-dimensional covariate vector, $y^{\factoridx{k}}_i\in\bR$ is a response variable, and $n_k$ is the number of observations in that dataset. Throughout this paper, we omit the subscript $i$ when referring to a generic observation. Independent new observations carry the subscript $\mathrm{new}$, while observed samples retain the index $i$. We assume that the data are generated by the following factor models:
  \begin{equation}
  \label{source DGP}
    \bx^{\factoridx{k}} = B^{\factoridx{k}} \bff^{\factoridx{k}} + \bu^{\factoridx{k}}, \quad y^{\factoridx{k}}=\bbeta_k^\top g(\bff^{\factoridx{k}})+\epsilon^{\factoridx{k}},\qquad k=1,\ldots,K,
  \end{equation}
  where $B^{\factoridx{k}}$ is a $p_k\times r$ factor loading matrix, $\bff^{\factoridx{k}}\in\bR^r$ is a latent factor vector, $\bu^{\factoridx{k}}\in\bR^{p_k}$ is an idiosyncratic noise vector, $g(\cdot): \bR^r\to \bR^d$ is an unknown shared representation function, $\bbeta_k\in\bR^d$ is a source-specific regression coefficient vector, and $\epsilon^{\factoridx{k}}$ is a random noise term. Our goal is to learn the shared representation $g(\cdot)$ from source datasets with abundant observations and transfer this representation to a target dataset $\cD_0=\{(\bx^{\factoridx{0}}_i, y^{\factoridx{0}}_i)\}_{i=1}^{n_0}$ with a limited sample size. The target data follow the model
  \begin{equation}
  \label{target DGP}
    \bx^{\factoridx{0}} = B^{\factoridx{0}} \bff^{\factoridx{0}} + \bu^{\factoridx{0}}, \quad y^{\factoridx{0}}=h(\bff^{\factoridx{0}}, g(\bff^{\factoridx{0}}))+\epsilon^{\factoridx{0}},
  \end{equation}
  where $B^{\factoridx{0}}$ is a $p_0\times r$ factor loading matrix, $\bff^{\factoridx{0}}\in\bR^r$ is a latent factor vector, $\bu^{\factoridx{0}}\in\bR^{p_0}$ is an idiosyncratic noise vector, and $h(\cdot): \bR^{r+d}\to \bR$ is an unknown target regression function. The function $h$ may depend on both the factors and the shared nonlinear representation \citep{chai2026fine}. In particular, when $h(\bff^{\factoridx{0}}, g(\bff^{\factoridx{0}})) = \bbeta_0^\top g(\bff^{\factoridx{0}})$, the target response is a linear combination of the shared representation, which recovers representation transfer with a linear target head \citep{he2024representation,jiao2024deep}. In our model, the factors $\bff^{\factoridx{k}}$ are unobserved and may have different distributions across datasets. We assume that they are measured in the same \textbf{coordinate system}, so that the factor coordinates have the same interpretation across datasets, as discussed in Section~\ref{sec:shared-loadings}. In the economic example above, the common latent sources of economic variation define this shared coordinate system. The observed covariates $\bx^{\factoridx{k}}$ may differ in both dimension and meaning across datasets while measuring factors in this common coordinate system. This flexibility broadens the range of practical applications and extends earlier work on transfer learning under factor models with identical covariate dimensions \citep{he2024representation,chai2026fine,gu2026unveiling}.

  A central challenge is to align estimates of the factors $\bff^{\factoridx{k}}$ across datasets. For any $r\times r$ invertible matrix $H^{\factoridx{k}}$, we have $B^{\factoridx{k}}\bff^{\factoridx{k}}=B^{\factoridx{k}} H^{\factoridx{k}}(H^{\factoridx{k}})^{-1}\bff^{\factoridx{k}}$. Principal component analysis (PCA) recovers factors up to dataset-specific invertible transformations. Thus, separately estimated factors $\hat{\bff}^{\factoridx{k}}$ may lie in different coordinate systems, making it difficult to estimate the shared representation $g(\cdot)$. We therefore study when these factor estimates can be aligned and develop a method for doing so. Returning to the economic example, countries often report common or similar indicators, such as GDP and inflation, whose relationships with latent factors may be approximately shared. \cccblue{This motivates us to} assume approximately shared factor loadings for a subset of covariates, called \textbf{anchor features} (Section~\ref{sec:shared-loadings}). Informally, the anchor features have factor loadings $\BS+\Delta^{\factoridx{k}}$ in dataset $k$, where $\BS$ is a shared loading component and $\Delta^{\factoridx{k}}$ is the dataset-specific deviation.

  We focus on three questions: when and how can separately estimated factors be aligned, how can the aligned factors be used to learn a shared representation for transfer learning, and how can the statistical gains from alignment be quantified? We address these questions through \textbf{A}nchor-based \textbf{F}actor \textbf{A}lignment for \textbf{T}ransfer \textbf{L}earning (\textbf{AFA-TL}), which aligns factors across datasets, learns a shared representation from the sources, and transfers it to the target with theoretical guarantees.

\subsection{Related work}

\begingroup
\widowpenalty=10000
  The questions raised above connect our work to factor estimation, alignment across data sources, and transfer learning \cccblue{with deep ReLU networks}. Factor models provide a tractable structure for high-dimensional data by expressing dependence among covariates and their association with responses through typically unobserved factors. The literature ranges from linear factor models \citep{bai2003inferential,HallinLiska2007} to factor-augmented regression \citep{stock2002forecasting,bai2008forecasting,fan2017sufficient,fan2024factor}. These papers study factor estimation or factor-augmented prediction within a single data source. However, when factors are estimated separately across heterogeneous sources, their coordinates need not agree.\par
\endgroup

  This coordinate ambiguity motivates the study of factor estimation and alignment across multiple sources. When different covariates are measured on the same individuals, the spaces spanned by their factor vectors can be compared across data blocks. JIVE uses this correspondence to separate variation shared across data types from variation specific to each type \citep{lock2013jive}, and AJIVE estimates the shared factor space by comparing the angles between the factor spaces of different data blocks \citep{feng2018ajive}. When studies sample different individuals, their common variables can provide the link. In low-rank positive semidefinite matrix completion, \citet{bishop2014completion} and \citet{zhou2023multisource} use the rows shared by two observed blocks to estimate an orthogonal transformation between their local factorizations. \citet{zheng2026chain} compose such transformations along a chain of overlapping blocks to estimate entries for pairs of entities that were never observed together. Multiple-group factor analysis alignment \citep{asparouhov2014alignment} estimates group-specific factor means and variances from common indicators under approximate measurement invariance. In contrast, we study nonlinear prediction transfer across datasets with different individuals and heterogeneous covariate panels, using factor alignment that accommodates loading differences in shared covariates.

  Our work also relates closely to transfer learning. Transfer learning uses information from source datasets that share structure with a target dataset to improve target estimation and prediction \citep{torrey2010transfer,lu2015transfer}. Established methods cover high-dimensional (generalized) linear models \citep{bastani2021predicting,li2022transfer,cai2022individual,tian2023transfer,liu2024unified}, nonparametric classification \citep{cai2021transfer}, Gaussian graphical models \citep{li2023transfer}, survival prediction \citep{bellot2019boosting}, functional classification \citep{qin2025adaptive}, and representation transfer learning with neural networks \citep{jiao2024deep,he2024representation}. Transfer learning in factor-augmented regression is particularly relevant to our setting. \citet{fu2025transfer} use sources with similar idiosyncratic regression coefficients to estimate the target coefficients through a classical transferring-and-debiasing procedure. \citet{chai2026fine} build on the FAST method \citep{fan2024factor} and propose a fine-tuning framework for the downstream target transfer task. \citet{gu2026unveiling} estimate the shared loading space of the invariant factors and use auxiliary labels to align the prediction-invariant components of the heterogeneous factors. These three factor-regression formulations assume a common covariate dimension and a common set of observed covariate coordinates across domains, limiting their applicability when the observed covariates differ across datasets.

  Deep ReLU networks provide flexible and expressive nonparametric estimators for representation transfer learning \citep{jiao2024deep,he2024representation}. \citet{Schmidt2020, kohler2021,fan2024factor,chai2026fine} establish rates for deep networks that circumvent the curse of dimensionality under hierarchical composition assumptions. \cblue{We extend these results to heterogeneous factor models,} accounting for coordinate misalignment and factor-estimation error throughout source representation learning and target prediction.

\subsection{Method and contribution}

  To address these challenges, we propose AFA-TL, which combines anchor-based factor alignment with nonlinear representation transfer. We first estimate local PCA factors using all observed covariates, then align them using approximately shared anchor loadings while correcting sparse deviations relative to a reference source. We jointly learn a shared nonlinear representation and source-specific regression coefficients from the aligned source factors using deep ReLU networks. We then freeze the representation and fit the target regression using both the aligned target factors and the learned representation. The following contributions provide theoretical guarantees for this procedure and quantify the benefits of alignment.

  \textbf{Factor alignment with heterogeneous covariates.} Our \textbf{A}nchor-based \textbf{F}actor \textbf{A}lignment (\textbf{AFA}) procedure uses covariates alone to recover source and target factors up to a single well-conditioned invertible transformation $T$, despite heterogeneous covariate panels and sparse deviations in anchor loadings. We establish uniform error bounds that quantify the effects of local factor estimation, reference estimation, and loading deviations (Theorem~\ref{thm:uniform-alignment}).

  \textbf{Approximation error caused by misalignment.} We show that factor misalignment can create a nonvanishing approximation error, even when local PCA recovers each factor exactly up to scale. Under a common law for the local coordinates, we characterize the minimum approximation error for $d$ shared features with linear heads exactly as the tail sum of the eigenvalues of the normalized Gram matrix of the source regression functions (Proposition~\ref{prop:unaligned-positive-gap}). For fixed $d$, this error can persist with unlimited source labels, so more data alone may not \cccblue{improve approximation}. \cccblue{In contrast, alignment} removes this obstacle for the ideal factors\cccblue{. Our source prediction bound further} quantifies the remaining alignment, approximation, estimation, and optimization errors (Proposition~\ref{prop:source-prediction-oracle}).

  \textbf{Prediction gains and minimax optimality.} We identify when source data improve the convergence bound for target prediction. Under source diversity and coverage of the target factor distribution, our bounds separate the contributions of source representation learning, target regression, and factor alignment, and show when transfer yields a faster bound than target-only learning (Theorem~\ref{thm:downstream-rates}). In a shared-signal subclass, we further establish matching upper and lower bounds and show that our estimator attains the minimax rate $(n_{\factoridx{\mathrm S}}+n_0)^{-\alpha}+n_0^{-1}$ up to logarithmic factors under the stated sample-size conditions and bounds on alignment and optimization remainders (Theorem~\ref{thm:transfer-minimax}). This characterizes both the attainable gains from transfer and the limits on target prediction accuracy in this subclass.

\subsection{Outline and notation}
  Sections~\ref{sec:shared-loadings}--\ref{sec:methodology} present the model and AFA-TL, and Sections~\ref{sec:anchor-theory}--\ref{sec:theory-for-transfer-learning} develop the theory. Sections~\ref{sec:simulation}--\ref{sec: real data} report simulations and the real data application, followed by a discussion in Section~\ref{sec: discussin}. Proofs, additional results, and implementation details are provided in the Supplementary Material.

  We use the following notation throughout the paper. For $a(n)$ and $b(n)$, we use $a(n)\lesssim b(n)$, $b(n)\gtrsim a(n)$ or $a(n)=O(b(n))$ if there exists a constant $C>0$ independent of $n$ such that $a(n)\leq Cb(n)$. We use $a(n)\asymp b(n)$ if $a(n)\lesssim b(n)$ and $a(n)\gtrsim b(n)$. For a vector $\bx = (x_1,\cdots,x_p)\in \bR^p$, write $\norm{\bx}_2 = \sqrt{\sum_i x_i^2}$ for its $\ell_2$ norm and $\norm{\bx}_\infty=\max_i |x_i|$ for its infinity norm. For a matrix $B=(B_{ij}) \in \bR^{m\times n}$, let $B_{i,\cdot}$, $B_{\cdot,j}$ and $B_{1:b, \cdot}$ denote its $i$th row, $j$th column and the first $b$ rows, respectively. Define $\norm{B}_{\max}=\max_{i,j}\abs{B_{ij}}$, $\norm{B}_{2,\infty} = \max_i \norm{B_{i,\cdot}}_2$, and $\norm{B}_{2,1}=\sum_i \norm{B_{i,\cdot}}_2$ as its max norm, maximum row $\ell_2$ norm, and rowwise mixed $\ell_{2,1}$ norm, respectively. Write $\norm{B}_{\op}$ for its spectral norm induced by the $\ell_2$ vector norm and $\norm{B}_F$ for its Frobenius norm. We use $\sigma_{\min}(B)$, $\sigma_{\max}(B)$, $\lambda_{\min}(B)$, and $\lambda_{\max}(B)$ to denote its smallest and largest singular values and its smallest and largest eigenvalues, respectively.

\section{Model}
\label{sec:shared-loadings}
  Recall the data-generating processes \eqref{source DGP} and \eqref{target DGP}. \ccblue{Our} goal is to estimate the target regression signal $m_0(\bff)=h(\bff,g(\bff))$. \ccblue{The source data provide information about the shared representation $g$.} For a new target observation, $m_0(\bff_{\factoridx{\mathrm{new}}}^{\factoridx{0}})$ is to be predicted from the observed covariates $\bx_{\factoridx{\mathrm{new}}}^{\factoridx{0}}$ using source and target data. 

  \ccblue{We} assume that the factors are expressed in a common coordinate system across datasets, so that each coordinate has the same interpretation. In the economic example above, the common latent sources of economic variation define this shared coordinate system. This system is described by a common orthonormal basis $\{\be_j\}$ of the latent factor space, with $j=1,\ldots,r$. The vector $\bff^{\factoridx{k}}$ contains the coordinates of the underlying latent factor $\tilde{\bff}^{\factoridx{k}}=\sum_{j=1}^rf^{\factoridx{k}}_{j} \be_j$ in this basis, where $f^{\factoridx{k}}_{j}$ is the $j$th element of $\bff^{\factoridx{k}}$.

  To relate these coordinates to the observed covariates, consider temporarily the noiseless case $\bu^{\factoridx{k}}=0$. The loading matrix $B^{\factoridx{k}}$ defines a linear map taking each common basis direction $\be_j$ to the dataset-specific vector $B^{\factoridx{k}}_{\cdot,j}$ in $\col(B^{\factoridx{k}})$. That is, $\bx^{\factoridx{k}} = \sum_{j=1}^r f^{\factoridx{k}}_{j} B_{\cdot,j}^{\factoridx{k}}$. Thus, the same latent direction $\be_j$ may correspond to different loading vectors $B^{\factoridx{k}}_{\cdot,j}$ across datasets.

  To estimate the unobserved factors from the covariates, we use a linear map $H^{\factoridx{k}}\in\bR^{\hat r\times p_k}$ with a common output dimension $\hat r$ across datasets (see Section~\ref{sec:methodology} for its selection). In the noiseless case above, the resulting factor estimate satisfies
  \[
    \hbf^{\factoridx{k}}=H^{\factoridx{k}} \bx^{\factoridx{k}} = \sum_{j=1}^r f^{\factoridx{k}}_{j} H^{\factoridx{k}} B^{\factoridx{k}}_{\cdot,j}.
  \]
  To align the estimates, we seek maps $H^{\factoridx{k}}$ that express every latent factor direction in the same way across datasets. In the noiseless setting, this requires
  \begin{equation}
    \label{aligned requirement}
    H^{\factoridx{k}} B^{\factoridx{k}} = T, \qquad  k=0,1,\cdots,K,
  \end{equation}
  where $T$ is a $\hat{r}\times r$ matrix common to all datasets. Then $\hbf^{\factoridx{k}}=T\bff^{\factoridx{k}}$, so every dataset uses the same transformation of the latent factors. To preserve all factor information, $T$ must have full column rank $r$, requiring $\hat r\geq r$\cccblue{. Particularly, when} $\hat r=r$, $T$ is invertible. These common coordinates allow a representation \cccblue{to be} learned from the sources \cccblue{and} used for target prediction.

  Achieving this goal from observed covariates requires a link across datasets. We obtain this link by assuming that some rows of $B^{\factoridx{k}}$ are approximately shared. This assumption is plausible when a subset of covariates has comparable definitions and similar relationships with the shared latent factors. In the economic example, common indicators such as GDP and inflation may provide such anchors, with loading deviations accommodating country-specific differences. We assume that a set of $q$ anchor variables and their correspondence across datasets are given. Without loss of generality, the anchor variables correspond to the first $q$ rows of $B^{\factoridx{k}}$. Formally, for every $k=0,1,\cdots,K$, the first $q$ rows of $B^{\factoridx{k}}$ are \textbf{approximately shared} across datasets in the sense that
  \begin{equation}
    B^{\factoridx{k}}_{1:q,\cdot}=\BS+\Delta^{\factoridx{k}},
    \label{eq:approximately-shared-loadings}
  \end{equation}
  where $r\leq q\leq \min_k{p_k}$. Thus, the factor loadings of the $q$ anchor features consist of a shared loading component $\BS\in\bR^{q\times r}$ and a dataset-specific deviation $\Delta_k$. We refer to this condition as the \textbf{approximately shared loading} assumption throughout the paper. We take source dataset $\cD_1$ as the reference and assume $\Delta^{\factoridx{1}}=0$. Designating $\cD_1$ as the reference is a notational convention. In practice, we can choose a reference from the source datasets $\cD_1,\ldots,\cD_K$ according to a user-specified criterion. For example, we may select the source with the most observations and relabel it as dataset $1$. The assumed \cblue{deviation} structure is therefore defined relative to the chosen reference.

\section{Methodology}
\label{sec:methodology}
  We now present AFA-TL in four steps. For each dataset $k=0,1,\ldots,K$, we assume that a covariate-only sample $\cD_{\factoridx{k,\mathrm U}}=\{\bx_{\factoridx{i,\mathrm U}}^{\factoridx{k}}\}_{i=1}^{n_{\factoridx{k,\mathrm U}}}$ is available independently of the labeled sample $\cD_k$ defined in Section~\ref{sec:motivation}. The two samples have the same covariate distribution within that dataset. All factor-estimation and alignment steps use only the covariate-only samples\cblue{, while} the labeled samples are reserved for source representation learning and target regression. \cccblue{We summarize AFA-TL in Algorithm~\ref{alg:afa-tl}.}

\subsection{Step 1: Local PCA estimation}
\label{sec:local-pca}
  We first fit PCA separately on each dataset. Let $\mbX_{\factoridx{\mathrm U}}^{\factoridx{k}}\in\bR^{n_{\factoridx{k,\mathrm U}}\times p_k}$ contain the covariates in $\cD_{\factoridx{k,\mathrm U}}$. Under the mean-zero assumption in Condition~\ref{ass:factor-regularity}(i), we estimate the covariance matrix by $\hSigma_X^{\factoridx{k}}=\mbX_{\factoridx{\mathrm U}}^{\factoridx{k}\top}\mbX_{\factoridx{\mathrm U}}^{\factoridx{k}}/n_{\factoridx{k,\mathrm U}}$. For pre-specified thresholds $a_{r,k}>0$, we estimate the local factor dimensions by eigenvalue thresholding and take their minimum as the common dimension $\hr$:
  \begin{equation}
    \hat r_k=\sum_{j=1}^{p_k}\mathbf 1\!\left\{
      \lambda_j(\hSigma_X^{\factoridx{k}})>p_k a_{r,k}\right\},
    \qquad \hr=\min_{0\leq k\leq K}\hat r_k.
    \label{eq:common-pca-dimension}
  \end{equation}
  \cblue{Throughout this paper}, the eigenvalues are arranged in decreasing order. Sufficient conditions on $a_{r,k}$ for dimension recovery are given in Proposition~\ref{prop:dimension-recovery}.
  
  Each dataset then retains its leading $\hr$ eigenvectors, giving local PCA fits of a common dimension. Write $\hV^{\factoridx{k}}\hLambda^{\factoridx{k}}\hV^{\factoridx{k}\top}$ for the leading rank-$\hr$ spectral approximation, where $\hLambda^{\factoridx{k}}\in\bR^{\hr\times\hr}$ contains the retained eigenvalues and $\hV^{\factoridx{k}}\in\bR^{p_k\times\hr}$ contains the corresponding eigenvectors. Define $\hB^{\factoridx{k}}=\hV^{\factoridx{k}}(\hLambda^{\factoridx{k}})^{1/2}$ and the PCA factor map $\hbf^{\factoridx{k}}(\bx)=(\hLambda^{\factoridx{k}})^{-1/2}\hV^{\factoridx{k}\top}\bx$. This map is fitted using all $p_k$ covariates and then held fixed during downstream learning. In particular, write $\hbf_{\factoridx{i,\mathrm U}}^{\factoridx{k}}=\hbf^{\factoridx{k}}(\bx_{\factoridx{i,\mathrm U}}^{\factoridx{k}})$ and $\hbf_i^{\factoridx{k}}=\hbf^{\factoridx{k}}(\bx_i^{\factoridx{k}})$.

\subsection{Step 2: Anchor transformation estimation}
\label{sec:anchor-transformation-estimation}
  Next, we estimate the anchor transformations in two stages. We first estimate the anchor loadings in local PCA coordinates, and then correct dataset-specific deviations using a row-group penalty based on a reference basis.

\subsubsection{Step 2.1: Anchor loading and reference basis estimation}
\label{sec:anchor-loadings-reference}
  The $q$ anchor variables are observed in all datasets and provide a common reference for the local PCA factors. Their approximately shared loadings link the different local PCA coordinate systems through \cblue{their correspondence}.

  Let $\mbI_p$ denote the $p$-dimensional identity matrix, and let $S^{\factoridx{k}}=(\mathbf I_{q},\mathbf 0)\in\bR^{q\times p_k}$ select the anchor covariates. Define $\mbX_{\factoridx{\mathrm U}}^{\factoridx{k,\rI}}=\mbX_{\factoridx{\mathrm U}}^{\factoridx{k}} S^{\factoridx{k}\top}$. Write $\widehat{\mbF}_{\factoridx{\mathrm U}}^{\factoridx{k}}$ for the matrix whose $i$th row is $(\hbf_{\factoridx{i,\mathrm U}}^{\factoridx{k}})^\top$. By the construction of the local PCA fit, we have $(\widehat{\mbF}_{\factoridx{\mathrm U}}^{\factoridx{k}})^\top\widehat{\mbF}_{\factoridx{\mathrm U}}^{\factoridx{k}}/n_{\factoridx{k,\mathrm U}}=\mathbf I_{\hr}$. We reuse the same covariate-only subset to regress the anchor covariates on the local PCA factors:
  \begin{align}
    \hC^{\factoridx{k}}
      &=\argmin_{C\in\bR^{q\times\hr}}
        \frac{1}{2n_{\factoridx{k,\mathrm U}}}\|\mbX_{\factoridx{\mathrm U}}^{\factoridx{k,\rI}}-\widehat{\mbF}_{\factoridx{\mathrm U}}^{\factoridx{k}} C^\top\|_F^2 \notag\\
      &=\frac{1}{n_{\factoridx{k,\mathrm U}}}\mbX_{\factoridx{\mathrm U}}^{\factoridx{k,\rI}\top}\widehat{\mbF}_{\factoridx{\mathrm U}}^{\factoridx{k}}
        =S^{\factoridx{k}}\hB^{\factoridx{k}},\qquad k=0,1,\ldots,K.
    \label{eq:two-stage-local-regression}
  \end{align}

  Each row of $\hC^{\factoridx{k}}$ describes how the local PCA factors reconstruct one anchor variable. Thus, these matrices express the relationships between the local factors and the $q$ \cblue{observed anchor} variables across datasets.

  To obtain a common reference, we use dataset~1, for which $\Delta^{\factoridx{1}}=0$. At the signal level, an invertible change of factor coordinates changes the loading coefficients but preserves their column space. The reference coefficients $\hC^{\factoridx{1}}$ therefore provide a way to estimate the shared loading space $\operatorname{col}(\BS)$.

  For a pre-specified positive threshold $a_s$, we select the alignment dimension by
  \begin{equation}
    \hat s=\sum_{j=1}^{\min(q,\hr)}\mathbf 1\{
      \sigma_j(\hC^{\factoridx{1}})>\sqrt q\,a_s\}.
    \label{eq:alignment-dimension-selection}
  \end{equation}
  Sufficient conditions on $a_s$ for dimension recovery are given in Proposition~\ref{prop:dimension-recovery}. Let $\hat{\bv}_1^{\factoridx{1}},\cdots,\hat{\bv}_{\hat s}^{\factoridx{1}}$ be the leading left singular vectors of $\hC^{\factoridx{1}}$ and set
  \begin{equation}
    \widehat\Gamma_1
      =(\hat{\bv}_1^{\factoridx{1}},\cdots,\hat{\bv}_{\hat s}^{\factoridx{1}})
      \in\bR^{q\times\hat s},
    \qquad \widehat\Gamma_1^\top\widehat\Gamma_1=\mathbf I_{\hat s}.
    \label{eq:two-stage-reference-basis}
  \end{equation}

  The columns of $\widehat\Gamma_1$ form a common reference basis in the space of the $q$ anchor variables. In \ccblue{the next step}, this basis is used to estimate how each dataset's local factors map to common coordinates while accounting for loading deviations.

\subsubsection{Step 2.2: Correction of loading deviations}
\label{sec:loading-deviation-correction}
  The anchor loadings estimated in the preceding step reflect both differences in local PCA coordinates and dataset-specific loading deviations. This step separates these effects by jointly estimating the alignment transformation and the loading deviations.

  For each $k\neq1$, including the target $k=0$, let $\cblue{M^{\factoridx{k}}_*}\in\bR^{\hat s\times\hr}$ map the local PCA factors to coordinates in the reference basis, and let $\cblue{E_{\Delta,*}^{\factoridx{k}}}\in\bR^{q\times\hr}$ represent loading deviations in the local PCA coordinates. We estimate them by
  \begin{equation}
    (\widehat M^{\factoridx{k}},\widehat E_\Delta^{\factoridx{k}})\in\operatorname*{arg\,min}_{M,E}\left\{
      \frac12\|\hC^{\factoridx{k}}-\widehat\Gamma_1 M-E\|_F^2
      +\lambda_k\|E\|_{2,1}\right\}.
    \label{eq:two-stage-coefficient-objective}
  \end{equation}
  The objective in \eqref{eq:two-stage-coefficient-objective} is similar to the multivariate mean-shift regression formulation of \citet{she2017robust}, applied here to the estimated anchor loadings. Here, $\lambda_k>0$ controls the row-group penalty. Each row of $E$ represents a dataset-specific deviation in the loading vector of one anchor variable. The penalty encourages most rows to be zero, allowing deviations in a small subset of anchors while estimating $M$ from the shared loading structure. \ccblue{In practice, we select $\lambda_k$ separately by cross-validation within $\cD_{\factoridx{k,\mathrm U}}$ and refit on the full covariate-only sample. The optimization and cross-validation details are given in Supplementary Sections~\ref{sec:supp-anchor-computation} and~\ref{sec:supp-simulation-training}, \cblue{respectively}.} 

  Since $\widehat\Gamma_1^\top\widehat\Gamma_1=\mathbf I_{\hat s}$, the first-order condition with respect to $M$ gives
  \begin{equation}
    \widehat M^{\factoridx{k}}
      =\widehat\Gamma_1^\top(\hC^{\factoridx{k}}-\widehat E_\Delta^{\factoridx{k}}).
    \label{eq:two-stage-corrected-map}
  \end{equation}
  Thus, $\widehat M^{\factoridx{k}}$ is obtained from the corrected anchor loadings $\hC^{\factoridx{k}}-\widehat E_\Delta^{\factoridx{k}}$. The next step applies a common scaling to these transformations.

\subsection{Step 3: Common scaling and factor alignment}
\label{sec:common-scaling-alignment}
  We apply the anchor transformations from Step~2 to the local PCA factors, followed by a common scaling. For the reference source, we set $\hM^{\factoridx{1}}=\hGamma_1^\top \hC^{\factoridx{1}}$ and $\hE_{\Delta}^{\factoridx{1}}=0$. The common scaling is defined by
  \begin{equation}
    \widehat S_M=\frac1K\sum_{k=1}^K\widehat M^{\factoridx{k}}\widehat M^{\factoridx{k}\top},
    \qquad \widehat D=\widehat S_M^{-1/2}.
    \label{eq:two-stage-whitening}
  \end{equation}
  Using the same $\widehat D$ for all sources and the target, we obtain
  \begin{align}
    \hA^{\factoridx{k}}&=\widehat D\widehat M^{\factoridx{k}},\notag\\
    \hbf_i^{\factoridx{k,\mathrm{aligned}}}&=\hA^{\factoridx{k}}\hbf_i^{\factoridx{k}}=\widehat D\widehat M^{\factoridx{k}}\hbf_i^{\factoridx{k}}=\widehat H^{\factoridx{k}}\bx_i^{\factoridx{k}},\notag\\
    \widehat H^{\factoridx{k}}&=\widehat D\widehat M^{\factoridx{k}}(\hLambda^{\factoridx{k}})^{-1/2}\hV^{\factoridx{k}\top},
    \qquad k=0,1,\ldots,K.
    \label{eq:two-stage-aligned-factors}
  \end{align}
  This scaling gives the aligned factors identity empirical second moments under the equally weighted mixture of source samples used to fit local PCA. The resulting $\hbf_i^{\factoridx{k,\mathrm{aligned}}}\in\bR^{\hat s}$ are the inputs to Step~4, with the maps $\widehat H^{\factoridx{k}}$ held fixed for labeled and new observations.

  To illustrate this alignment procedure, consider the noiseless setting with $\bu^{\factoridx{k}}=0$, $\hr=\hat s=r$, and local coordinates $\hbf^{\factoridx{k}}=R^{\factoridx{k}}\bff^{\factoridx{k}}$ for invertible $R^{\factoridx{k}}$. The anchor signal coefficient is $C^{\factoridx{k}}=(\BS+\Delta^{\factoridx{k}})(R^{\factoridx{k}})^{-1}$. Let $\Gamma_1$ have orthonormal columns spanning $\operatorname{col}(\BS)$. Then
  \begin{equation}
    C^{\factoridx{k}}=\Gamma_1 M_*^{\factoridx{k}}+E_{\Delta,*}^{\factoridx{k}},
    \qquad M_*^{\factoridx{k}}=\Gamma_1^\top \BS(R^{\factoridx{k}})^{-1},
    \qquad E_{\Delta,*}^{\factoridx{k}}=\Delta^{\factoridx{k}}(R^{\factoridx{k}})^{-1}.
    \label{eq:two-stage-population-decomposition}
  \end{equation}
  If the correction recovers $E_{\Delta,*}^{\factoridx{k}}$, the aligned signal becomes $D M_*^{\factoridx{k}} R^{\factoridx{k}}\bff^{\factoridx{k}}=T\bff^{\factoridx{k}}$, where $T=D\Gamma_1^\top \BS$ is invertible and common across datasets. Without correction, the \cblue{deviation} term $D\Gamma_1^\top\Delta^{\factoridx{k}}\bff^{\factoridx{k}}$ generally remains. 

\subsection{Step 4: Transfer learning}
\label{sec:representation-transfer}
  With the alignment maps $\widehat H^{\factoridx{k}}$ from Section~\ref{sec:common-scaling-alignment} held fixed, we use deep ReLU networks to learn a shared representation from the aligned source factors and transfer it to the target dataset. Let $\hat{d}$ be the chosen representation dimension. If $\hat d<d$, the representation may be too small to capture all source signals, even after factor alignment. Candidate dimensions can be compared on held-out source data, allowing for modest overestimation. Specifically, $G:\bR^{\hat s}\to\bR^{\hat{d}}$ and the source coefficients $\bb_k\in\bR^{\hat d}$ are fitted jointly using only the labeled source samples $\cD_1,\ldots,\cD_K$, with $\hbf_i^{\factoridx{k,\mathrm{aligned}}}=\widehat H^{\factoridx{k}}\bx_i^{\factoridx{k}}$:
  \begin{equation}
    \label{source empiricl loss}
    \min_{\{\bb_k: \norm{\bb_k}_2\leq B_\beta\}, G\in \mathcal{G}} \frac{1}{K}\sum_{k=1}^K \frac{1}{n_k}\sum_{i=1}^{n_k}\left[y^{\factoridx{k}}_i-\bb_k^\top G(\hbf^{\factoridx{k,\mathrm{aligned}}}_i)\right]^2,
  \end{equation}
  where $B_\beta$ is a fixed bound on the coefficient norms and $\cG$ is the class of candidate representation networks $G$:
  \[
    \mathcal G=\mathcal N_{\factoridx{\mathrm{NN}}}(\hat s,\hat d;L_g^{\factoridx{\mathrm{net}}},N_g,W_g,M_g).
  \]
  Here $\mathcal N_{\factoridx{\mathrm{NN}}}$ is the clipped ReLU network class specified in Definition~\ref{def:downstream-networks} of the Supplementary Material. We jointly learn $\{\bb_k\}$ and $G$ using stochastic gradient descent (SGD), yielding the estimates $\{\hbbeta_k\}$ and $\hg$, respectively.
  
  For target learning, we hold the learned representation $\hg$ fixed and fit the target regression on the labeled subset $\cD_0$ by solving
  \begin{equation}
    \label{target empirical loss}
    \min_{H\in \mathcal{H}} \frac{1}{n_0}\sum_{i=1}^{n_0}\left[y^{\factoridx{0}}_i-H(\hbf^{\factoridx{0,aligned}}_i, \hg(\hbf^{\factoridx{0,aligned}}_i))\right]^2,
  \end{equation}
  where $\mathcal H$ is the class of candidate target regression networks $H:\bR^{\hat s+\hat{d}}\to\bR$:
  \[
    \mathcal H=\mathcal N_{\factoridx{\mathrm{NN}}}(\hat s+\hat d,1;L_h^{\factoridx{\mathrm{net}}},N_h,W_h,M_h).
  \]
  The target network $H$ takes both the aligned factors and the features produced by the fixed network $\hg$ as inputs. We denote the fitted target network by $\hh$. The resulting target predictor is
  \[
    \hat m_0(x)=\hh\!\left(\widehat H^{\factoridx{0}}x,\hg(\widehat H^{\factoridx{0}}x)\right).
  \]
  Network parameter choices for the theoretical guarantees are given in Lemma~\ref{lem:downstream-approximation} and Theorem~\ref{thm:downstream-rates}, and the architectures and training settings used in the simulations are specified in Supplementary Section~\ref{sec:supp-simulation-training}.

\Needspace{10\baselineskip}
\begin{breakablealgorithm}[title after break={Algorithm~\thealgorithm\ (continued)},coltitle=black,fonttitle=\bfseries]{Anchor-based Factor Alignment for Transfer Learning (AFA-TL)}{alg:afa-tl}
  \algrenewcommand{\algorithmicrequire}{\textbf{Input:}}
  \algrenewcommand{\algorithmicensure}{\textbf{Output:}}
  \begin{algorithmic}[1]
    \Require Covariate-only samples $\{\cD_{\factoridx{k,\mathrm U}}\}_{k=0}^K$, labeled samples $\{\cD_k\}_{k=0}^K$, anchor selectors $\{S^{\factoridx{k}}\}_{k=0}^K$, and reference source $1$; thresholds $\{a_{r,k}\}_{k=0}^K$ and $a_s$, representation dimension $\hat d$, network classes $\mathcal G$ and $\mathcal H$, and coefficient bound $B_\beta$.
    \Ensure Target predictor $\hat m_0$.
    \Statex \textbf{Step 1: Local PCA estimation}
    \For{$k=0,1,\ldots,K$}
      \State Compute $\hSigma_X^{\factoridx{k}}=\mbX_{\factoridx{\mathrm U}}^{\factoridx{k}\top}\mbX_{\factoridx{\mathrm U}}^{\factoridx{k}}/n_{\factoridx{k,\mathrm U}}$ and select $\hat r_k$ by \eqref{eq:common-pca-dimension}.
    \EndFor
    \State Set $\hr=\min_{0\leq k\leq K}\hat r_k$.
    \For{$k=0,1,\ldots,K$}
      \State Obtain $\hV^{\factoridx{k}}$ and $\hLambda^{\factoridx{k}}$ from the leading $\hr$ eigenpairs of $\hSigma_X^{\factoridx{k}}$.
      \State Set $\hB^{\factoridx{k}}=\hV^{\factoridx{k}}(\hLambda^{\factoridx{k}})^{1/2}$ and $\hbf^{\factoridx{k}}(\bx)=(\hLambda^{\factoridx{k}})^{-1/2}\hV^{\factoridx{k}\top}\bx$.
    \EndFor
    \Statex \textbf{Step 2: Anchor transformation estimation}
    \State Compute $\hC^{\factoridx{k}}=S^{\factoridx{k}}\hB^{\factoridx{k}}$ for $k=0,1,\ldots,K$.
    \State Select $\hat s$ by \eqref{eq:alignment-dimension-selection} and form $\widehat\Gamma_1$ from the leading $\hat s$ left singular vectors of $\hC^{\factoridx{1}}$ as in \eqref{eq:two-stage-reference-basis}.
    \State Set $\widehat M^{\factoridx{1}}=\widehat\Gamma_1^\top\hC^{\factoridx{1}}$ and $\widehat E_\Delta^{\factoridx{1}}=0$.
    \For{$k=0,1,\ldots,K$ with $k\neq1$}
      \State Select $\lambda_k$ by cross-validation within $\cD_{\factoridx{k,\mathrm U}}$, holding $\hat s$ and $\widehat\Gamma_1$ fixed.
      \State Estimate $(\widehat M^{\factoridx{k}},\widehat E_\Delta^{\factoridx{k}})$ by solving \eqref{eq:two-stage-coefficient-objective} on the full covariate-only sample.
    \EndFor
    \Statex \textbf{Step 3: Common scaling and factor alignment}
    \State Compute $\widehat S_M=K^{-1}\sum_{k=1}^K\widehat M^{\factoridx{k}}\widehat M^{\factoridx{k}\top}$ and $\widehat D=\widehat S_M^{-1/2}$.
    \For{$k=0,1,\ldots,K$}
      \State Set $\hA^{\factoridx{k}}=\widehat D\widehat M^{\factoridx{k}}$ and $\widehat H^{\factoridx{k}}=\hA^{\factoridx{k}}(\hLambda^{\factoridx{k}})^{-1/2}\hV^{\factoridx{k}\top}$.
      \State Form $\hbf_i^{\factoridx{k,\mathrm{aligned}}}=\widehat H^{\factoridx{k}}\bx_i^{\factoridx{k}}$ for $i=1,\ldots,n_k$.
    \EndFor
    \Statex \textbf{Step 4: Transfer learning}
    \State Hold all alignment maps $\widehat H^{\factoridx{k}}$ fixed during network training.
    \State Jointly fit $\{\hbbeta_k\}_{k=1}^K$ and $\hg\in\mathcal G$ by SGD using the source loss \eqref{source empiricl loss} on $\cD_1,\ldots,\cD_K$, subject to $\norm{\hbbeta_k}_2\leq B_\beta$.
    \State Hold $\hg$ fixed and fit $\hh\in\mathcal H$ using the target loss \eqref{target empirical loss} on $\cD_0$.
    \State \Return $\hat m_0(x)=\hh\!\left(\widehat H^{\factoridx{0}}x,\hg(\widehat H^{\factoridx{0}}x)\right)$.
  \end{algorithmic}
\end{breakablealgorithm}

\section{Theory for anchor-based factor alignment}
\label{sec:anchor-theory}

In this section, we establish theoretical guarantees for AFA. Throughout our theoretical analysis, we treat the factor dimension $r$, the anchor feature dimension $q$, and the number of sources $K$ as fixed.
Unless explicitly defined otherwise, $c,C>0$ denote generic constants that may change from line to line. They depend only on fixed model, regularity, and domain parameters, and not on sample sizes, covariate dimensions, or the confidence parameter $t$. Constants with subscripts remain fixed within their stated scope.

\begin{assumption}[Regularity conditions for factor models]
    \label{ass:factor-regularity}
    For every $k=0,1,\ldots,K$, the latent tuples $(\bff_i^{\factoridx{k}},\bu_i^{\factoridx{k}},\epsilon_i^{\factoridx{k}})$ are independent and identically distributed (i.i.d.) within each dataset. Write
    \[
      \Sigma_f^{\factoridx{k}}=\E(\bff^{\factoridx{k}}\bff^{\factoridx{k}\top}),\qquad
      \Sigma_u^{\factoridx{k}}=\E(\bu^{\factoridx{k}}\bu^{\factoridx{k}\top}),\qquad
      \Sigma_{fu}^{\factoridx{k}}=\E(\bff^{\factoridx{k}}\bu^{\factoridx{k}\top}).
    \]
    There exist fixed constants $0<c_*\leq C_*<\infty$, uniform across datasets and sample sizes, such that:
    \begin{enumerate}
      \item $\E\bff^{\factoridx{k}}=0$, $\E\bu^{\factoridx{k}}=0$, and $c_*\mathbf I_r\preceq\Sigma_f^{\factoridx{k}}\preceq C_*\mathbf I_r$.
      \item $\|B^{\factoridx{k}}\|_{\max}\leq C_*$, and $\|\bff^{\factoridx{k}}\|_\infty\vee\|\bu^{\factoridx{k}}\|_\infty\leq C_*$ almost surely.
      \item The loadings are pervasive: $c_*p_k\mathbf I_r\preceq B^{\factoridx{k}\top}B^{\factoridx{k}}\preceq C_*p_k\mathbf I_r$.
      \item The idiosyncratic coordinates and the factors satisfy the weak dependence conditions
      \[
        \sum_{1\leq j<\ell\leq p_k}|(\Sigma_u^{\factoridx{k}})_{j\ell}|\leq C_*p_k,
        \qquad \|B^{\factoridx{k}}\Sigma_{fu}^{\factoridx{k}}\|_F\leq C_*\sqrt{p_k}.
      \]
      \item\label{item:anchor-conditioning} The shared loading component satisfies $c_*q\mathbf I_r\preceq B^{\factoridx{\rS}\top}\BS\preceq C_*q\mathbf I_r$.
    \end{enumerate}
  \end{assumption}
  Parts (i)--(iv) follow the boundedness, weak dependence, and pervasiveness assumptions of \cblue{\citet{fan2024factor} and \citet{chai2026fine}}, while allowing different positive definite factor covariance matrices across datasets. We allow nonzero covariance between the factors and idiosyncratic errors and account for its contribution to the estimation error. Part~\ref*{item:anchor-conditioning} bounds the eigenvalues of $q^{-1}B^{\factoridx{\rS}\top}\BS$ away from zero and infinity. Thus, the shared anchor loadings in \eqref{eq:approximately-shared-loadings} retain all $r$ factor directions and provide a well-conditioned reference for alignment.

We first establish that the selected dimensions satisfy $\hr=\hat s=r$ under suitable threshold conditions, then analyze alignment on the resulting high-probability event. For $t\geq1$, set
\begin{equation}
  \delta_k(t)=r\sqrt{\frac{\log p_k+t}{n_{\factoridx{k,\rU}}}}+r^2\sqrt{\frac{\log r+t}{n_{\factoridx{k,\rU}}}}+p_k^{-1/2}.
  \label{eq:local-pca-rate}
\end{equation}

Write $\mathcal I=\{1,\ldots,q\}$ for the anchor index set and define $\tau_{\factoridx{k,\mathcal I}}=\max_{j\in\mathcal I}\|\E(\bff^{\factoridx{k}} u_j^{\factoridx{k}})\|_2$. For simultaneous bounds across datasets, write
\begin{equation}
 t_K=t+\log(K+1),\qquad
 \eta_k(t)=\delta_k(t_K)+\tau_{\factoridx{k,\mathcal I}},\qquad
 \eta_{\max}(t)=\max_{0\leq k\leq K}\eta_k(t).
 \label{eq:anchor-uniform-rate}
\end{equation}

The next proposition gives conditions for recovering the common PCA dimension $\hr$ and the alignment dimension $\hat s$ selected in Section~\ref{sec:methodology}.

\begin{proposition}[Recovery of the common PCA and alignment dimensions]
\label{prop:dimension-recovery}
Suppose Condition~\ref{ass:factor-regularity} holds. There exist fixed positive constants $c_0,c_{\factoridx{\mathrm{sig}}},c_{\factoridx{\mathrm{anc}}},C_{\factoridx{\mathrm{dim}}}$ such that the following statements hold for any $t\geq1$ with $\max_k\delta_k(t_K)\leq c_0$. Write $e_k(t)=C_{\factoridx{\mathrm{dim}}}\delta_k(t_K)$.
\begin{enumerate}
 \item Suppose the pre-specified thresholds satisfy
 \begin{equation}
   \begin{aligned}
     0<a_{r,k}&<c_{\factoridx{\mathrm{sig}}}-e_k(t)
       &&\text{for every }k=0,\ldots,K,\\
     e_{k_\star}(t)&<a_{r,k_\star}
       &&\text{for some deterministic }k_\star\in\{0,\ldots,K\}.
   \end{aligned}
   \label{eq:common-rank-threshold-condition}
 \end{equation}
 Then, with probability at least $1-Ce^{-t}$, $\hat r_k\geq r$ for every $k$ and $\hat r_{k_\star}=r$, so $\hr=\min_k\hat r_k=r$.
 \item If, in addition,
 \begin{equation}
   0<a_s<c_{\factoridx{\mathrm{anc}}}-C_{\factoridx{\mathrm{dim}}}\eta_1(t),
   \label{eq:alignment-rank-threshold-condition}
 \end{equation}
 then, on the same event, $\hat s=r$. In particular,
 \begin{equation}
   \Pr(\hr=\hat s=r)\geq1-Ce^{-t}.
   \label{eq:joint-dimension-recovery}
 \end{equation}
\end{enumerate}
\end{proposition}

Part~(i) shows that one correct local dimension estimate suffices for $\hr=r$, provided no dataset underestimates $r$. In \eqref{eq:common-rank-threshold-condition}, $c_{\factoridx{\mathrm{sig}}}$ lower-bounds the normalized signal eigenvalues and $e_k(t)$ bounds the eigenvalue perturbation. The first line prevents underestimation by keeping each threshold below the perturbed signal eigenvalues, and the second ensures exact recovery in at least one dataset by placing its threshold above the remaining eigenvalues (see \eqref{eq:dimension-selection-eigenvalue-gap} in Supplementary Section~\ref{sec:proof-dimension-recovery}). Such thresholds exist if $e_k(t)<c_{\factoridx{\mathrm{sig}}}$ for every $k$ and $e_{k_\star}(t)<c_{\factoridx{\mathrm{sig}}}/2$ for at least one dataset. Once $\hr=r$, \eqref{eq:alignment-rank-threshold-condition} retains all $r$ directions of $\hC^{\factoridx{1}}$ and yields $\hat s=r$ (see part~(ii) of the same proof).

To separate the shared loading component from loading deviations, define the population anchor projection and its complement:
\[
 P_{\factoridx{\rS}}=\BS(B^{\factoridx{\rS}\top}\BS)^{-1}B^{\factoridx{\rS}\top},
 \qquad Q_{\factoridx{\rS}}=\mathbf I_q-P_{\factoridx{\rS}}.
\]

\begin{assumption}
\label{ass:anchor-geometry}
For $k=0,1,\ldots,K$, let $\mathcal S_k=\{j\in\mathcal I:\|\Delta^{\factoridx{k}}_{j,\cdot}\|_2>0\}$ and $s_k=|\mathcal S_k|$. The reference convention $\Delta^{\factoridx{1}}=0$ gives $\mathcal S_1=\varnothing$ and $s_1=0$. For $\gamma>1$ and $\mathcal S\subseteq\mathcal I$, define $\mathcal C(\mathcal S,\gamma) =\{A\in\bR^{q\times r}:\|A_{\factoridx{\mathcal S^c,\cdot}}\|_{2,1}\leq\gamma\|A_{\factoridx{\mathcal S,\cdot}}\|_{2,1}\}$. There exist fixed constants $\kappa_0\in(0,1]$ and $\nu_0\in(0,1)$ such that, for every $k\neq1$:
\begin{enumerate}
 \item $\Delta^{\factoridx{k}}$ is row sparse with $s_k$ nonzero rows.
 \item\label{item:anchor-separation} With $\gamma=(1+\nu_0)/(1-\nu_0)$,
 \[
   \|Q_{\factoridx{\rS}}A\|_F\geq\kappa_0\|A\|_F
   \quad\text{for all }A\in\mathcal C(\mathcal S_k,\gamma).
 \]
\end{enumerate}
\end{assumption}

\begin{remark}
  The row-sparsity assumption in part~(i) has a counterpart \cblue{in high-dimensional factor models with structural breaks \citep{BAI2020}.} Part~\ref*{item:anchor-separation} ensures that projecting out the common anchor space preserves at least a $\kappa_0$ fraction of the Frobenius norm of every error $A\in\mathcal C(\mathcal S_k,\gamma)$. Nonzero errors in this cone cannot be absorbed into a change in the alignment map. This condition ensures restricted strong convexity of the projected least-squares loss based on $Q_{\factoridx{\rS}}$ along directions in the row-group error cone \citep{negahban2012unified,she2017robust}. \cccblue{Full rank and row sparsity alone are not sufficient for uniquely identifying deviations}. For example, let $r=1$, $q=2$, and $\BS=(1,1)^\top$, \cccblue{which satisfies} Condition~\ref{ass:factor-regularity}\ref*{item:anchor-conditioning}. Even with the basis $\Gamma_{\factoridx{\mathrm I}}=2^{-1/2}(1,1)^\top$ known, $C=(2,1)^\top$ admits two decompositions:
\[
 C=\Gamma_{\factoridx{\mathrm I}}\sqrt{2}+\begin{pmatrix}1\\0\end{pmatrix}
  =\Gamma_{\factoridx{\mathrm I}}(2\sqrt{2})+\begin{pmatrix}0\\-1\end{pmatrix}.
\]
Both alignment maps are invertible and both deviations have one nonzero row. Their difference $A=(1,1)^\top$ belongs to $\mathcal C(\{1\},\gamma)$ for $\gamma>1$, but $Q_{\factoridx{\rS}}A=0$, \cccblue{which violates} part~\ref*{item:anchor-separation}.
\end{remark}

We next analyze estimation of the shared anchor loading space. Unless otherwise stated, the remaining alignment and transfer results use the threshold conditions of Proposition~\ref{prop:dimension-recovery} at the confidence parameter $t$ specified in each result. Let $\mathcal E_t$ be the event that $\hr=\hat s=r$ and the local PCA bounds in Propositions~\ref{prop:local-pca} and~\ref{prop:local-pca-rows} hold simultaneously for all datasets. Under these threshold conditions and $\max_k\delta_k(t_K)\leq c_0$, we have $\Pr(\mathcal E_t)\geq1-Ce^{-t}$.

To express the local PCA estimates in terms of the true factors, write
\begin{equation}
 \widehat L^{\factoridx{k}}=(\hLambda^{\factoridx{k}})^{-1/2}\hV^{\factoridx{k}\top},
 \qquad \widehat R^{\factoridx{k}}=\widehat L^{\factoridx{k}}B^{\factoridx{k}}.
 \label{eq:local-pca-maps}
\end{equation}
Substituting $\bx^{\factoridx{k}}=B^{\factoridx{k}}\bff^{\factoridx{k}}+\bu^{\factoridx{k}}$ gives
\[
 \hbf^{\factoridx{k}}(\bx^{\factoridx{k}})
 =\widehat L^{\factoridx{k}}\bx^{\factoridx{k}}
 =\widehat R^{\factoridx{k}}\bff^{\factoridx{k}}+\widehat L^{\factoridx{k}}\bu^{\factoridx{k}}.
\]
Thus, $\widehat R^{\factoridx{k}}$ describes the change from true factor coordinates to local PCA coordinates, while $\widehat L^{\factoridx{k}}\bu^{\factoridx{k}}$ is the remaining error. Unlike the fitted PCA map $\widehat L^{\factoridx{k}}$, $\widehat R^{\factoridx{k}}$ is unknown because it depends on $B^{\factoridx{k}}$. The final map $\widehat H^{\factoridx{k}}=\widehat D\widehat M^{\factoridx{k}}\widehat L^{\factoridx{k}}$ also applies alignment and common scaling.

On $\mathcal E_t$, each $\widehat R^{\factoridx{k}}$ is invertible. Define the anchor-coefficient error $N^{\factoridx{k}}$ through
\[
 \hC^{\factoridx{k}}=(\BS+\Delta^{\factoridx{k}})(\widehat R^{\factoridx{k}})^{-1}+N^{\factoridx{k}}.
\]
The first term is the true anchor loading matrix expressed in local PCA coordinates. Supplementary Proposition~\ref{prop:local-pca-rows} gives $\|N^{\factoridx{k}}\|_{2,\infty}\leq C\eta_k(t)$, which controls the largest rowwise estimation error.

For the reference source, $\Delta^{\factoridx{1}}=0$, so the ideal coefficient matrix $\BS(\widehat R^{\factoridx{1}})^{-1}$ has the same column space as $\BS$. On $\mathcal E_t$, set
\[
 \widehat P_{\factoridx{\rS}}=\widehat\Gamma_1\widehat\Gamma_1^\top,
 \qquad \widehat Q=\mathbf I_q-\widehat P_{\factoridx{\rS}},
 \qquad T_{\factoridx{\mathrm{raw}}}=\widehat\Gamma_1^\top \BS.
\]
Define the sample-dependent alignment and deviation targets, corresponding to the ideal decomposition in \eqref{eq:two-stage-population-decomposition}, by
\begin{equation}
 M_*^{\factoridx{k}}=T_{\factoridx{\mathrm{raw}}}(\widehat R^{\factoridx{k}})^{-1},\qquad
 E_{\Delta,*}^{\factoridx{k}}=\Delta^{\factoridx{k}}(\widehat R^{\factoridx{k}})^{-1}.
 \label{eq:anchor-oracle-targets}
\end{equation}

\begin{proposition}[Reference space recovery and alignment estimation]
\label{prop:anchor-coefficients}
Suppose Condition~\ref{ass:factor-regularity} holds. For $t\geq1$, assume $\max_k\delta_k(t_K)\leq c$ and $\eta_1(t)\leq c$. On $\mathcal E_t$, which has probability at least $1-Ce^{-t}$, the following statements hold.
\begin{enumerate}
\item $\hC^{\factoridx{1}}$ has column rank $r$ and the reference basis and the common coordinate map satisfy
\begin{align}
 \|\widehat P_{\factoridx{\rS}}-P_{\factoridx{\rS}}\|_{\mathrm{op}}
   &\leq C\eta_1(t),
 &\|\widehat\Gamma_{1}\|_{2,\infty}&\leq Cq^{-1/2},\notag\\
 c\sqrt q\leq\sigma_{\min}(T_{\factoridx{\mathrm{raw}}})
   &\leq\sigma_{\max}(T_{\factoridx{\mathrm{raw}}})\leq C\sqrt q.
 \label{eq:anchor-reference-geometry}
\end{align}

\item Suppose in addition that Condition~\ref{ass:anchor-geometry} holds and $\eta_1(t)\leq c\kappa_0$. There exists a constant $C_\lambda$ such that, for any collection of deterministic penalties satisfying
\begin{equation}
 \lambda_k>0,\qquad \lambda_k\geq C_\lambda\{\eta_k(t)+\eta_1(t)\},\qquad k\in\{0,\ldots,K\}\setminus\{1\},
 \label{eq:anchor-penalty-choice}
\end{equation}
with the convention $\lambda_1=0$, the following bounds hold simultaneously for $k=0,\ldots,K$:
\begin{align}
 \|\widehat E_\Delta^{\factoridx{k}}-E_{\Delta,*}^{\factoridx{k}}\|_F
   +\|\widehat E_\Delta^{\factoridx{k}}\widehat R^{\factoridx{k}}-\Delta^{\factoridx{k}}\|_F
   &\leq C\sqrt{s_k}\lambda_k,\notag\\
 \|\widehat E_\Delta^{\factoridx{k}}-E_{\Delta,*}^{\factoridx{k}}\|_{2,1}
   &\leq Cs_k\lambda_k,\notag\\
 q^{-1/2}\|\widehat M^{\factoridx{k}}-M_*^{\factoridx{k}}\|_F
   &\leq C\psi_k(t),
 \label{eq:anchor-coefficient-rates}
\end{align}
where $\psi_k(t)=\eta_k(t)+s_k\lambda_k /q$\cccblue{, and the} targets are those in \eqref{eq:anchor-oracle-targets}. For $k=1$, the reference conventions $\widehat E_\Delta^{\factoridx{1}}=E_{\Delta,*}^{\factoridx{1}}=0$ and $\widehat M^{\factoridx{1}}=\widehat\Gamma_1^\top\hC^{\factoridx{1}}$ are used.
\end{enumerate}
\end{proposition}

In \eqref{eq:anchor-reference-geometry}, the projection bound controls the error in the estimated shared loading space. The singular-value bounds ensure that $T_{\factoridx{\mathrm{raw}}}/\sqrt q$ is \cccblue{well-conditioned} and retains all $r$ factor directions. The penalty in part~(ii) accounts for errors in both dataset $k$'s anchor coefficients and the estimated reference space. The fitted correction $\hE_\Delta^{\factoridx{k}}$ estimates $\Delta^{\factoridx{k}}(\widehat R^{\factoridx{k}})^{-1}$ in local PCA coordinates. By \eqref{eq:anchor-coefficient-rates}, the map error bounds vanish if $\max_k\psi_k(t)\to0$ after division by $\sqrt q$, or if $\sqrt q\max_k\psi_k(t)\to0$ without normalization. The correction error bounds vanish if $\max_{k\neq1}\{\lambda_k\sqrt{s_k}\}\to0$, \cblue{or if $\max_{k\neq1}\lambda_k\to0$ after division by $\sqrt{s_k}$ for $s_k>0$.}

We next analyze the common scaling and the resulting aligned factors. Let
\[
\mathcal U=\sigma(\cD_{\factoridx{0,\mathrm U}},\ldots,\cD_{\factoridx{K,\mathrm U}})
\]
denote the information in the covariate-only fitting samples. Conditional on $\mathcal U$, the fitted preprocessing maps and their theoretical targets are fixed. Replacing the source maps $\widehat M^{\factoridx{k}}$ in \eqref{eq:two-stage-whitening} by their targets $M_*^{\factoridx{k}}$ gives the comparison quantities
\begin{equation}
 S_{M,*}=\frac1K\sum_{k=1}^K M_*^{\factoridx{k}}M_*^{\factoridx{k}\top},\qquad
 D_*=S_{M,*}^{-1/2},\qquad
 \psi_{\factoridx{\mathrm{src}}}(t)=\max_{1\leq k\leq K}\psi_k(t).
 \label{eq:alignment-oracle-scaling}
\end{equation}
Both $S_{M,*}$ and $D_*$ remain sample dependent through $\widehat R^{\factoridx{k}}$ and the estimated reference basis. Since the scaling uses only sources, its error is controlled by $\psi_{\factoridx{\mathrm{src}}}(t)$. Theorem~\ref{thm:uniform-alignment} bounds the error in $\widehat D$ relative to $D_*$ and the final factor-alignment error under one common invertible transformation.

\begin{theorem}[Uniform factor alignment]
\label{thm:uniform-alignment}
Suppose the conditions of Proposition~\ref{prop:anchor-coefficients}(ii) hold, and further suppose $\psi_{\factoridx{\mathrm{src}}}(t)\leq c$. On the same event of probability at least $1-Ce^{-t}$, the following statements hold.
\begin{enumerate}
\item The common scaling is well-defined and
\begin{align}
 cq\mathbf I_r\preceq S_{M,*}\preceq Cq\mathbf I_r,\qquad cq\mathbf I_r\preceq\widehat S_M\preceq Cq\mathbf I_r,\notag\\
 q^{-1}\|\widehat S_M-S_{M,*}\|_{\mathrm{op}}
  +\sqrt q\|\widehat D-D_*\|_{\mathrm{op}}
  \leq C\psi_{\factoridx{\mathrm{src}}}(t).
 \label{eq:alignment-scaling-error}
\end{align}
The common matrix
\begin{equation}
 T=\widehat D T_{\factoridx{\mathrm{raw}}}
   =\widehat D\widehat\Gamma_1^\top \BS
 \label{eq:alignment-common-target}
\end{equation}
satisfies $c\leq\sigma_{\min}(T)\leq\sigma_{\max}(T)\leq C$. 
\item For a fresh observation $(\bx_{\factoridx{\mathrm{new}}}^{\factoridx{k}},\bff_{\factoridx{\mathrm{new}}}^{\factoridx{k}},\bu_{\factoridx{\mathrm{new}}}^{\factoridx{k}})$ from dataset $k$ independent of $\mathcal U$, simultaneously for $k=0,\ldots,K$,
\begin{align}
 q^{-1}\E\!\left[\|\widehat M^{\factoridx{k}}\hbf^{\factoridx{k}}(\bx_{\factoridx{\mathrm{new}}}^{\factoridx{k}})
                   -T_{\factoridx{\mathrm{raw}}}\bff_{\factoridx{\mathrm{new}}}^{\factoridx{k}}\|_2^2\mid\mathcal U\right]
  &\leq C\{\psi_k(t)^2+p_k^{-1}\},\notag\\
 \E\!\left[\|\widehat D\widehat M^{\factoridx{k}}\hbf^{\factoridx{k}}(\bx_{\factoridx{\mathrm{new}}}^{\factoridx{k}})
                   -T\bff_{\factoridx{\mathrm{new}}}^{\factoridx{k}}\|_2^2\mid\mathcal U\right]
  &\leq C\{\psi_k(t)^2+p_k^{-1}\}.
 \label{eq:alignment-fresh-rate}
\end{align}
In particular,
\begin{equation}
 \max_{0\leq k\leq K}
 \E\!\left[\|\widehat H^{\factoridx{k}}\bx_{\factoridx{\mathrm{new}}}^{\factoridx{k}}-T\bff_{\factoridx{\mathrm{new}}}^{\factoridx{k}}\|_2^2\mid\mathcal U\right]
 \leq C\max_{0\leq k\leq K}\{\psi_k(t)^2+p_k^{-1}\}.
 \label{eq:alignment-uniform-rate}
\end{equation}
\item On the fitting observations,
\begin{equation}
 \max_{0\leq k\leq K}\frac1{n_{\factoridx{k,\mathrm U}}}
 \sum_{i=1}^{n_{\factoridx{k,\mathrm U}}}
 \|\widehat D\widehat M^{\factoridx{k}}\hbf_{\factoridx{i,\mathrm U}}^{\factoridx{k}}-T\bff_{\factoridx{i,\mathrm U}}^{\factoridx{k}}\|_2^2
 \leq C\max_{0\leq k\leq K}\{\psi_k(t)^2+\delta_k(t_K)^2\}.
 \label{eq:alignment-fitting-rate}
\end{equation}
\end{enumerate}
\end{theorem}

Theorem~\ref{thm:uniform-alignment}(i) ensures that the common scaling is well-defined and $T$ is invertible and \cccblue{well-conditioned}. In part~(ii), common scaling normalizes the magnitude inherited from the anchor loadings, which explains the different scales of the two bounds in \eqref{eq:alignment-fresh-rate}. Part~(ii) also shows that the learned alignment extends to new observations. The error reflects uncertainty in the estimated alignment maps and idiosyncratic noise remaining after PCA. Under the stated factor-model conditions, the latter contribution decreases as the covariate dimension grows. The uniform guarantee in \eqref{eq:alignment-uniform-rate} covers both the sources and the target. Part~(iii) treats the observations used to construct the maps \cblue{since} their dependence on the fitted maps requires the separate analysis in \eqref{eq:alignment-fitting-rate}.

To see when these bounds vanish, take $\lambda_k\asymp\eta_k(t)+\eta_1(t)$ uniformly over $k\neq1$, with a sufficiently large lower proportionality constant. Since $s_k\leq q$,
\[
 \psi_k(t)\leq C\{\eta_k(t)+(s_k/q)\eta_1(t)\}.
\]
This separates each dataset's own anchor coefficient error from the reference error, whose contribution is weighted by the fraction $s_k/q$ of anchors with loading deviations. If $\eta_{\max}(t)\to0$ and $\min_kp_k\to\infty$, the bounds in \eqref{eq:alignment-uniform-rate} and \eqref{eq:alignment-fitting-rate} vanish on the event in the theorem.

Recall that $\eta_k(t)=\delta_k(t_K)+\tau_{\factoridx{k,\mathcal I}}$. If the factors are uncorrelated with the anchor noise, namely $\E(\bff^{\factoridx{k}}u_j^{\factoridx{k}})=0$ for $j\in\mathcal I$, or more generally $\tau_{\factoridx{k,\mathcal I}}\leq Cp_k^{-1/2}$ uniformly in $k$, then $\eta_k(t)=O(\delta_k(t_K))$. Under either condition, the anchor coefficient error bound has the same order as the local PCA rate in \citet{fan2024factor}.

\section{Theory for transfer learning}
\label{sec:theory-for-transfer-learning}

Section~\ref{sec:anchor-theory} shows that the aligned factor estimates approximate the true factors under one common invertible transformation. We now study how these common coordinates enable shared representation learning and how the remaining alignment and learning errors affect source and target prediction.

\subsection{Necessity of factor alignment}
\label{sec:necessity-of-factor-alignment}

Misalignment can prevent a shared representation from fitting all sources, even when PCA recovers each factor exactly up to scale. Consider two sources with $r=d=1$, signal $\cblue{g(z)=z+z^2}$, exactly shared loadings \cccblue{$B^k=\mathbf1_{p_k}$, where $\mathbf1_{p}$ is a $p$-dimensional vector with all entries being 1,} and no idiosyncratic noise. Let $f^1\sim\operatorname{Unif}[-1,1]$ and $f^2\sim\operatorname{Unif}[-2,2]$. With consistent signs, population PCA gives $w^1=\sqrt3f^1$ and $w^2=\sqrt3f^2/2$, so the signals in local coordinates become
\[
 m_1(w)=\frac{w}{\sqrt3}+\frac{w^2}{3},
 \qquad m_2(w)=\frac{2w}{\sqrt3}+\frac{4w^2}{3}.
\]
A shared scalar representation with linear heads can express only multiples of one function, whereas $m_1$ and $m_2$ are not proportional. The following identity quantifies the approximation error more generally.

\begin{proposition}[Shared-representation approximation error]
\label{prop:unaligned-positive-gap}
Suppose the ideal local factors $\boldsymbol w^{\factoridx{k}}=R^{\factoridx{k}}\bff^{\factoridx{k}}$ have a common law $\mu$, where each $R^{\factoridx{k}}$ is fixed and invertible. Let $m_k(\boldsymbol w)=\bbeta_k^\top g((R^{\factoridx{k}})^{-1}\boldsymbol w)\in L^2(\mu)$ and define the normalized Gram matrix $S_\mu$ by $(S_\mu)_{k\ell}=K^{-1}\langle m_k,m_\ell\rangle_{L^2(\mu)}$. Then
\begin{equation}
 \inf_{G,\,\boldsymbol b_1,\ldots,\boldsymbol b_K}
 \frac1K\sum_{k=1}^K\|m_k-\boldsymbol b_k^\top G\|_{L^2(\mu)}^2
 =\sum_{j=d+1}^K\lambda_j(S_\mu),
 \label{eq:unaligned-positive-gap}
\end{equation}
where $G:\bR^r\to\bR^d$ ranges over all measurable functions, $\boldsymbol b_k\in\bR^d$, \cblue{with the sum zero for $d\geq K$}. The minimum is positive exactly when more than $d$ of the signals are linearly independent in $L^2(\mu)$.
\end{proposition}

All source predictions are weighted sums of the same $d$ functions output by $G$, with different weights allowed for each source. If no set of $d$ shared functions can express all source signals in this way, the eigenvalue sum in \eqref{eq:unaligned-positive-gap} is strictly positive and lower-bounds their average squared approximation error. This error therefore persists even with unlimited source labels and arbitrarily flexible feature functions, as long as $d$ is fixed. As discussed in Section~\ref{sec: discussin}, eliminating this gap with unaligned factors requires $\hat d\geq\operatorname{rank}(S_\mu)$, whereas aligned ideal factors need only $d$ shared features. The simulations in Section~\ref{sec:simulation} compare aligned and unaligned transfer at the same representation dimension and support the predictive benefit of factor alignment when target labels are scarce.

In this scalar example, the minimum error in~\eqref{eq:unaligned-positive-gap} is $(19-\sqrt{346})/15>0$. \cblue{In contrast,} after alignment, all ideal source signals share the $d$ components of $g_T(\bz)=g(T^{-1}\bz)$, giving zero unrestricted approximation error. Supplementary Example~\ref{example}, Proposition~\ref{prop:unaligned-approximation}, and Corollary~\ref{cor:unaligned-source-comparison} extend the analysis to sample PCA factors and overlapping input distributions, including prediction-error comparisons with aligned factors.

\subsection{From source learning to target prediction}
\label{sec:bounds-for-transfer-learning}

We bound source prediction error and its contribution to target prediction error. Throughout, assume $\hat d=d$ is fixed and Theorem~\ref{thm:uniform-alignment} applies with $\max_{0\leq k\leq K}\psi_k(t)\leq1$. If $\hat d<d$, source approximation error may persist even after alignment. To avoid this bottleneck, it is preferable in practice to allow modest overestimation when choosing $\hat d$. We discuss the extension to overestimated dimension $\hat d\geq d$ in Section~\ref{sec: discussin}. We allow deterministic source and target optimization tolerances $\varepsilon_{\factoridx{\mathrm{opt},\mathrm S}},\varepsilon_{\factoridx{\mathrm{opt},0}}\geq0$ for the gaps between the fitted empirical losses and their infima over the corresponding fitting classes. Recall that we fix the source network and preprocessing maps in the target fitting.

Write the ideal inputs, fitted inputs, and alignment error scales from~\eqref{eq:alignment-fresh-rate} as
\begin{equation}
 \bz_{\factoridx{\mathrm{new}}}^{\factoridx{k}}=T\bff_{\factoridx{\mathrm{new}}}^{\factoridx{k}},\qquad \hbz_{\factoridx{\mathrm{new}}}^{\factoridx{k}}=\widehat H^{\factoridx{k}}\bx_{\factoridx{\mathrm{new}}}^{\factoridx{k}},\qquad
 a_k(t)=\psi_k(t)^2+p_k^{-1},\qquad
 \bar a_{\factoridx{\mathrm S}}(t)=\frac1K\sum_{k=1}^K a_k(t).
 \label{eq:downstream-inputs}
\end{equation}
For training observations, write $\hbz_i^{\factoridx{k}}=\widehat H^{\factoridx{k}}\bx_i^{\factoridx{k}}$. On the $\mathcal U$-measurable preprocessing event $\mathcal E_t^{\factoridx{\mathrm{reg}}}$, the dimensions are recovered correctly and the map stability and fresh-observation alignment bounds from Section~\ref{sec:anchor-theory} hold. This event \cblue{has probability at least $1-Ce^{-t}$}, and on it the new-observation mean-square input errors are at most $Ca_k(t)$. For a sufficiently large fixed constant $R>0$, the box $\mathcal Z=[-R,R]^r$ contains both the ideal and fitted aligned inputs on this event, providing a common domain for the network approximation analysis.

In aligned coordinates, the representation is $g_T(\bz)=g(T^{-1}\bz)$. Evaluating it at $\hbz$ requires $g(T^{-1}\hbz)$, but the argument $T^{-1}\hbz$ may lie outside the true factor support. We therefore use a fixed enlarged box $\mathcal X_g$ containing the factor supports and $T^{-1}\mathcal Z$ for every preprocessing realization on this event. Similarly, a fixed box $\mathcal X_h$ contains the true inputs $(f,g(f))$ and the perturbed inputs to $h$ used in the analysis. These extensions preserve the original function values on the original input domains. \ccblue{We defer the precise event and domain constructions to Supplementary Section~\ref{sec:supp-regression-setup}.}

\begin{assumption}
\label{ass:downstream-regularity}
\begin{enumerate}

\item The datasets are mutually independent, and the full labeled collection is independent of $\mathcal U$. Within each labeled dataset, the observations are i.i.d.
\item For every $k=0,\ldots,K$ and $s\in\bR$,
\[
 \E[\epsilon^{\factoridx{k}}\mid\bff^{\factoridx{k}},\bu^{\factoridx{k}}]=0,\qquad
 \E[\exp(s\epsilon^{\factoridx{k}})\mid\bff^{\factoridx{k}},\bu^{\factoridx{k}}]\leq\exp(\sigma^2s^2/2).
\]

\item The true source coefficients satisfy $\|\bbeta_k\|_2\leq B_\beta$. 
\item The functions $g$ and $h$ admit bounded extensions to the fixed domains $\mathcal X_g$ and $\mathcal X_h$.
\item For all arguments in the respective domains, the extensions satisfy
\begin{align}
 \|g(f)-g(f')\|_2&\leq L_g\|f-f'\|_2,\notag\\
 |h(f,v)-h(f',v')|&\leq L_{h,f}\|f-f'\|_2+L_{h,g}\|v-v'\|_2.
 \label{eq:downstream-lipschitz}
\end{align}
\end{enumerate}
The boxes and regularity constants are deterministic and uniform across datasets and sample sizes. In particular, we allow $L_{h,g}=0$.
\end{assumption}

The sub-Gaussian error and bounded Lipschitz conditions follow the framework of \ccblue{\citet{fan2024factor} and \citet{chai2026fine}}.

We measure source prediction error relative to the true regression signals. Throughout this section, $\E_k$ averages over a new observation from dataset $k$ independent of the fitting data, with the fitted functions and maps held fixed. The population and empirical source risks are
\begin{align}
 \mathcal R_{\factoridx{\mathrm S}}
 &=\frac1K\sum_{k=1}^K\E_k
 |\hat\bbeta_k^\top\hat g(\hbz_{\factoridx{\mathrm{new}}}^{\factoridx{k}})-\bbeta_k^\top g(\bff_{\factoridx{\mathrm{new}}}^{\factoridx{k}})|^2,\notag\\
 \hat{\cR}_{\factoridx{\rS}} &= \frac{1}{K}\sum_{k=1}^K \frac{1}{n_k} \sum_{i=1}^{n_k} |\hbbeta_k^\top \hg(\hbz^{\factoridx{k}}_i) - \bbeta_k^\top g(\bff^{\factoridx{k}}_i) |^2.
 \label{eq:downstream-risks}
\end{align}

Let $n_{\factoridx{\mathrm S}}=K\min_{1\leq k\leq K}n_k$. The source and target statistical complexity terms are
{
\[
 \mathfrak C_{\factoridx{\mathrm S}}(t)=\frac{H_{\factoridx{\mathrm S}}(n_{\factoridx{\mathrm S}}^{-1})+t+1}{n_{\factoridx{\mathrm S}}},
 \qquad \mathfrak C_h(t)=\frac{H_h(n_0^{-1})+t+1}{n_0}.
\]
}
Here $H_{\factoridx{\mathrm S}}(\epsilon)$ and $H_h(\epsilon)$ are log covering numbers at accuracy $\epsilon$ in the supremum norm. The former covers the joint source predictions $(k,\bz)\mapsto b_k^\top G(\bz)$ over $G\in\mathcal G$ and $\|b_k\|_2\leq B_\beta$ for all $k$, on $[K]\times\mathcal Z$, and the latter covers $\mathcal H$ on $\mathcal Z\times[-M_g,M_g]^d$. For source learning, set
\begin{equation}
 \mathcal A_g(T)=\inf_{G\in\mathcal G}\sup_{\bz\in\mathcal Z}\|G(\bz)-g_T(\bz)\|_2^2,
 \qquad
 E_{\factoridx{\mathrm S}}(t)=\mathcal A_g(T)+L_g^2\bar a_{\factoridx{\mathrm S}}(t)
 +\mathfrak C_{\factoridx{\mathrm S}}(t)+\varepsilon_{\factoridx{\mathrm{opt},\mathrm S}}.
 \label{eq:source-approximation-error}
\end{equation}

The bound $E_{\factoridx{\mathrm S}}(t)$ separates the contributions of network approximation $\cA_g(T)$, factor alignment $L_g^2\bar a_{\factoridx{\mathrm S}}(t)$, statistical estimation $\mathfrak C_{\factoridx{\mathrm S}}(t)$, and optimization $\varepsilon_{\factoridx{\mathrm{opt},\mathrm S}}$.

\begin{proposition}[Source prediction error after alignment]
\label{prop:source-prediction-oracle}
Under Condition~\ref{ass:downstream-regularity} and Definition~\ref{def:downstream-networks}, conditional on $\mathcal U$ on $\mathcal E_t^{\factoridx{\mathrm{reg}}}$, with probability at least $1-Ce^{-t}$ over the source labeled data,
\begin{equation}
 \mathcal R_{\factoridx{\mathrm S}}+\hat{\mathcal R}_{\factoridx{\mathrm S}}\leq CE_{\factoridx{\mathrm S}}(t).
 \label{eq:source-prediction-oracle}
\end{equation}
\end{proposition}

For accurate source predictions to determine the shared representation on the target population, the source coefficients must cover all representation directions and the source factor distributions must cover the target distribution.

\begin{assumption}[Source diversity and target coverage]
\label{ass:source-diversity-coverage}
For fixed $\nu>0$ and $\kappa\geq1$,
\begin{equation}
 \lambda_{\min}\left(\frac1K\sum_{k=1}^K\bbeta_k\bbeta_k^\top\right)\geq\nu,
 \qquad \rP_{\bff^{\factoridx{0}}}\leq\kappa \rP_{\bff^{\factoridx{k}}}\quad(1\leq k\leq K).
 \label{eq:source-diversity-coverage}
\end{equation}
The measure inequality means that $\rP_{\bff^{\factoridx{0}}}(A)\leq \kappa \rP_{\bff^{\factoridx{k}}}(A)$ for every measurable set $A$.
\end{assumption}

The first inequality requires the source responses, taken together, to reflect every representation direction with sufficient strength. \cccblue{This diversity condition follows the framework of \citet{he2024representation} and \citet{tripuraneni2020theory}}. The second \cccblue{inequality} prevents regions that are common in the target population from being too rare in any source dataset. It therefore allows source prediction accuracy to control error on the target population. We impose distributional coverage on the common factor space because the observed covariate spaces can differ across datasets\ccblue{, while} the observed-covariate density-ratio condition in \citet{chai2026fine} serves a related role.

For the target predictor $\hat m_0$ defined in Section~\ref{sec:representation-transfer}, the population and empirical signal risks are
\begin{align*}
 \mathcal R_0(\hat m_0)&=\E_0|\hat m_0(\bx_{\factoridx{\mathrm{new}}}^{\factoridx{0}})-m_0(\bff_{\factoridx{\mathrm{new}}}^{\factoridx{0}})|^2,\\
 \hat{\cR}_0(\hm_0) &= \frac{1}{n_0} \sum_{i=1}^{n_0} |\hm_0(\bx^{\factoridx{0}}_i) - m_0(\bff^{\factoridx{0}}_i)|^2.
\end{align*}

Each source prediction is a linear combination of the shared network outputs, with coefficients learned jointly with the network. Thus, accurate source predictions need not make $\hat g$ equal to $g_T$. We compare the learned representation with $g$ through a theoretical linear decoder $A_\beta$. \cccblue{Notice that this decoder is used only in the analysis, and the target network is fitted directly to $(\hbz,\hat g(\hbz))$.} Under Condition~\ref{ass:source-diversity-coverage}, source prediction and alignment errors control the target-population error of $A_\beta\hat g(\hbz)$ relative to $g(f)$ (see Supplementary Proposition~\ref{prop:representation-decoder}). This map depends only on preprocessing and source data and satisfies $\|A_\beta\|_{\mathrm{op}}\leq B_\beta/\sqrt\nu$. 

To assess target approximation, we express $h$ in terms of the network inputs $(\bz,v)$. For a candidate decoder $A$ with $\|A\|_{\mathrm{op}}\leq B_A$, $T^{-1}\bz$ expresses the aligned input in factor coordinates and $A$ linearly transforms the learned representation for comparison with $g(f)$. We define
\begin{equation}
 \begin{aligned}
 h_{T,A}(\bz,v)&=h(T^{-1}\bz,Av),\\
 \mathcal A_h(T,A)&=\inf_{v_0\in\mathcal H}
 \sup_{(\bz,v)\in\mathcal Z\times[-M_g,M_g]^d}|v_0(\bz,v)-h_{T,A}(\bz,v)|^2.
 \end{aligned}
 \label{eq:target-approximation-definition}
\end{equation}
Here $\mathcal A_h(T,A)$ measures how well the target network class $\mathcal H$ can approximate this transformed target function. We choose $B_A\geq B_\beta/\sqrt\nu$, so that $\|A_\beta\|_{\mathrm{op}}\leq B_A$. For $\|A\|_{\mathrm{op}}\leq B_A$, the domain construction ensures that $(T^{-1}\bz,Av)\in\mathcal X_h$ for all $(\bz,v)\in\mathcal Z\times[-M_g,M_g]^d$, so $h_{T,A}$ is defined throughout the approximation domain.

Estimated factor inputs also perturb the learned representation. The Lipschitz constant $L_{\hat g}=\operatorname{Lip}(\hat g)$ measures how much the learned network can amplify these input errors. Its deterministic upper bound $\mathfrak L_g$, determined by the network depth, width, and weight bound, is given in \eqref{eq:downstream-network-stability}.

\Needspace{5\baselineskip}
\begin{theorem}[Target prediction error]
\label{thm:downstream-transfer}
Under the conditions of Proposition~\ref{prop:source-prediction-oracle} and Condition~\ref{ass:source-diversity-coverage}, jointly over all fitting samples with probability at least $1-Ce^{-t}$,
\begin{align}
 \mathcal R_0(\hat m_0)+\hat{\mathcal R}_0(\hat m_0)
 \leq C\Big\{&\mathcal A_h(T,A_\beta)+\mathfrak C_h(t)
       +\varepsilon_{\factoridx{\mathrm{opt},0}}+L_{h,f}^2a_0(t)\notag\\
 &+\frac{L_{h,g}^2}{\nu}
 \big[\kappa E_{\factoridx{\mathrm S}}(t)
       +B_\beta^2 L_{\hat g}^2\{\kappa\bar a_{\factoridx{\mathrm S}}(t)+a_0(t)\}\big]\Big\}.
 \label{eq:downstream-full-risk}
\end{align}
\end{theorem}

The bound separates \cccblue{errors from target approximation, estimation, optimization and} direct factor-alignment, and the contribution of source learning. The source error is multiplied by $L_{h,g}^2$, which measures how strongly the target depends on the learned representation. \cblue{If $L_{h,g}=0$, the target function does not use the representation input. Taking $A=0$ in Proposition~\ref{prop:conditional-target-oracle} then gives a target bound without Condition~\ref{ass:source-diversity-coverage}, and no improvement from source labels is guaranteed by our results.} The factors $1/\nu$ and $\kappa$ account for source diversity and target coverage\cblue{, and} the term involving $L_{\hat g}$ controls amplification of factor errors by the learned network. 

\subsection{Explicit rates and minimax bounds}
\label{sec:downstream-rates}

The final error bound has two leading contributions: target labels learn the target function $h$, while source labels learn the shared representation $g$. We now make these rates explicit under a smooth composition model, and then establish minimax bounds on a shared-signal subclass.

A hierarchical composition builds a function through a fixed number of levels from smooth components, each with a fixed number of inputs. These functions form the class $\mathcal H_{\factoridx{\mathrm{comp}}}(a,\ell,\mathcal P,C)$, where $a$ is the input dimension, $\ell$ is the number of composition levels, $\mathcal P$ records the allowed component smoothness--input dimension pairs, and $C$ is a common smoothness constant. Its recursive construction is given in Supplementary Definition~\ref{def:downstream-holder}. \ccblue{The following condition specifies the smoothness requirements and uniform derivative bounds used to establish our convergence rates.}
\begin{assumption}[H\"older composition regularity]
\label{ass:downstream-composition}
On the domains specified in Condition~\ref{ass:downstream-regularity}, each $g_j$ belongs to $\mathcal H_{\factoridx{\mathrm{comp}}}(r,\ell_g,\mathcal P_g,C)$ on $\mathcal X_g$, and $h$ belongs to $\mathcal H_{\factoridx{\mathrm{comp}}}(r+d,\ell_h,\mathcal P_h,C)$ on $\mathcal X_h$. Define the effective smoothness by $\gamma(\mathcal P)=\min_{(\beta,q)\in\mathcal P}\frac\beta q$. All component smoothness levels satisfy $\beta\geq1$, and $\gamma(\mathcal P_g), \gamma(\mathcal P_h) < \infty$.

Moreover, each $g_j$ and $h$ admits at least one such hierarchical decomposition for which every $q$-variate component function $\phi$ with assigned smoothness $\beta$ satisfies
\begin{equation}
 \max_{\substack{\boldsymbol\alpha\in\mathbb N_0^q\\
                  \|\boldsymbol\alpha\|_1\leq\lfloor\beta\rfloor}}
 \sup_{x\in\mathcal B_\phi}\left|
 \frac{\partial^{\|\boldsymbol\alpha\|_1}\phi}{\partial x^{\boldsymbol\alpha}}(x)
 \right|\leq C_{\factoridx{\mathrm H}}.
 \label{eq:composition-uniform-regularity}
\end{equation}
Here $\mathcal B_\phi\subseteq[-R_{\factoridx{\mathrm H}},R_{\factoridx{\mathrm H}}]^q$ is a fixed compact box containing the range of inputs to $\phi$, and the zeroth derivative is $\phi$ itself. The same finite constants $C_{\factoridx{\mathrm H}}$ and $R_{\factoridx{\mathrm H}}$ apply to all component functions in the chosen decompositions of $g_1,\ldots,g_d,h$. 
\end{assumption}

Write $\gamma_g=\gamma(\mathcal P_g)$ and $\gamma_h=\gamma(\mathcal P_h)$. Each is the smallest ratio of smoothness to input dimension among the corresponding component functions. Such composition assumptions are standard in neural-network approximation theory \citep{kohler2021,fan2024factor,chai2026fine}\cblue{. The additional} common derivative bounds ensure uniform approximation constants.

\begin{theorem}[Explicit rates and sufficient conditions for consistency]
\label{thm:downstream-rates}
Under Conditions~\ref{ass:downstream-regularity}, \ref{ass:source-diversity-coverage}, and~\ref{ass:downstream-composition}, and the alignment conditions stated at the start of Section~\ref{sec:bounds-for-transfer-learning}, take sufficiently large $n_{\factoridx{\mathrm S}}$ and $n_0$. Choose the network depths, clipping levels, and weight caps as in Lemma~\ref{lem:downstream-approximation}, with the widths in \eqref{eq:downstream-network-widths}.
Define
\begin{align}
 \rho_g&=\left(\frac{\log(e n_{\factoridx{\mathrm S}})}{n_{\factoridx{\mathrm S}}}\right)^{2\gamma_g/(2\gamma_g+1)},&
 \rho_h&=\left(\frac{\log(e n_0)}{n_0}\right)^{2\gamma_h/(2\gamma_h+1)},\notag\\
 Q_{\factoridx{\mathrm S}}(t)&=\rho_g+\frac{Kd\log(e n_{\factoridx{\mathrm S}})+t}{n_{\factoridx{\mathrm S}}}
                +L_g^2\bar a_{\factoridx{\mathrm S}}(t)+\varepsilon_{\factoridx{\mathrm{opt},\mathrm S}}.
 \label{eq:downstream-rate-quantities}
\end{align}
With probability at least $1-Ce^{-t}$,
\begin{align}
 \mathcal R_0(\hat m_0)\leq C\Big\{&\rho_h+t/n_0+\varepsilon_{\factoridx{\mathrm{opt},0}}
 +L_{h,f}^2a_0(t)\notag\\
 &+\frac{L_{h,g}^2}{\nu}\big[
 \kappa Q_{\factoridx{\mathrm S}}(t)+B_\beta^2\mathfrak L_g^2
       \{\kappa\bar a_{\factoridx{\mathrm S}}(t)+a_0(t)\}\big]\Big\}.
 \label{eq:downstream-explicit-rate}
\end{align}
Sufficient conditions for consistency are $n_{\factoridx{\mathrm S}},n_0\to\infty$, $Kd\log(e n_{\factoridx{\mathrm S}})/n_{\factoridx{\mathrm S}}\to0$, vanishing optimization errors, and a choice $t\to\infty$ with $t/n_{\factoridx{\mathrm S}}+t/n_0\to0$ such that
\begin{equation}
 (1+\mathfrak L_g^2)\{\bar a_{\factoridx{\mathrm S}}(t)+a_0(t)\}\longrightarrow0.
 \label{eq:downstream-alignment-growth}
\end{equation}
\end{theorem}

In \eqref{eq:downstream-explicit-rate}, $\rho_h$ is the target-function rate and $\rho_g$ is the representation-learning rate contained in $Q_{\factoridx{\mathrm S}}(t)$. The remaining terms account for estimating the source heads, factor alignment, and optimization. The growth condition \eqref{eq:downstream-alignment-growth} requires factor errors to vanish after amplification by the growing source network.

To compare with target-only learning, write $\alpha_j=2\gamma_j/(2\gamma_j+1)$ for $j=g,h$. With fixed regularity constants, $L_{h,g}>0$, and negligible factor-estimation and optimization remainders, the bounds have the following orders, up to logarithmic factors:
\[
 \begin{aligned}
 \text{transfer:}\qquad &n_0^{-\alpha_h}+n_{\factoridx{\mathrm S}}^{-\alpha_g},\\
 \text{target-only:}\qquad &n_0^{-\alpha_h}+n_0^{-\alpha_g}.
 \end{aligned}
\]
The target-only benchmark approximates both $g$ and $h$ in $m_0(f)=h(f,g(f))$ using $n_0$ labels. Source data replace its representation-learning term by $n_{\factoridx{\mathrm S}}^{-\alpha_g}$. If $\gamma_g<\gamma_h$ and $n_{\factoridx{\mathrm S}}/n_0\to\infty$, the transfer bound is faster\cblue{. When} $n_{\factoridx{\mathrm S}}\gtrsim n_0^{\alpha_h/\alpha_g}$, it reaches the target-function order $n_0^{-\alpha_h}$, up to logarithms. If $L_{h,g}=0$, the source-learning terms vanish and this bound guarantees no improvement from source labels.

We \cblue{next} study minimax optimality in a scalar shared-signal model with source regressions $g(f)$ and target regression $\theta g(f)$, where $d=1$ and $\theta\in[1/2,2]$. The function $g$ ranges over a fixed bounded $r$-variate $\beta$-H\"older ball of positive radius with $\beta\geq1$, and we write $\alpha=2\beta/(2\beta+r)$. The sources have equal labeled sample sizes, totaling $n_{\factoridx{\mathrm S}}$. Across datasets, $f\sim\operatorname{Unif}([-1,1]^r)$, and the response errors are i.i.d.\ $\mathcal N(0,\sigma^2)$ with fixed $\sigma^2>0$, independent of all factors and idiosyncratic variables. We use the full model specified in Supplementary Section~\ref{sec:supp-transfer-minimax}, including its covariate-law family $\mathcal P_{\factoridx{\mathrm{sh}}}$ and sampling assumptions. The suprema below range over $\boldsymbol\mu\in\mathcal P_{\factoridx{\mathrm{sh}}}$, $g$, and $\theta$, and $\check m$ denotes any estimator using source and target data.

\begin{theorem}[Minimax bounds for transfer learning]
\label{thm:transfer-minimax}

\emph{(i) Uniform expected-risk upper bound.} Use the source networks and widths of Theorem~\ref{thm:downstream-rates} with $\gamma_g=\beta/r$, and the target class
\[
 \mathcal H_{\factoridx{\mathrm{lin}}}
 =\{(\bz,v)\mapsto\operatorname{clip}_{M_h}(b v):|b|\leq2B_\beta\},
\]
where $M_h$ is large enough that the oracle linear maps are not clipped on the representation-output domain. Suppose $n_{\factoridx{\mathrm S}}\geq n_0$ and, at $t=c\log(e n_0)$ for a sufficiently large fixed $c>1$, the conditions of Theorem~\ref{thm:uniform-alignment} hold and $\max_k\psi_k(t)\leq1$ uniformly over $\mathcal P_{\factoridx{\mathrm{sh}}}$. Let $\bar s_k$ and $\bar\tau_k$ be the prescribed upper bounds on the number of perturbed anchor rows and on the anchor dependence $\tau_{\factoridx{k,\mathcal I}}$ in dataset $k$. Define the remainder bound
\begin{equation}
 \begin{split}
 D_{\factoridx{\mathrm{rem}}}(t)
 := {}&(1+\mathfrak L_g^2)\max_{0\leq k\leq K}
       \left\{\left[\delta_k(t_K)+\bar\tau_k
                    +\frac{\bar s_k}{q}\lambda_k\right]^2+p_k^{-1}\right\}+\varepsilon_{\factoridx{\mathrm{opt},\mathrm S}}+\varepsilon_{\factoridx{\mathrm{opt},0}}.
 \end{split}
 \label{eq:transfer-remainder-envelope}
\end{equation}
Then
\begin{equation}
 \sup_{\boldsymbol\mu,g,\theta}
       \E_{\boldsymbol\mu,g,\theta}\mathcal R_0(\hat m_0)
 \leq C\left\{
       \left(\frac{\log(e n_{\factoridx{\mathrm S}})}{n_{\factoridx{\mathrm S}}}\right)^\alpha
       +\frac{\log(e n_0)}{n_0}+D_{\factoridx{\mathrm{rem}}}(t)\right\}.
 \label{eq:transfer-minimax-upper}
\end{equation}

\emph{(ii) Transfer minimax lower bound.} Under the model conditions above, for sufficiently large $n_{\factoridx{\mathrm S}},n_0$,
\begin{equation}
 \mathfrak M_{\factoridx{\mathrm{tr}}}(n_{\factoridx{\mathrm S}},n_0)
 :=\inf_{\check m}\sup_{\boldsymbol\mu,g,\theta}
       \E_{\boldsymbol\mu,g,\theta}\mathcal R_0(\check m)
 \geq c_1\left\{(n_{\factoridx{\mathrm S}}+n_0)^{-\alpha}+n_0^{-1}\right\}.
 \label{eq:transfer-minimax-lower}
\end{equation}

\emph{(iii) Minimax attainment.} Under the fitting conditions in part~(i), if
\begin{equation}
 D_{\factoridx{\mathrm{rem}}}(t)
 \leq C\left\{(n_{\factoridx{\mathrm S}}+n_0)^{-\alpha}+n_0^{-1}\right\},
 \label{eq:transfer-minimax-remainder}
\end{equation}
then the proposed estimator attains the minimax rate up to logarithmic factors.
\end{theorem}

The two terms in the lower bound correspond to learning the shared function $g$ and estimating the target-specific coefficient $\theta$. Source labels help learn $g$, while $\theta$ must be learned from target labels. When $n_{\factoridx{\mathrm S}}\geq n_0$ and the alignment and optimization remainder satisfies part~(iii), the upper bound matches the lower bound up to logarithmic factors. Since the lower bound applies to every estimator, this establishes the best possible worst-case rate, up to logarithms, on the shared-signal subclass.

\section{Simulation study}
\label{sec:simulation}
  We conduct two experiments under the approximately shared loading model. The first evaluates how accurately the factors can be aligned across sources as the number of unlabeled observations increases. The second examines how alignment affects target prediction through transfer learning as the number of target labels increases. We use $100$ Monte Carlo replications at each sample size. Within each replication, all methods use the same observations and, where applicable, the same training and validation splits. \cblue{Sensitivity analyses for the number of anchor features $q$ and the representation dimension $\hat d$ are presented in Supplementary Sections~\ref{sec:supp-anchor-count} and~\ref{sec:supp-representation-dimension}, respectively.}

  We use $K=5$ sources with $p_k=500+100(k-1)$ covariates and a target with $p_0=1000$. Covariates follow factor models with $r=5$ bounded, correlated factors whose scales differ across datasets. The first $q=20$ covariates are anchors, with four rows of the anchor loading matrix perturbed relative to source~1 in each of the other datasets. Source responses are linear combinations of $d=3$ shared nonlinear features $g(\bff)$. We consider two target settings: a linearly shared target mean $\bbeta_0^\top g(\bff^{\factoridx{0}})$ and an additive residual target mean $\bbeta_0^\top g(\bff^{\factoridx{0}})+\cos(f_2^{\factoridx{0}})+f_5^{\factoridx{0}}$. Response errors are independent Gaussian variables with variance $0.25$.

  We set \cblue{$a_{r,k}=a_s=0.1$ for each $k$} and apply local PCA and AFA using independent covariate-only samples, selecting the anchor penalties by cross-validation. We then learn a shared \cblue{source network $\hat g$} from the labeled source data and hold it fixed while fitting the target network \cblue{$\hat h$} using the aligned target factors and learned features. Full data-generating specifications, network architectures, and tuning and training procedures are given in Supplementary Section~\ref{sec:supp-simulation-settings}.

  \paragraph*{Baselines}
  The proposed method, AFA-TL, uses all observed covariates for local PCA and corrects sparse deviations in the anchor loadings. We compare it with seven alternatives. All transfer methods that use source labels share the same source and target network architectures.
  \begin{itemize}
    \item \textbf{Target-only} fits a scalar-output regression network with four hidden layers of width $300$ to the labeled target observations, using local target PCA factors as inputs.
    \item \textbf{Unaligned TL} supplies each dataset's local PCA factors directly to the source and target networks.
    \item \textbf{AFA-TL (no correction)} fixes $\widehat E_\Delta^{\factoridx{k}}=0$, sets $\widehat M^{\factoridx{k}}=\widehat\Gamma_1^\top\widehat C^{\factoridx{k}}$, and recomputes the common whitening matrix from these maps. Comparison with AFA-TL isolates the effect of correcting deviations in the anchor loadings.
    \item \textbf{Learned-alignment TL} learns a square map $A_k$ for each source from its labels. It uses $\boldsymbol b_k^\top G(A_k\hbf_i^{\factoridx{k}})$ to predict $y_i^{\factoridx{k}}$ and jointly fits the maps, shared network $G$, and source coefficients $\boldsymbol b_k$ by minimizing the MSE loss with SGD, with equal weight assigned to each source and each map initialized at the identity. For the target, it holds $\hat g$ fixed and jointly fits $A_0$ and $H$ in $H(A_0\hbf_i^{\factoridx{0}},\hat g(A_0\hbf_i^{\factoridx{0}}))$, starting from $A_0=\mbI_{\hr}$.
    \item \textbf{Oracle TL} supplies the true factors to both networks, providing a benchmark for prediction when the latent coordinates are observed.
    \item \textbf{Pooled-anchor TL} pools the unlabeled anchor covariates across participating datasets and fits a single PCA map to the pooled sample. Resulting factor estimates use the same coordinates for all datasets without estimating loading deviations.
    \item \textbf{AFA-TL (anchors only)} fits local PCA using only the anchor covariates and then applies the remaining steps of AFA-TL. This comparison isolates the contribution of non-anchor covariates to local factor estimation.
  \end{itemize}

  \paragraph*{Factor alignment evaluation}
  Using only the five sources, this experiment evaluates the factor coordinates supplied to downstream transfer learning. Each source contributes $n_{\factoridx{\mathrm U}}$ covariate-only observations. We draw fresh parameters and samples at each of seven sample sizes: $100$, $200$, $300$, $400$, $500$, $1000$, and $2000$. Among the six methods that estimate source coordinates, only Learned-alignment TL also uses labels, \cblue{with $n_{\factoridx{\mathrm U}}$ labeled observations per source drawn independently of the covariate-only sample. We use $80\%$ of these labels for training and $20\%$ for validation.} We evaluate the estimated coordinates on $n_{\factoridx{\mathrm{test}}}=10{,}000$ independent test observations per source.

  For method $m$, write $\hbf_i^{\factoridx{k,m}}\in\bR^r$ for the estimated coordinates. For Learned-alignment TL, we use $\widehat A_k\hbf_i^{\factoridx{k}}$, the coordinates supplied to the shared network. We measure alignment by
  \begin{equation}
    \label{eq:factor-alignment-mse}
      \operatorname{MSE}_F(m)
      =\inf_{Q\in\bR^{r\times q_m}}
      \frac{1}{K}\sum_{k=1}^K\frac{1}{n_{\factoridx{\mathrm{test}}}}
      \sum_{i=1}^{n_{\factoridx{\mathrm{test}}}}
      \frac{\|Q\hbf_i^{\factoridx{k,m}}-\bff_i^{\factoridx{k}}\|_2^2}{r}.
  \end{equation}
  We estimate $Q$ by least squares using the stacked estimated and true factors from the source test samples. 

\begin{figure}[tbp]
    \centering
    \includegraphics[width=\textwidth]{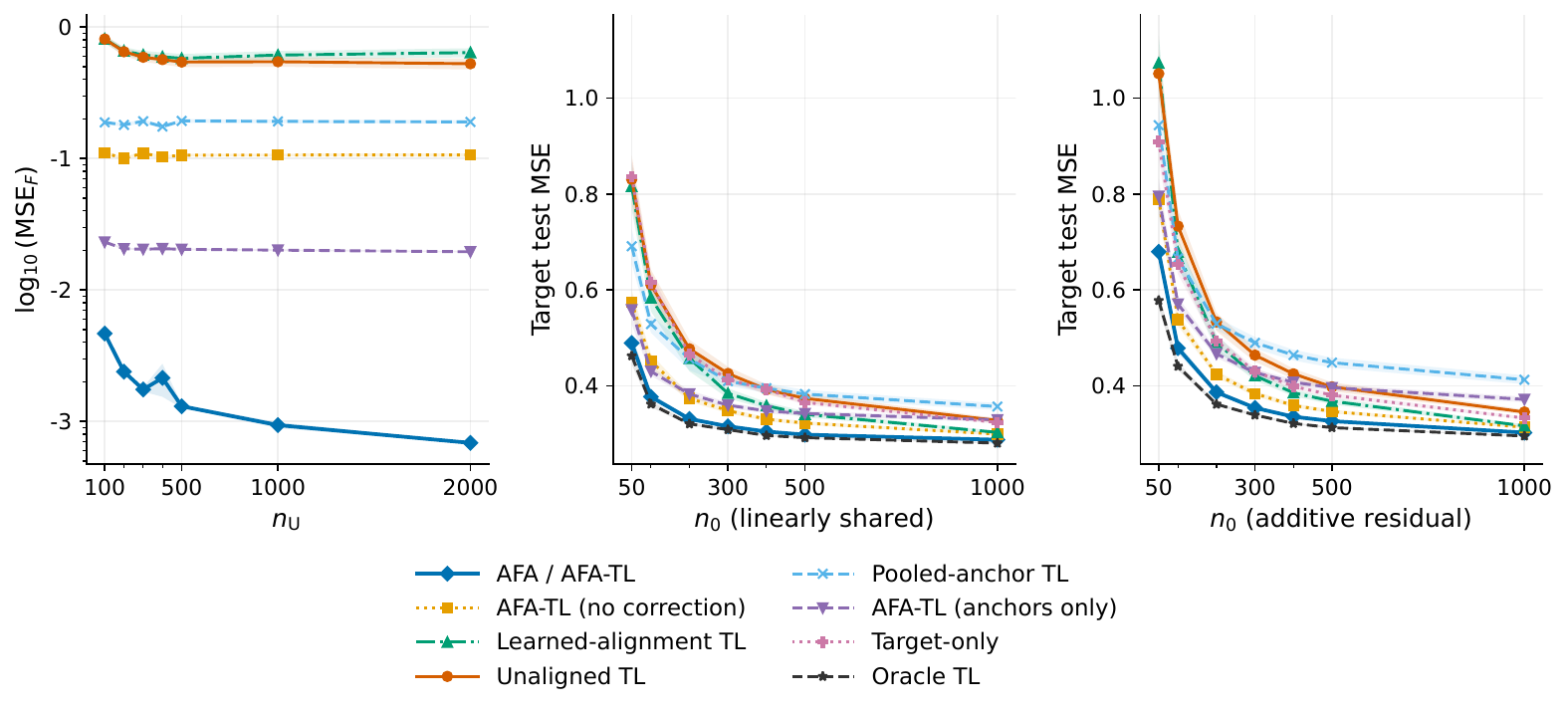}
    \caption{Factor-alignment MSE by unlabeled source sample size $n_{\factoridx{\mathrm U}}$ (left, logarithmic scale) and target test MSE by labeled target sample size $n_0$ for the linearly shared response (center) and the response with additive residual $\cos(f_2^{\factoridx{0}})+f_5^{\factoridx{0}}$ (right). \cblue{In the left panel, Learned-alignment TL additionally uses $n_{\factoridx{\mathrm U}}$ independent labeled observations per source.} Curves show the means over 100 replications, and the bands extend one standard error above and below each mean.}
    \label{fig:simulation_sample_size}
  \end{figure}

  \cblue{AFA achieves the lowest mean alignment MSE at every sample size in Figure~\ref{fig:simulation_sample_size}, with errors of $0.0047$ at $n_{\factoridx{\mathrm U}}=100$ and $0.0007$ at $n_{\factoridx{\mathrm U}}=2000$. At the latter size, the errors are $0.1066$ for AFA-TL (no correction), $0.0196$ for AFA-TL (anchors only), $0.5272$ for Unaligned TL, and $0.6407$ for Learned-alignment TL. Although its labeled sample also grows with $n_{\factoridx{\mathrm U}}$, Learned-alignment TL has nonmonotone mean error and remains well above AFA. These results demonstrate the advantage of separate anchor-based alignment with sparse correction for recovering common factor coordinates.}

  \paragraph*{Transfer learning evaluation}
  We use $500$ labeled observations per source and $100$ covariate-only observations per dataset, and vary the number of target labels over $n_0\in\{50,100,200,300,400,500,1000\}$. We evaluate response MSE on $10{,}000$ independent target test observations.

  Among the methods using observed covariates, AFA-TL achieves the lowest mean target test MSE at all seven sample sizes in both response settings. At $n_0=50$, its MSE is $0.4896$ for the linearly shared target and $0.6800$ for the additive-residual target. \cccblue{Unaligned TL gives $0.8309$ and $1.0513$, respectively, and AFA-TL (no correction) gives $0.5745$ and $0.7895$.} At $n_0=1000$, AFA-TL approaches Oracle TL in both settings ($0.2880$ versus $0.2810$ and $0.3029$ versus $0.2958$). These results demonstrate the need for factor alignment and correction of loading \cblue{deviation}s to improve target transfer, particularly when target labels are scarce.

\section{Real data application}
\label{sec: real data}

We use the Communities and Crime data \citep{redmond2002communities} to predict the violent-crime rate in U.S.\ communities with limited target labels. The data link the 1990 Census, the 1990 Law Enforcement Management and Administrative Statistics (LEMAS) survey, and the 1995 FBI Uniform Crime Reports for 1,994 communities. The response is the number of reported violent crimes per capita, on the $[0,1]$ scale released by the repository. The 319 communities with police survey data form the target dataset. We partition the 1,675 communities without police survey data into four source datasets corresponding to the Northeast ($524$), Midwest ($272$), South ($507$), and West ($372$). The survey covered departments with at least 100 officers and sampled smaller departments, so survey coverage also distinguishes the target population from the source populations.

All four sources share $98$ complete predictors with the target. We use all these $98$ features as anchors. These predictors have the same definitions across domains, although their factor loadings may differ. The target has $22$ additional police measurements, giving $p_0=120$ and $p_k=98$ for each source. We exclude identifiers, the income variable \texttt{OtherPerCap}, which has missing values, and the percentage of officers assigned to drug units, which is coded zero throughout the sources. All retained covariate panels and responses are complete. After each random split, we compute domain-specific predictor means using only the training communities in each domain. We subtract this fixed vector of training means from all training, validation, and test observations in the same domain. Apart from centering, predictors retain their released \cccblue{scales}, and the response is used as released.

For each of 100 random splits, we allocate $n_0=50$ target labels between training ($40$) and validation ($10$), and evaluate prediction on the remaining $269$ communities. Within each source, approximately $80\%$ of communities are used for training and $20\%$ for validation, giving training/validation counts of $419/105$, $218/54$, $406/101$, and $298/74$ in the regional order above. All methods use the same splits. We set the \cblue{thresholds to $a_{r,k}=0.00036$ for each $k$, $a_s=0.02$} and the shared representation dimension to $\hat d=3$. We apply local PCA and AFA to training covariates, take the Northeast as the reference for alignment, and estimate the full whitening transformation from the four sources. We select the anchor penalty $\lambda_k$ and specify the network architectures and training procedures as in Section~\ref{sec:simulation} \cblue{with details provided} in Supplementary Section~\ref{sec:supp-simulation-training}.

\begin{table}[htbp]
  \centering
  \caption{Mean target test root mean squared error (RMSE) and its standard error (SE) over 100 random splits with $n_0=50$ target labels.}
  \label{tab:communities-crime}

\begin{tabular}{@{}lc@{}}
\toprule
Method & RMSE $\pm$ SE \\
\midrule
AFA-TL & $0.226 \pm 0.002$ \\
AFA-TL (no correction) & $0.227 \pm 0.002$ \\
Learned-alignment TL & $0.244 \pm 0.002$ \\
Unaligned TL & $0.243 \pm 0.002$ \\
Pooled-anchor TL & $0.241 \pm 0.003$ \\
AFA-TL (anchors only) & $0.226 \pm 0.002$ \\
Target-only & $0.243 \pm 0.003$ \\
\bottomrule
\end{tabular}
\end{table}

Table~\ref{tab:communities-crime} shows that AFA-TL achieves a mean target RMSE of 0.226, compared with 0.243 for both Unaligned TL and Target-only. Although correcting anchor-loading deviations and using additional covariates yield little additional improvement here, the AFA-TL variants still achieve lower mean RMSEs than Unaligned TL and Pooled-anchor TL, supporting the predictive value of the proposed alignment approach in this application.

\section{Discussion}
\label{sec: discussin}

  AFA-TL aligns local PCA factors across heterogeneous covariate panels using approximately shared anchor loadings while correcting sparse deviations. It learns a shared representation from the sources and combines it with aligned target factors for prediction. Our theory bounds alignment and prediction errors, shows that misalignment can cause persistent approximation error with a fixed representation dimension, and establishes minimax optimality up to logarithmic factors in a shared-signal subclass under the stated conditions. Simulations and the Communities and Crime application support its predictive benefits when target labels are limited.

  For a fixed overestimated representation dimension $\hat d\geq d$, the upper bounds in Theorem~\ref{thm:downstream-rates} retain the same rate orders. The extension uses a rectangular decoder $A_\beta=C_\beta^\dagger\widehat C_\beta\in\bR^{d\times\hat d}$, zero padding of source approximants and coefficients, and adjusted network dimensions and domains. Under the same regularity conditions on these domains, constants may depend on $\hat d$. For the unaligned comparison in Proposition~\ref{prop:unaligned-positive-gap}, the spectral tail becomes $\sum_{j=\hat d+1}^K\lambda_j(S_\mu)$, which remains positive precisely when $\hat d<\operatorname{rank}(S_\mu)$.

  Future work could extend the framework to estimation and inference in multi-source linear and generalized linear models with shared coefficient structure. Another direction is alignment for multimodal data with few or no anchor features. Extending AFA-TL to factor-augmented time-series forecasting and dynamic panel models also requires accounting for temporal and cross-sectional dependence. In multi-source economic datasets, for example, factors and idiosyncratic disturbances may be serially dependent, while common macroeconomic shocks can induce dependence across regions.





\begingroup
\small
\setlength{\bibsep}{0pt}
\renewcommand{\baselinestretch}{1.75}\selectfont
\putbib[citation]
\endgroup
\end{bibunit}

\clearpage
\begingroup
\begin{bibunit}[abbrvnat]
\spacingset{1.2}
\makeatletter
\def\hyper@natlinkstart#1{%
  \Hy@backout{supp.#1}%
  \hyper@linkstart{cite}{cite.supp.#1}%
  \def\hyper@nat@current{supp.#1}%
}
\def\hyper@natlinkbreak#1#2{%
  \hyper@linkend#1\hyper@linkstart{cite}{cite.supp.#2}%
}
\def\hyper@natanchorstart#1{%
  \Hy@raisedlink{\hyper@anchorstart{cite.supp.#1}}%
}
\makeatother
\setcounter{section}{0}
\renewcommand{\thesection}{S.\arabic{section}}
\renewcommand{\theHsection}{supp.\arabic{section}}
\renewcommand{\theHsubsection}{\theHsection.\arabic{subsection}}
\renewcommand{\theHtheorem}{\theHsection.\arabic{theorem}}
\setcounter{equation}{0}
\renewcommand{\theequation}{S.\arabic{equation}}
\renewcommand{\theHequation}{supp.equation.\arabic{equation}}
\setcounter{figure}{0}
\renewcommand{\thefigure}{S.\arabic{figure}}
\renewcommand{\theHfigure}{supp.figure.\arabic{figure}}
\setcounter{table}{0}
\renewcommand{\thetable}{S.\arabic{table}}
\renewcommand{\theHtable}{supp.table.\arabic{table}}

\begin{center}
{\Large\bfseries Supplementary Material to\\[0.5em]
``Anchor-Based Factor Alignment for Transfer Learning with Heterogeneous Covariates''\par}
\if1\anon
  \medskip
  Yuwen Long and Yin Xia
\fi
\end{center}
\vspace{2\baselineskip}

\noindent \textbf{Abstract.} In this supplementary material, Section~\ref{sec:supp-preliminaries} defines the smoothness and network classes, and Section~\ref{sec:example} illustrates the approximation error caused by \cccblue{unaligned factors}. Sections~\ref{sec:supp-alignment}--\ref{sec:supp-downstream} contain auxiliary results and proofs for alignment and transfer learning. Section~\ref{sec:supp-anchor-computation} describes alignment computation, Section~\ref{sec:supp-simulation-settings} gives simulation and training settings, and Section~\ref{sec:supp-sensitivity} reports sensitivity analyses for the anchor count and representation dimension.

\section{H\"older smoothness and ReLU networks}
\label{sec:supp-preliminaries}

  \begin{definition}[H\"older smoothness]
  \label{def:holder smoothness}
    Let $\beta>0$ and $C>0$. A $q$-variate function $\phi$ is $(\beta,C)$-smooth if, for every multi-index $\boldsymbol\alpha\in\mathbb N_0^q$ with $\|\boldsymbol\alpha\|_1=\lfloor\beta\rfloor$, the partial derivative $\partial^{\lfloor\beta\rfloor}\phi/\partial x^{\boldsymbol\alpha}$ exists and satisfies
    \[
    \left|
    \frac{\partial^{\lfloor\beta\rfloor}\phi}{\partial x^{\boldsymbol\alpha}}(x)
    -\frac{\partial^{\lfloor\beta\rfloor}\phi}{\partial x^{\boldsymbol\alpha}}(z)
    \right|
    \leq C\|x-z\|_2^{\beta-\lfloor\beta\rfloor}
    \]
    for all distinct $x,z$ in its domain. Denote the class of all such functions by $\mathcal F_{q,\beta,C}$, suppressing the domain in the notation. Here $\lfloor\beta\rfloor$ denotes the largest integer no greater than $\beta$. When $\beta$ is an integer, the right-hand side is $C$ and the condition bounds the oscillation of the derivatives of order $\beta$.
  \end{definition}

  \begin{definition}[Deep ReLU network classes]
  \label{def:downstream-networks}
    Let $L\geq1$ and let $d_0,\ldots,d_{L+1}$ be positive integers. A deep ReLU network with $L$ hidden layers is a map $F:\bR^{d_0}\to\bR^{d_{L+1}}$ of the form
    \[
      F=\mathcal L_{L+1}\circ\bar\sigma_L\circ\mathcal L_L
         \circ\cdots\circ\bar\sigma_1\circ\mathcal L_1,
    \]
    where, for $\ell=1,\ldots,L+1$,
    \[
      \mathcal L_\ell(\boldsymbol z)=W_\ell\boldsymbol z+\boldsymbol b_\ell,
      \qquad W_\ell\in\bR^{d_\ell\times d_{\ell-1}},
      \qquad \boldsymbol b_\ell\in\bR^{d_\ell}.
    \]
    For each hidden layer $\ell=1,\ldots,L$, the map $\bar\sigma_\ell:\bR^{d_\ell}\to\bR^{d_\ell}$ applies the ReLU activation $\sigma(u)=\max\{u,0\}$ coordinatewise. Thus $d_\ell$ is the width of the $\ell$th hidden layer, and $\mathcal L_{L+1}$ is the affine output layer. The matrices $W_\ell$ and vectors $\boldsymbol b_\ell$ are the weight matrices and bias vectors, respectively.

    Let $\mathcal N_{\factoridx{\mathrm{NN}}}(a,b;L,N,W,M)$ be the class of fully connected ReLU networks with input dimension $a$, output dimension $b$, $L\geq1$ hidden layers of width $N$, all weights and biases bounded in absolute value by $W\geq1$, and coordinatewise output clipping to $[-M,M]$. The clipping operator is defined by $\operatorname{clip}_M(u)=\max\{-M,\min\{u,M\}\}$. This class consists of the maps $\operatorname{clip}_M\circ F$ with $d_0=a$, $d_{L+1}=b$, $d_1=\cdots=d_L=N$, and $\|W_\ell\|_{\max}\vee\|\boldsymbol b_\ell\|_\infty\leq W$ for every $\ell=1,\ldots,L+1$, where clipping acts coordinatewise on the output.
  \end{definition}

\section{An example of unalignment gap}
\label{sec:example}

In this section, we provide an example where unalignment causes positive approximation gap while our alignment method gives exact approximation.

\begin{example}[Different whitening scales and a shared scalar regression]
\label{example}

Take $K=2$, $r=d=1$, $B^{\factoridx{k}}=\mathbf1_{p_k}$ and $\bu^{\factoridx{k}}=0$ for $k=0,1,2$, with any $1\leq q\leq\min_kp_k$. Here, $\mathbf1_{p}$ is a $p$-dimensional vector with all entries being 1. All anchor loadings are shared exactly, so $\BS=\mathbf1_q$ and $\Delta^{\factoridx{k}}=0$. Let
\[
 f^{\factoridx{0}},f^{\factoridx{1}}\sim\operatorname{Unif}[-1,1],\qquad
 f^{\factoridx{2}}\sim\operatorname{Unif}[-2,2],\qquad
 \cblue{g(z)=z+z^2},\qquad \beta_1=\beta_2=1,
\]
with independent observations and datasets. Choose positive leading eigenvectors for both population and sample PCA, and orient the reference singular vector positively. These choices satisfy the factor, anchor, and regression conditions, with sufficiently large fixed function bounds, source diversity $\nu=1$, and target coverage $\kappa=2$.

First consider population PCA, taking the positive leading eigenvector in every dataset. The source coordinates are $w^{\factoridx{1}}=\sqrt3 f^{\factoridx{1}}$ and $w^{\factoridx{2}}=\sqrt3 f^{\factoridx{2}}/2$, both distributed as $\mu=\operatorname{Unif}[-\sqrt3,\sqrt3]$. Their signal functions are
\[
 m_1(w)=\frac{w}{\sqrt3}+\frac{w^2}{3},
 \qquad
 m_2(w)=\frac{2w}{\sqrt3}+\frac{4w^2}{3}.
\]
The best shared scalar representation has strictly positive approximation error
\begin{equation}
 \Delta_1(\mu)=\frac{19-\sqrt{346}}{15}>0.
 \label{eq:whitening-example-population-gap}
\end{equation}
The error remains bounded away from zero for sample PCA. Use common eigenvalue thresholds $a_{r,k}=a_r\in(0,1/4)$ and singular-value threshold $a_s\in(0,1/2)$. With probability at least
\begin{equation}
 1-2\sum_{k=0}^2\exp\{-n_{\factoridx{k,\mathrm U}}/72\},
 \label{eq:whitening-example-probability}
\end{equation}
the procedure selects $\hr=\hat s=1$, and every unaligned shared scalar representation with scalar linear heads has source signal risk
\begin{equation}
 \mathcal R_{\factoridx{\mathrm S}}^{\factoridx{\mathrm{un}}}
 \geq c_{\factoridx{\mathrm{ex}}}:=\frac{(1-1/\sqrt2)^2}{404}>0.
 \label{eq:whitening-example-sample-gap}
\end{equation}
On the same event, the proposed anchor alignment gives $\widehat H^{\factoridx{k}}\bx^{\factoridx{k}}=T f^{\factoridx{k}}$ exactly for all three datasets and one common nonzero scalar $T$. Thus the ideal aligned signals admit a shared scalar representation with zero approximation error.
\end{example}

\begin{proof}[Verification of the example]
The loadings satisfy $B^{\factoridx{k}\top}B^{\factoridx{k}}=p_k$ and $B^{\factoridx{\rS}\top}\BS=q$, while the weak-dependence terms are zero. The factor variances are $1/3,1/3,4/3$, respectively, and the factors are bounded. Every sparse support is empty, so the cone in Condition~\ref{ass:anchor-geometry}(ii) contains only zero. The target law equals the first source law and is dominated by twice the second source law, proving the coverage assertion. The polynomial $g$ and the chosen $h$ have bounded Lipschitz extensions on the fixed compact boxes used in the theory.

For population PCA, the leading eigenvector is $\mathbf1_{p_k}/\sqrt{p_k}$ and the leading eigenvalue is $p_k\E[(f^{\factoridx{k}})^2]$. The displayed coordinates follow. Under $\mu$, the functions $w/\sqrt3$ and $w^2/3$ are orthogonal with squared norms $1/3$ and $1/5$. Hence
\[
 S_\mu=\frac1{30}\begin{pmatrix}8&22\\22&68\end{pmatrix},
 \qquad
 \lambda_{2}(S_\mu)=\frac{19-\sqrt{346}}{15}.
\]
Proposition~\ref{prop:unaligned-approximation} gives \eqref{eq:whitening-example-population-gap}.

For sample PCA, define the theoretical sample root mean squares
\[
 \hat\sigma_k^2=\frac1{n_{\factoridx{k,\mathrm U}}}
       \sum_{i=1}^{n_{\factoridx{k,\mathrm U}}}(f_{\factoridx{i,\mathrm U}}^{\factoridx{k}})^2,
 \qquad k=0,1,2,
\]
and the event
\[
 \mathcal B=
 \{\hat\sigma_0^2,\hat\sigma_1^2\in[1/4,1/2],\quad
      \hat\sigma_2^2\in[1,2]\}.
\]
The variables $(f^{\factoridx{0}})^2$, $(f^{\factoridx{1}})^2$, and $(f^{\factoridx{2}}/2)^2$ all lie in $[0,1]$ and have mean $1/3$. Hoeffding's inequality bounds the probability that each corresponding sample mean lies outside $[1/4,1/2]$ by $2\exp\{-n_{\factoridx{k,\mathrm U}}/72\}$. A union bound proves \eqref{eq:whitening-example-probability} for $\mathcal B$.

On $\mathcal B$, the sample covariance of dataset $k$ is
$\hat\sigma_k^2\mathbf1_{p_k}\mathbf1_{p_k}^\top$.
It has exactly one nonzero eigenvalue $p_k\hat\sigma_k^2>p_k a_r$. Thus all \cblue{local} ranks, including the target rank, and their minimum equal one. The fitted factors and anchor coefficients are
\[
 \hbf^{\factoridx{k}}(\bx^{\factoridx{k}})=f^{\factoridx{k}}/\hat\sigma_k,
 \qquad \hC^{\factoridx{k}}=\hat\sigma_k\mathbf1_q.
\]
The sole singular value of $\hC^{\factoridx{1}}$ is $\sqrt q\,\hat\sigma_1>\sqrt q\,a_s$, proving $\hat s=1$.

Hold the fitting samples fixed on $\mathcal B$ and set $\mu_*=\operatorname{Unif}[-1,1]$. The fitted factors in the two sources have uniform distributions on intervals with half-widths $1/\hat\sigma_1$ and $2/\hat\sigma_2$, respectively. Both intervals contain $[-1,1]$, and their densities relative to $\mu_*$ on that interval are $\hat\sigma_1$ and $\hat\sigma_2/2$, both at least $1/2$. Therefore both distributions dominate $\mu_*/2$. Their conditional regression functions are
\[
 m_k(w)=\hat\sigma_k w+\hat\sigma_k^2w^2,
 \qquad k=1,2.
\]
Let $S_*$ be their normalized Gram matrix under $\mu_*$. Orthogonality of $w$ and $w^2$, whose squared norms are $1/3$ and $1/5$, gives
\begin{align*}
 \det(S_*)&=\frac{\hat\sigma_1^2\hat\sigma_2^2
                  (\hat\sigma_2-\hat\sigma_1)^2}{60},\\
 \operatorname{tr}(S_*)&=
       \frac{\hat\sigma_1^2+\hat\sigma_2^2}{6}
       +\frac{\hat\sigma_1^4+\hat\sigma_2^4}{10}
       \leq\frac{101}{120}.
\end{align*}
Since $\hat\sigma_1\geq1/2$, $\hat\sigma_2\geq1$, and
$\hat\sigma_2-\hat\sigma_1\geq1-1/\sqrt2$ on $\mathcal B$,
\[
 \lambda_{\min}(S_*)
 =\frac{\det(S_*)}{\lambda_{\max}(S_*)}
 \geq\frac{\det(S_*)}{\operatorname{tr}(S_*)}
 \geq\frac{(1-1/\sqrt2)^2}{202}.
\]
Applying \eqref{eq:unaligned-overlap-lower} with $c_{\factoridx{\mathrm{ov}}}=1/2$ proves \eqref{eq:whitening-example-sample-gap}. This argument applies to any square-integrable scalar representation and arbitrary scalar heads. If a measurable representation yields finite risk with at least one nonzero head, domination and boundedness of $m_k$ imply that it is in $L^2(\mu_*)$, and zero heads or infinite risk satisfy the lower bound directly. 

Finally, take $\widehat\Gamma_1=\mathbf1_q/\sqrt q$. For $k\ne1$ and any positive correction penalty, $\widehat E_\Delta^{\factoridx{k}}=0$ and $\widehat M^{\factoridx{k}}=\sqrt q\,\hat\sigma_k$ give zero residual and zero penalty in \eqref{eq:two-stage-coefficient-objective}. Every minimizer must therefore have this same pair. The reference convention gives the same formula for $\widehat M^{\factoridx{1}}$. Consequently,
\[
 \widehat D=\left\{\frac q2
             (\hat\sigma_1^2+\hat\sigma_2^2)\right\}^{-1/2},
 \qquad
 \widehat D\widehat M^{\factoridx{k}}\hbf^{\factoridx{k}}(\bx^{\factoridx{k}})
 =\frac{\sqrt2}{\sqrt{\hat\sigma_1^2+\hat\sigma_2^2}}f^{\factoridx{k}}
 =T f^{\factoridx{k}}.
\]
The common scalar $T$ is bounded above and away from zero on $\mathcal B$. Taking $G_*(z)=g(z/T)$ and both source heads equal to one gives zero ideal aligned approximation error, as claimed.
\end{proof}

\section{Proofs for anchor-based factor alignment}
\label{sec:supp-alignment}

In this section, we prove Proposition~\ref{prop:dimension-recovery}, Proposition~\ref{prop:anchor-coefficients} and Theorem~\ref{thm:uniform-alignment}. We first establish auxiliary results of local PCA estimation, which will be used in the subsequent development.

\subsection{Local PCA auxiliary results}
\label{sec:supp-local-pca}

For the local PCA results and their proofs, define the signal covariance and the population and fitted loading-space projections by
\[
 \begin{aligned}
 \Sigma_{\factoridx{\mathrm{sig}}}^{\factoridx{k}}&=B^{\factoridx{k}}\Sigma_f^{\factoridx{k}} B^{\factoridx{k}\top},\qquad
 P_B^{\factoridx{k}}=B^{\factoridx{k}}(B^{\factoridx{k}\top}B^{\factoridx{k}})^{-1}B^{\factoridx{k}\top}, \qquad \widehat P^{\factoridx{k}}&=\hV^{\factoridx{k}}\hV^{\factoridx{k}\top}.
 \end{aligned}
\]

\begin{proposition}[Local PCA under weak dependence]
  \label{prop:local-pca}
  Suppose parts (i)--(iv) of Condition~\ref{ass:factor-regularity} hold and $\hr=r$. For any fixed $k\in\{0,\ldots,K\}$ and $t\geq1$ with $\delta_k(t)\leq c$, the following statements hold jointly with probability at least $1-Ce^{-t}$ over $\cD_{\factoridx{k,\mathrm U}}$:
  \begin{enumerate}
    \item The covariance, eigenvalues, and loading subspace satisfy
    \begin{align}
      p_k^{-1}\|\hSigma_X^{\factoridx{k}}-\Sigma_{\factoridx{\mathrm{sig}}}^{\factoridx{k}}\|_F
        &\leq C\delta_k(t),\notag\\
      cp_k\leq\hat\lambda_r^{\factoridx{k}}\leq\hat\lambda_1^{\factoridx{k}}&\leq Cp_k,\notag\\
      \|\widehat P^{\factoridx{k}}-P_B^{\factoridx{k}}\|_F&\leq C\delta_k(t),
      \label{eq:local-pca-spectral}
    \end{align}
    where $\hat\lambda_j^{\factoridx{k}}$ is the $j$th diagonal entry of $\hLambda^{\factoridx{k}}$.
    \item The local coordinate transformation is invertible, with
    \begin{align}
      c\leq\sigma_{\min}(\widehat R^{\factoridx{k}})
        &\leq\sigma_{\max}(\widehat R^{\factoridx{k}})\leq C,\notag\\
      \|\widehat L^{\factoridx{k}}\|_{\mathrm{op}}&\leq Cp_k^{-1/2},\notag
      \\ \|\widehat L^{\factoridx{k}}\|_{\max}&\leq Cp_k^{-1},\notag\\
      \|\widehat R^{\factoridx{k}}\Sigma_f^{\factoridx{k}}\widehat R^{\factoridx{k}\top}-\mathbf I_r\|_{\mathrm{op}}
        &\leq C\delta_k(t),\notag\\
      p_k^{-1/2}\|\hB^{\factoridx{k}}-B^{\factoridx{k}}(\widehat R^{\factoridx{k}})^{-1}\|_F
        &\leq C\delta_k(t).
      \label{eq:local-pca-conditioning}
    \end{align}
    \item For a fresh observation $(\bx_{\factoridx{\mathrm{new}}}^{\factoridx{k}},\bff_{\factoridx{\mathrm{new}}}^{\factoridx{k}},\bu_{\factoridx{\mathrm{new}}}^{\factoridx{k}})$ independent of $\cD_{\factoridx{k,\mathrm U}}$,
    \begin{align}
      \hbf^{\factoridx{k}}(\bx_{\factoridx{\mathrm{new}}}^{\factoridx{k}})&=\widehat R^{\factoridx{k}}\bff_{\factoridx{\mathrm{new}}}^{\factoridx{k}}+\widehat L^{\factoridx{k}}\bu_{\factoridx{\mathrm{new}}}^{\factoridx{k}},\notag\\
      \E\!\left[\|\hbf^{\factoridx{k}}(\bx_{\factoridx{\mathrm{new}}}^{\factoridx{k}})-\widehat R^{\factoridx{k}}\bff_{\factoridx{\mathrm{new}}}^{\factoridx{k}}\|_2^2
        \mid\cD_{\factoridx{k,\mathrm U}}\right]&\leq C/p_k.
      \label{eq:local-pca-fresh-error}
    \end{align}
    This applies to the independent labeled and test observations. On the PCA-fitting sample,
    \begin{equation}
      \frac1{n_{\factoridx{k,\mathrm U}}}\sum_{i=1}^{n_{\factoridx{k,\mathrm U}}}
      \|\hbf_{\factoridx{i,\mathrm U}}^{\factoridx{k}}-\widehat R^{\factoridx{k}}\bff_{\factoridx{i,\mathrm U}}^{\factoridx{k}}\|_2^2
      \leq C\delta_k(t)^2.
      \label{eq:local-pca-fitting-error}
    \end{equation}
  \end{enumerate}
\end{proposition}

\begin{proof}

We first prove part~(i). To ease notation, we fix $k$ and suppress its superscript. Write $m=n_{\factoridx{k,\mathrm U}}$, $p=p_k$, and $\delta=\delta_k(t)$. The factor covariance is retained in $\Sigma_{\factoridx{\mathrm{sig}}}=B\Sigma_fB^\top$. To apply Lemma~4 in the supplementary material of \citet{fan2024factor}, use $\tilde{\bff}=\Sigma_f^{-1/2}\bff$ and $\widetilde B=B\Sigma_f^{1/2}$. Their boundedness and pervasiveness conditions hold with modified constants because $r$ is fixed and $\Sigma_f$ is uniformly well-conditioned. Moreover,
\[
  \widetilde B\,\E(\tilde{\bff}\bu^\top)=B\Sigma_{fu},
  \qquad \widetilde B\widetilde B^\top=\Sigma_{\factoridx{\mathrm{sig}}}.
\]
That lemma gives
\begin{equation}
  \|\mathcal E\|_F\leq Cp \delta,
  \label{eq:local-pca-deviation-event}
\end{equation}
with probability at least $1-Ce^{-t}$, where $\mathcal E=\hSigma_X-\Sigma_{\factoridx{\mathrm{sig}}}$.

Write $A=B\Sigma_{f}^{1/2}$, then $\Sigma_{\sig}=AA^\top$, which has the same nonzero eigenvalues as $A^\top A = \Sigma_f^{1/2}B^\top B \Sigma_f^{1/2}$. By Condition~\ref{ass:factor-regularity}, the nonzero eigenvalues of $\Sigma_{\factoridx{\mathrm{sig}}}$ lie in $[cp,Cp]$. By Weyl's inequality,
$$
  \abs{\lambda_j(\hSigma_X)-\lambda_j(\Sigma_{\sig})} \leq \norm{\cE}_{op}\leq \norm{\cE}_F, \quad j=1,\cdots,r. 
$$
Therefore, \eqref{eq:local-pca-deviation-event} yield the eigenvalue bounds when $\delta$ is sufficiently small. 

Since $(\mbI_p-P_B)B=0$, we have $(\mbI_p - P_B)\Sigma_{\sig}=0$. Therefore, $(\mbI_p-P_B)\cE \hV = (\mbI_p-P_B)\hV\hLambda$. This equation gives
$$
  (\mathbf I_p-P_B)\hV
   =(\mathbf I_p-P_B)\mathcal E\hV\hLambda^{-1}.
$$
Hence $\|(\mathbf I_p-P_B)\hV\|_F\leq \norm{\mbI_p-P_B}_{\op} \norm{\cE}_F \norm{\hV}_{\op} \norm{\hLambda^{-1}}_{\op} \leq C\delta$. Notice that 
\[
\begin{aligned}
\norm{\hP-P_B}_F^2
 &= \tr\left( \left( \hV \hV^\top -P_B \right)^\top \left( \hV \hV^\top - P_B\right) \right)\\
 &= \tr(\hV\hV^\top +P_B - 2\hV\hV^\top P_B)\\
 &= 2(r-\tr(\hV\hV^\top P_B)).
\end{aligned}
\]
However, $\norm{(\mbI_p-P_B)\hV}^2_F = r-\tr(\hV\hV^\top P_B)$. Therefore, we have $\|\widehat P-P_B\|_F^2=2\|(\mathbf I_p-P_B)\hV\|_F^2\leq C\delta^2$.
This concludes the proof of the first statement.

We now prove part~(ii). By construction, $\widehat L\hSigma_X\widehat L^\top=\mathbf I_r$. Therefore
\begin{equation}
  \widehat R\Sigma_f\widehat R^\top
  =\mathbf I_r-\widehat L\mathcal E\widehat L^\top,
  \label{eq:local-pca-coordinate-identity}
\end{equation}
Using the first statement, 
\begin{equation}
  \|\widehat L\mathcal E\widehat L^\top\|_{\mathrm{op}} \leq \norm{\hV}^2_{\op} \norm{\hLambda^{-1/2}}_{\op}^2\norm{\cE}_{op}
  \leq\frac{\|\mathcal E\|_F}{\hat\lambda_r}
  \leq C\delta,
  \label{eq: op-norm bound of LEL}
\end{equation}

which gives $\norm{\hR\Sigma_f\hR^\top-\mbI_r}_{\op} \leq C\delta$. Therefore, using Weyl's inequality for $C\delta$ sufficiently small, this proves the singular value bounds on $\widehat R$ and its invertibility. Also $\|\widehat L\|_{\mathrm{op}}=\norm{\hLambda^{-1/2} \hV^\top}_{\op}= \hat\lambda_r^{-1/2}\leq Cp^{-1/2}$. Since $\hSigma_X$ is positive semidefinite and the coordinates of $\bx$ are bounded,
$$
C\geq (\hSigma_X)_{jj} \geq \sum_{l=1}^r \hlambda_l (\hV_{jl})^2 \geq \hat\lambda_a(\hV_{ja})^2, \quad a=1,\cdots,r.
$$
Using $\abs{\widehat L_{aj}}=\abs{\hlambda_a^{-1/2}\hV_{ja}}$, we have $|\widehat L_{aj}|\leq\frac{\sqrt{(\hSigma_X)_{jj}}}{\hat\lambda_a} \leq C/p$. Therefore, $\norm{\hL}_{\max}\leq C/p$. Finally, $\hB\widehat R=\widehat PB$ and $P_BB=B$ imply the exact identity
\begin{equation}
  \hB-B\widehat R^{-1} = (\hP B - B)\hR^{-1} =(\widehat P-P_B)B\widehat R^{-1}.
  \label{eq:local-pca-loading-identity}
\end{equation}
Using $\|B\|_{\mathrm{op}}\leq C\sqrt p$ from Condition~\ref{ass:factor-regularity} and $\norm{\hP-P_B}_{F}\leq C\delta$ from the first statement proves the Frobenius loading bound.

We finally prove part~(iii). For an independent observation, the factor decomposition gives
$\hbf(\bx_{\factoridx{\mathrm{new}}})-\widehat R\bff_{\factoridx{\mathrm{new}}}=\widehat L\bu_{\factoridx{\mathrm{new}}}$ exactly. Bounded noise variances and weak dependence imply $\sum_{j,\ell}|(\Sigma_u)_{j\ell}|\leq Cp$. Conditional on $\cD_{\factoridx{k,\mathrm U}}$,
\begin{equation}
    \E\|\widehat L\bu_{\factoridx{\mathrm{new}}}\|_2^2
   =\operatorname{tr}(\widehat L\Sigma_u\widehat L^\top)
   \leq C\norm{\hL}_{\max}^2
       \sum_{j,\ell}|(\Sigma_u)_{j\ell}|
   \leq C/p,
\label{eq:local noise bound}
\end{equation}
where the conditional expectation integrates only the fresh observation.

For the fitting sample, we still have the exact factor decompositions. Let $\mbU$ have rows $\bu_{\factoridx{i,\mathrm U}}^\top$, and write $B^+=(B^\top B)^{-1}B^\top$. The identities $P_B=BB^+$ and $\widehat R=\widehat L B$ give $\widehat L=\widehat RB^++\widehat L(\mathbf I_p-P_B)$. We also have
\[
  \|\widehat L(\mathbf I_p-P_B)\|_{\mathrm{op}}=\norm{\hL (\hP-P_B)}_{\op}\leq \norm{\widehat L}_{\op} \norm{\hP-P_B}_{\op}\leq C\delta/\sqrt p.
\]
Consequently,
\begin{equation}
\begin{aligned}
  \frac1m\|\mbU\widehat L^\top\|_F^2 &= \frac1m\norm{\mbU\left(\hR B^+ + \hL(\mbI_p-P_B)\right)^\top}_F^2 \\
  &\leq \frac2m \left[ \norm{\hR B^+ \mbU^\top}_F^2 + \norm{\hL(\mbI_p-P_B)\mbU^\top}_F^2 \right] \\
  &\leq \norm{\hR}^2_{\op} \frac2m \sum_{i=1}^m \norm{B^+\bu_{\factoridx{i,\mathrm U}}}_2^2 + \frac2m \norm{\hL(\mbI_p-P_B)}^2_{\op}\norm{\mbU}_F^2\\
  &\leq\frac C m\sum_{i=1}^m\|B^+\bu_{\factoridx{i,\mathrm U}}\|_2^2
      +\frac{C\delta^2}{mp}\|\mbU\|_F^2.
\end{aligned}
  \label{eq:local-pca-fitting-decomposition}
\end{equation}
Pervasiveness gives $\|B^+\|_{\mathrm{op}}\leq C/\sqrt p$. Thus the independent variables $Z_i=\|B^+\bu_{\factoridx{i,\mathrm U}}\|_2^2$ satisfy $0\leq Z_i\leq\|B^+\|_{\mathrm{op}}^2\|\bu_{\factoridx{i,\mathrm U}}\|_2^2\leq C$. Moreover,
$$
\E Z_i=\tr(B^+ \Sigma_u B^{+\top})\leq \max_j \norm{B^+_{\cdot, j}}_2^2 \sum_{j,l=1}^p \abs{(\Sigma_u)_{jl}} \leq \frac{C}{p^2}\max_j \norm{B_{j,\cdot}}_2^2 Cp \leq \frac{C}{p},
$$ and $\Var(Z_i)\leq \E Z_i^2 \leq C\E Z_i\leq C/p$. Bernstein's inequality yields
\[
  \frac1m\sum_i Z_i
  \leq C\left(\frac{1}{p}+\sqrt{\frac{t}{mp}}+\frac tm\right)
  \leq C\left(\frac{1}{p}+\frac{t}{m}\right)
\]
with probability at least $1-e^{-t}$. Since $\|\mbU\|_F^2\leq Cmp$, \eqref{eq:local-pca-fitting-decomposition} is bounded by $C(p^{-1}+t/m+\delta^2)\leq C\delta^2$, because $p^{-1}\leq\delta^2$ and $t/m\leq\delta^2$. A union bound for the complements of the PCA concentration event and the Bernstein event gives an event of probability at least \(1-Ce^{-t}\), on which all the claimed bounds hold simultaneously.
\end{proof}

\begin{proposition}[Rowwise loadings and anchor coefficients]
  \label{prop:local-pca-rows}
  Under the assumptions of Proposition~\ref{prop:local-pca}, for a nonempty deterministic set $\mathcal J\subseteq\{1,\ldots,p_k\}$, define
  \[
    \tau_{\factoridx{k,\mathcal J}}
      =\max_{j\in\mathcal J}\|\E(\bff^{\factoridx{k}} u_j^{\factoridx{k}})\|_2.
  \]
  On an event with probability at least $1-Ce^{-t}$ on which the conclusions of that proposition hold,
  \begin{equation}
    \|\{\hB^{\factoridx{k}}-B^{\factoridx{k}}(\widehat R^{\factoridx{k}})^{-1}\}_{\factoridx{\mathcal J,\cdot}}\|_{2,\infty}
    \leq C\{\delta_k(t)+\tau_{\factoridx{k,\mathcal J}}\}.
    \label{eq:local-pca-row-error}
  \end{equation}
  In particular, under the loading decomposition \eqref{eq:approximately-shared-loadings}, let $\mathcal I=\{1,\ldots,q\}$. The fitted coefficient $\hC^{\factoridx{k}}=S^{\factoridx{k}}\hB^{\factoridx{k}}$ admits the exact decomposition
  \begin{align}
    \hC^{\factoridx{k}}&=(\BS+\Delta^{\factoridx{k}})(\widehat R^{\factoridx{k}})^{-1}+N^{\factoridx{k}},\notag\\
    \|N^{\factoridx{k}}\|_{2,\infty}&\leq C\{\delta_k(t)+\tau_{\factoridx{k,\mathcal I}}\},
    &\|N^{\factoridx{k}}\|_F&\leq C\sqrt{q}\{\delta_k(t)+\tau_{\factoridx{k,\mathcal I}}\}.
    \label{eq:local-pca-anchor-error}
  \end{align}
  If $\tau_{\factoridx{k,\mathcal I}}\leq C\delta_k(t)$, the anchor-row error is of order $\delta_k(t)$. In particular, this holds when the factors are uncorrelated with the anchor noise, even if they are correlated with other idiosyncratic coordinates.
\end{proposition}

\begin{proof}

To ease notation, we fix $k$ and suppress its superscript. Write $m=n_{\factoridx{k,\mathrm U}}$, $p=p_k$, and $\delta=\delta_k(t)$. Write $\Sigma_X=\E(\bx\bx^\top)$ for the population covariate covariance. In addition to \eqref{eq:local-pca-deviation-event}, coordinatewise Hoeffding concentration gives
\[
  \|\hSigma_X-\Sigma_X\|_{\max}
  \leq C\sqrt{2[2\log(p)+t]/m} \leq C\delta,
\]
with probability at least $1-Ce^{-t}$. The complete covariance decomposition is
\begin{equation}
  \mathcal E = \hSigma_X - \Sigma_{\sig}
   =(\hSigma_X-\Sigma_X)+\Sigma_u
      +B\Sigma_{fu}+\Sigma_{fu}^\top B^\top.
  \label{eq:local-pca-correlated-covariance}
\end{equation}
Using $\hB=\hSigma_X\widehat L^\top$ and \eqref{eq:local-pca-coordinate-identity} yields
\begin{equation}
\begin{aligned}
  \hB-B\widehat R^{-1} &= \cE\hL^\top + \Sigma_{\sig} \hL^\top - B\hR^{-1}\\
   &= \cE\hL^\top + B(\Sigma_f \hR^\top - \hR^{-1})\\
   &=\mathcal E\widehat L^\top - B\widehat R^{-1}\widehat L\mathcal E\widehat L^\top.
\end{aligned}
  \label{eq:local-pca-row-identity}
\end{equation}
$\norm{B\widehat R^{-1}\widehat L\mathcal E\widehat L^\top}_{2,\infty} \leq \norm{B}_{2,\infty} \norm{\hR^{-1}}_{\op} \norm{\hL \cE \hL^\top}_{op}$ is bounded by $C\delta$, by bounded loading rows, Proposition~\ref{prop:local-pca} and \eqref{eq: op-norm bound of LEL}. Within $\cE \hL^\top$,
\[
\begin{aligned}
\norm{(\hSigma_X-\Sigma_X)\hL^\top}_{2,\infty}
 &\leq \norm{\hL}_{\op}\norm{(\hSigma_X-\Sigma_X)}_{2,\infty}\\
 &\leq C\norm{\hSigma_X-\Sigma_X}_{\max}
\end{aligned}
\]
is bounded by $C\sqrt{\{\log(ep)+t\}/m}$, since $\|\widehat L\|_{\op}\leq C/\sqrt{p}$ from Proposition~\ref{prop:local-pca}.

For each $j$, choose $\bs\in\{-1,0,1\}^p$ with $s_\ell=\operatorname{sign}((\Sigma_u)_{j\ell})$. Positive semidefiniteness and the global covariance-sum bound imply
\[
  \sum_\ell|(\Sigma_u)_{j\ell}|
  =\be_j^\top\Sigma_u\bs
  \leq\sqrt{(\Sigma_u)_{jj}}\sqrt{\bs^\top\Sigma_u\bs}
  \leq C\sqrt p.
\]
Hence $\|\Sigma_u\widehat L^\top\|_{2,\infty}\leq\sum_{\ell=1}^r (\norm{\hL}_{\max} C\sqrt{p}) \leq C/\sqrt p$, since $\norm{\hL}_{\max}\leq C/p$ in Proposition~\ref{prop:local-pca} and $r$ is fixed. Since 
$$
\norm{B\Sigma_{fu}}_F^2=\sum_{j=1}^p\norm{B(\Sigma_{fu})_{\cdot,j}}_2^2\geq \sigma_{\min}(B)^2\sum_{j=1}^p \norm{(\Sigma_{fu})_{\cdot,j}}_2^2=\sigma_{\min}(B)^2\norm{\Sigma_{fu}}_F^2,
$$
pervasiveness and weak cross dependence give
\[
  \|\Sigma_{fu}\|_F 
  \leq\sigma_{\min}(B)^{-1}\|B\Sigma_{fu}\|_F\leq C.
\]
Thus
$$
\|B\Sigma_{fu}\widehat L^\top\|_{2,\infty} \leq \norm{B}_{2,\infty} \norm{\Sigma_{fu}\hL^\top}_{\op}\leq C\norm{\hL}_\op \norm{\Sigma_{fu}}_{\op}\leq C\norm{\Sigma_{fu}}_F /\sqrt{p} \leq C/\sqrt p,
$$
whereas, for $j\in\mathcal J$,
\[
  \|(\Sigma_{fu}^\top B^\top\widehat L^\top)_{j,\cdot}\|_2
  =\|(\Sigma_{fu}^\top)_{j,\cdot}\widehat R^\top\|_2 \leq \norm{(\Sigma_{fu})_{\cdot,j}}_{2} \norm{\hR}_{\op}
  \leq C\tau_{\factoridx{k,\mathcal J}}.
\]
Substitution into \eqref{eq:local-pca-row-identity} proves \eqref{eq:local-pca-row-error}. Restricting to $\mathcal I$, using $SB=\BS+\Delta$ from \eqref{eq:approximately-shared-loadings}, and applying $\|N\|_F\leq\sqrt{q}\|N\|_{2,\infty}$ proves \eqref{eq:local-pca-anchor-error}. Besides, we have the exact identity $N=S(\mathcal E\widehat L^\top - B\widehat R^{-1}\widehat L\mathcal E\widehat L^\top)$. A union bound for the complements of the Proposition~\ref{prop:local-pca} event and the Hoeffding event gives an event of probability at least \(1-Ce^{-t}\), on which all the claimed bounds hold simultaneously.
\end{proof}

\subsection{Proof of Proposition~\ref{prop:dimension-recovery}}
\label{sec:proof-dimension-recovery}

\begin{proof}
\cblue{We first prove part~(i).} For theoretical comparison, consider auxiliary PCA fits that retain the fixed number $r$ of leading components in every dataset, using the same ordered eigen-decompositions as the selection procedure. Denote their coordinate maps and anchor coefficients by $\widehat R_{[r]}^{\factoridx{k}}$ and $\widehat C_{[r]}^{\factoridx{k}}$. Applying Propositions~\ref{prop:local-pca} and~\ref{prop:local-pca-rows} to these fixed-dimension fits, with $t_K$ in place of $t$ and taking a union bound over the $K+1$ datasets give an event $\mathcal A_t$ with $\Pr(\mathcal A_t)\geq1-Ce^{-t}$ on which all their bounds hold simultaneously. In particular, after increasing $C_{\factoridx{\mathrm{dim}}}$ if necessary,
\begin{align}
 p_k^{-1}\|\hSigma_X^{\factoridx{k}}-\Sigma_{\factoridx{\mathrm{sig}}}^{\factoridx{k}}\|_{\mathrm{op}}
 &\leq e_k(t),\notag\\
 \|\widehat R_{[r]}^{\factoridx{k}}\|_{\mathrm{op}}&\leq C_R,\qquad
 \widehat R_{[r]}^{\factoridx{k}}\text{ is invertible},\notag\\
 \|N_{[r]}^{\factoridx{k}}\|_{2,\infty}
 &\leq C_{\factoridx{\mathrm{dim}}}\eta_k(t),\qquad
 N_{[r]}^{\factoridx{k}}:=\widehat C_{[r]}^{\factoridx{k}}
 -(\BS+\Delta^{\factoridx{k}})(\widehat R_{[r]}^{\factoridx{k}})^{-1}.
 \label{eq:dimension-selection-oracle-event}
\end{align}
Here $C_R$ is a fixed constant. The first bound follows from covariance concentration and does not depend on a selected rank. The smallness of $\max_k\delta_k(t_K)$ ensures that the fixed-$r$ maps in the remaining bounds are well-defined.

The nonzero eigenvalues of $\Sigma_{\factoridx{\mathrm{sig}}}^{\factoridx{k}}$ equal those of
$(\Sigma_f^{\factoridx{k}})^{1/2}B^{\factoridx{k}\top}B^{\factoridx{k}}(\Sigma_f^{\factoridx{k}})^{1/2}$.
Condition~\ref{ass:factor-regularity} therefore gives
$\lambda_r(\Sigma_{\factoridx{\mathrm{sig}}}^{\factoridx{k}})\geq c_*^2p_k$, while every eigenvalue with index larger than $r$ is zero. Take $c_{\factoridx{\mathrm{sig}}}=c_*^2$. On $\mathcal A_t$, Weyl's inequality yields
\begin{equation}
 \frac{\lambda_r(\hSigma_X^{\factoridx{k}})}{p_k}
 \geq c_{\factoridx{\mathrm{sig}}}-e_k(t),\qquad
 \frac{\lambda_j(\hSigma_X^{\factoridx{k}})}{p_k}\leq e_k(t)\quad(j>r).
 \label{eq:dimension-selection-eigenvalue-gap}
\end{equation}
The first inequality in \eqref{eq:common-rank-threshold-condition} places the threshold below the $r$th eigenvalue in every dataset, so $\hat r_k\geq r$ for all $k$. Its second inequality places the threshold above every eigenvalue with index larger than $r$ in dataset $k_\star$, so $\hat r_{k_\star}=r$. Taking the minimum proves $\hr=r$. Since the procedure then retains exactly the leading $r$ components in every dataset, its actual fits coincide with the auxiliary fixed-$r$ fits on this event, even when some $\hr_k$ exceed $r$.

\cblue{ We now prove part~(ii).} On $\mathcal A_t$, the above proof and $\Delta^{\factoridx{1}}=0$ give
\[
 \hC^{\factoridx{1}}=\widehat C_{[r]}^{\factoridx{1}}
 =\BS(\widehat R_{[r]}^{\factoridx{1}})^{-1}+N_{[r]}^{\factoridx{1}}.
\]
By Condition~\ref{ass:factor-regularity}\ref*{item:anchor-conditioning} and \eqref{eq:dimension-selection-oracle-event},
\[
 \sigma_r\!\left(\BS(\widehat R_{[r]}^{\factoridx{1}})^{-1}\right)
 \geq\frac{\sigma_r(\BS)}{\|\widehat R_{[r]}^{\factoridx{1}}\|_{\mathrm{op}}}
 \geq\frac{\sqrt{c_*}}{C_R}\sqrt q
 =:c_{\factoridx{\mathrm{anc}}}\sqrt q.
\]
Also,
\[
 \|N_{[r]}^{\factoridx{1}}\|_{\mathrm{op}}
 \leq\|N_{[r]}^{\factoridx{1}}\|_F
 \leq\sqrt q\,\|N_{[r]}^{\factoridx{1}}\|_{2,\infty}
 \leq C_{\factoridx{\mathrm{dim}}}\sqrt q\,\eta_1(t).
\]
Weyl's singular-value inequality consequently implies
\[
 \sigma_r(\hC^{\factoridx{1}})
 \geq\sqrt q\{c_{\factoridx{\mathrm{anc}}}-C_{\factoridx{\mathrm{dim}}}\eta_1(t)\}
 >\sqrt q\,a_s.
\]
Since $\hC^{\factoridx{1}}$ now has exactly $r$ columns and $q\geq r$, all its $r$ singular values are retained by \eqref{eq:alignment-dimension-selection}, and $\hat s=r$. Both conclusions hold on $\mathcal A_t$, which proves \eqref{eq:joint-dimension-recovery}.
\end{proof}

\subsection{Effective regression errors and estimated separation}

\begin{lemma}[Effective regression errors and estimated separation]
\label{lem:anchor-reference}
Suppose Condition~\ref{ass:factor-regularity} holds \cblue{and on} $\mathcal E_t$, assume the bounds in \eqref{eq:anchor-reference-geometry} hold. Then the following statements hold for the targets in \eqref{eq:anchor-oracle-targets}.
\begin{enumerate}
\item Simultaneously for $k=0,\ldots,K$,
\begin{align}
 \hC^{\factoridx{k}}&=\widehat\Gamma_1M_*^{\factoridx{k}}+E_{\Delta,*}^{\factoridx{k}}+Z^{\factoridx{k}},
 &Z^{\factoridx{k}}&=N^{\factoridx{k}}+\widehat Q \BS(\widehat R^{\factoridx{k}})^{-1},\notag\\
 \|Z^{\factoridx{k}}\|_{2,\infty}+\|\widehat QZ^{\factoridx{k}}\|_{2,\infty}
 &\leq C(\eta_k(t)+\eta_1(t)),
 &\widehat\Gamma_1^\top Z^{\factoridx{k}}&=\widehat\Gamma_1^\top N^{\factoridx{k}}.
 \label{eq:anchor-effective-error}
\end{align}
\item If Condition~\ref{ass:anchor-geometry}(ii) also holds and $C\eta_1(t)\leq\kappa_0/2$, then
\begin{equation}
 \|\widehat Q A\|_F\geq\frac{\kappa_0}{2}\|A\|_F
 \quad\text{for all }A\in\mathcal C(\mathcal S_k,\gamma),\quad k\neq1.
 \label{eq:anchor-estimated-curvature}
\end{equation}
\end{enumerate}
\end{lemma}

The regression error $Z^{\factoridx{k}}$ combines the error $N^{\factoridx{k}}$ in dataset $k$'s anchor coefficients with the error from estimating the reference space. The latter vanishes when the shared loading space is recovered exactly. Part~(ii) ensures that projecting onto the estimated complement preserves the sparse separation needed for alignment estimation.

\begin{proof}
Since $\widehat Q\hC^{\factoridx{1}}=0$ and $\hC^{\factoridx{1}}=\BS(\widehat R^{\factoridx{1}})^{-1}+N^{\factoridx{1}}$,
\[
 \widehat Q\BS=-\widehat QN^{\factoridx{1}}\widehat R^{\factoridx{1}}.
\]
Recall that $\hC^{\factoridx{k}}=(\BS+\Delta^{\factoridx{k}})(\hR^{\factoridx{k}})^{-1} + N^{\factoridx{k}}$. By the definition of $M^{\factoridx{k}}_*$ and $E^{\factoridx{k}}_{\Delta,*}$, we can decompose $\hC^{\factoridx{k}}$ as
\begin{align*}
  \hC^{\factoridx{k}} &= \BS(\hR^{\factoridx{k}})^{-1} + \Delta^{\factoridx{k}}(\hR^{\factoridx{k}})^{-1} + N^{\factoridx{k}}\\ 
  &= (\hGamma_1 \hGamma_1^\top)\BS(\hR^{\factoridx{k}})^{-1} + \hQ\BS(\hR^{\factoridx{k}})^{-1} + \Delta^{\factoridx{k}}(\hR^{\factoridx{k}})^{-1} + N^{\factoridx{k}} \\
  &= \hGamma_1 M^{\factoridx{k}}_* + E^{\factoridx{k}}_{\Delta,*} + Z^{\factoridx{k}}, 
\end{align*}
where $Z^{\factoridx{k}}=\hQ\BS(\hR^{\factoridx{k}})^{-1} + N^{\factoridx{k}}$. For any $A\in\bR^{q\times r}$, 
\begin{align*}
   \|\widehat QA\|_{2,\infty} &\leq \norm{A}_{2,\infty} + \norm{\hGamma_1 \hGamma_1^\top A}_{2,\infty} \\
  &\leq\|A\|_{2,\infty} +\|\widehat\Gamma_{1}\|_{2,\infty}\|\hGamma_1^\top A\|_F\\
 &\leq  \norm{A}_{2,\infty} +  \frac{C}{\sqrt{q}}\norm{A}_F\\
 & \leq C\|A\|_{2,\infty}.
\end{align*}
Substituting the preceding cancellation identity into $Z^{\factoridx{k}}$ and using uniform conditioning of $\widehat R^{\factoridx{1}}$ and $\widehat R^{\factoridx{k}}$ gives
\begin{align*}
  \norm{Z^{\factoridx{k}}}_{2,\infty} \leq \norm{N^{\factoridx{k}}}_{2,\infty} + \norm{\hQ N^{\factoridx{1}}}_{2,\infty} \norm{\hR^{\factoridx{1}} (\hR^{\factoridx{k}})^{-1}}_{\op} \leq C(\eta_k(t) + \eta_1(t)),
\end{align*}
which proves \eqref{eq:anchor-effective-error}. Its last identity follows from $\widehat\Gamma_1^\top\widehat Q=0$. Under the additional assumptions in part~(ii), for $A$ in the specified cone,
\[
 \|\widehat QA\|_F
 \geq\|Q_{\factoridx{\rS}}A\|_F
       -\|\widehat P_{\factoridx{\rS}}-P_{\factoridx{\rS}}\|_{\mathrm{op}}\|A\|_F
 \geq\{\kappa_0-C\eta_1(t)\}\|A\|_F,
\]
which proves \eqref{eq:anchor-estimated-curvature}.
\end{proof}

\subsection{Projected row-group regression}

The following deterministic lemma isolates the sparse-regression argument. Its generic penalty $\lambda$ is instantiated as $\lambda_k$ when applied to dataset $k\neq1$. It is a direct specialization of the decomposable-penalty method of \citet{negahban2012unified}. We include its proof because the design and errors here are estimated from the same observations.

\begin{lemma}[Projected row-group regression]
\label{lem:anchor-group-regression}
Let $G\in\bR^{q\times r}$ satisfy $G^\top G=\mathbf I_r$, put $Q=\mathbf I_q-GG^\top$, and suppose $C=GM_*+E_*+Z$, where $E_*$ has row support $\mathcal S$ of size $s$. For $\lambda>0$, let $(\widehat M,\widehat E)$ be any global minimizer of
\[
 \frac12\|C-GM-E\|_F^2+\lambda\|E\|_{2,1}.
\]
Suppose $\|QZ\|_{2,\infty}\leq\nu\lambda$, where $\nu\in(0,1)$, and $\|QA\|_F\geq\kappa\|A\|_F$ for every $A\in\mathcal C(\mathcal S,\gamma)$, with $\gamma=(1+\nu)/(1-\nu)$ and $\kappa>0$. Then a global minimizer exists, and every global minimizer satisfies
\begin{align}
 \|\widehat E-E_*\|_F
  &\leq\frac{2(1+\nu)}{\kappa^2}\lambda\sqrt s,\notag\\
 \|\widehat E-E_*\|_{2,1}
  &\leq\frac{2(1+\nu)(1+\gamma)}{\kappa^2}\lambda s,\notag\\
 \|\widehat M-M_*\|_F
  &\leq\|G^\top Z\|_F
    +\|G\|_{2,\infty}\|\widehat E-E_*\|_{2,1}.
 \label{eq:anchor-deterministic-bounds}
\end{align}
In particular, $s=0$ implies $\widehat E=0$.
\end{lemma}

\begin{proof}
For fixed $E$, the unique minimizing coefficient is 
\begin{equation}
  M=G^\top(C-E).
\label{eq:exact coefficient identity}
\end{equation}
Then, the objective is $\frac12\|Q(C-E)\|_F^2+\lambda\|E\|_{2,1}$, which is continuous and coercive (i.e, $f(X)\to+\infty$ when $\norm{X}_{2,1}\to +\infty$), so a minimizer exists. Set $A=\widehat E-E_*$. Comparing its objective with that at $E_*$ gives
\begin{align*}
  \frac12 \norm{Q(C-\hE)}_{F}^2 + \lambda \norm{\hE}_{2,1} &\leq \frac12 \norm{(Q(C-E_*))}_F^2 + \lambda \norm{E_*}_{2,1}  \\
  \frac12\|QA\|_F^2&\leq\langle QZ,A\rangle_F+\lambda(\|E_*\|_{2,1}-\|E_*+A\|_{2,1}).
\end{align*}
Rowwise Cauchy--Schwarz and decomposability of the penalty imply
\begin{equation}
\begin{aligned}
  &\frac12 \norm{QA}_F^2 \leq \norm{QZ}_{2,\infty} \norm{A}_{2,1} + \lambda (\norm{(E_*)_{\cS,\cdot}}_{2,1} - \norm{(E_*)_{\cS,\cdot} + A_{\cS,\cdot}}_{2,1} - \norm{A_{\cS^c,\cdot}}_{2,1}) \\
  &\frac12\|QA\|_F^2+(1-\nu)\lambda\|A_{\factoridx{\mathcal S^c,\cdot}}\|_{2,1} \leq (1+\nu)\lambda\|A_{\factoridx{\mathcal S,\cdot}}\|_{2,1},
\end{aligned}
 \label{eq:anchor-basic-inequality}
\end{equation}
where we use $\norm{(E_*)_{\cS,\cdot}}_{2,1} \leq \norm{(E_*)_{\cS,\cdot}+A_{\cS,\cdot}}_{2,1} + \norm{A_{\cS,\cdot}}_{2,1}$. Thus
$$
  \norm{A_{\cS^c,\cdot}}_{2,1} \leq \frac{1+\nu}{1-\nu} \norm{A_{\cS,\cdot}}_{2,1},
$$
which implies $A\in\mathcal C(\mathcal S,\gamma)$ and
$$
  \frac12\kappa^2\|A\|_F^2 \leq \frac12 \norm{QA}_F^2 \leq (1+\nu)\lambda\|A_{\factoridx{\mathcal S,\cdot}}\|_{2,1} \leq (1+\nu)\lambda\sqrt s\|A\|_F,
$$
where we use
$$
  \norm{A_{\cS,\cdot}}_{2,1}=\sum_{j\in \cS} \norm{A_{j,\cdot}}_2 \leq \left(\sum_{j\in \cS} 1 \right)^{1/2} \left(\sum_{j\in \cS} \norm{A_{j,\cdot}}_2^2 \right)^{1/2} \leq \sqrt{s} \norm{A}_F.
$$
This proves the first bound, and
$$
  \|A\|_{2,1}=\norm{A_{\cS,\cdot}}_{2,1} + \norm{A_{\cS^c,\cdot}}_{2,1}\leq (1+\gamma)\norm{A_{\cS,\cdot}}_{2,1} \leq(1+\gamma)\sqrt s\|A\|_F,
$$
gives the second. When $s=0$, \eqref{eq:anchor-basic-inequality} directly forces $A=0$. Finally,
\[
 \widehat M-M_*= G^\top (C-\hE) -M_* = G^\top E_* + G^\top Z - G^\top \hE =G^\top Z-G^\top A,
\]
and
$$
  \|G^\top A\|_F \leq \sum_{j=1}^q \norm{(G_{j,\cdot})^\top A_{j,\cdot}}_F  \leq \|G\|_{2,\infty} \|A\|_{2,1},
$$
give the last bound.
\end{proof}

\subsection{Proof of Proposition~\ref{prop:anchor-coefficients}}

\begin{proof}
We work on $\mathcal E_t$ and first prove part~(i).
By Propositions~\ref{prop:local-pca} and \ref{prop:local-pca-rows}, on $\mathcal E_t$, the matrix $\BS(\widehat R^{\factoridx{1}})^{-1}$ has singular values between $c\sqrt q$ and $C\sqrt q$, while $\|N^{\factoridx{1}}\|_{\mathrm{op}}\leq\norm{N^{\factoridx{1}}}_F\leq C\sqrt q\,\eta_1(t)$. Recall that $\hC^{\factoridx{1}}=\BS (\widehat R^{\factoridx{1}})^{-1} + N^{\factoridx{1}}$. Weyl's singular-value perturbation inequality gives $\sigma_{\min}(\hC^{\factoridx{1}})\geq \sigma_{\min}(\BS (\widehat R^{\factoridx{1}})^{-1}) - \norm{N^{\factoridx{1}}}_{op}$. Thus, $\hC^{\factoridx{1}}$ has non-zero singular values within $[c\sqrt q, C\sqrt q]$ and thus has full column-rank $r$ when $\eta_1(t)$ is sufficiently small. In its thin singular value decomposition, write $\hC^{\factoridx{1}}=\widehat\Gamma_1\widehat\Omega_1\widehat V_C^\top$. Bounded rows of $\BS$ and $\norm{N^{\factoridx{1}}}_{2,\infty}\leq C\eta_1(t)$ give $\|\hC^{\factoridx{1}}\|_{2,\infty}\leq C$ when $\eta_1(t)$ is sufficiently small. Therefore
\[
 \|\widehat\Gamma_{1}\|_{2,\infty} = \norm{\hC^{\factoridx{1}} \hV_C \hOmega_1^{-1}}_{2,\infty}
 \leq\|\hC^{\factoridx{1}}\|_{2,\infty}\,\|\widehat\Omega_1^{-1}\|_{\mathrm{op}}
 \leq C/\sqrt q.
\]
Since $\widehat Q\hC^{\factoridx{1}}=0$, we have the exact identity
\begin{equation}
 \widehat Q \BS=-\widehat QN^{\factoridx{1}}\widehat R^{\factoridx{1}}.
 \label{eq:anchor-reference-cancellation}
\end{equation}
Let $\Gamma_{\factoridx{\rI}}=\BS(B^{\factoridx{\rS}\top}\BS)^{-1/2}$ be an orthonormal basis of $\col(\BS)$. Then, 
$$
\|\widehat Q\Gamma_{\factoridx{\mathrm I}}\|_{\mathrm{op}}=\norm{-\hQ N^{\factoridx{1}} \hR^{\factoridx{1}} (B^{\factoridx{\rS}\top} \BS)^{-1/2}}_{\op}\leq C\norm{N^{\factoridx{1}}}_{\op}\norm{(B^{\factoridx{\rS}\top} \BS)^{-1/2}}_{\op}\leq C\eta_1(t).
$$
Since \(\Gamma_{\factoridx{\mathrm I}}\) and \(\widehat\Gamma_1\) have \(r\) orthonormal columns, Lemma 5 in \citet{fan2019distributed} gives $\|\widehat P_{\factoridx{\rS}}-P_{\factoridx{\rS}}\|_{\mathrm{op}}=\|\widehat Q\Gamma_{\factoridx{\mathrm I}}\|_{\mathrm{op}}\leq C\eta_1(t)$. Moreover, $ T_{\factoridx{\mathrm{raw}}}^\top T_{\factoridx{\mathrm{raw}}}=B^{\factoridx{\rS}\top}\BS-B^{\factoridx{\rS}\top}\widehat Q \BS$. Therefore,
\[
 \norm{T_{\raw}^\top T_{\raw}}_{\op}\leq \norm{B^{\factoridx{\rS}\top} \BS}_{\op} + \norm{\hQ}_{\op}\norm{\BS}_{\op}^2 \leq Cq,
\]
and
$$
\lambda_{\min}(T_{\raw}^\top T_{\raw}) \geq \lambda_{\min}(B^{\factoridx{\rS}\top} \BS) - \norm{(\hQ\BS)^\top (\hQ\BS)}_{\op} \geq c_*q - Cq\eta_1^2 \geq cq, 
$$
when $\eta_1$ is sufficiently small, where we use \eqref{eq:anchor-reference-cancellation} and $\|\hQ N^{\factoridx{1}} \hR^{\factoridx{1}} \|_{\op}\leq C\| N^{\factoridx{1}}\|_{F}\leq C\sqrt{q} \eta_1$. This proves the singular-value bounds in \eqref{eq:anchor-reference-geometry}.

For part~(ii), the geometry bounds proved above allow us to apply Lemma~\ref{lem:anchor-reference}. Since $\eta_1(t)\leq c\kappa_0$ with sufficiently small $c$, that lemma gives the estimated curvature for $\hQ$ with $\kappa=\kappa_0/2$. Right multiplication by the invertible $\widehat R^{\factoridx{k}}$ preserves row support, so $E_{\Delta,*}^{\factoridx{k}}$ has support $\mathcal S_k$. Since $\|\widehat QZ^{\factoridx{k}}\|_{2,\infty}\leq C(\eta_k+\eta_1)$, choosing $C_\lambda$ sufficiently large gives $\|\widehat QZ^{\factoridx{k}}\|_{2,\infty}\leq\nu_0\lambda_k$ for every $k\neq1$. Applying Lemma~\ref{lem:anchor-group-regression} with $\lambda=\lambda_k$ gives the bounds for $\widehat E_\Delta^{\factoridx{k}}-E_{\Delta,*}^{\factoridx{k}}$. The bound for $\widehat E_\Delta^{\factoridx{k}}\widehat R^{\factoridx{k}}-\Delta^{\factoridx{k}}$ follows by multiplying by $\widehat R^{\factoridx{k}}$, whose operator norm is uniformly bounded by Proposition~\ref{prop:local-pca}.

The exact coefficient identity \eqref{eq:exact coefficient identity} and \eqref{eq:anchor-effective-error} give
\begin{equation}
 \widehat M^{\factoridx{k}}-M_*^{\factoridx{k}}
 =\widehat\Gamma_1^\top N^{\factoridx{k}}
  -\widehat\Gamma_1^\top(\widehat E_\Delta^{\factoridx{k}}-E_{\Delta,*}^{\factoridx{k}}).
 \label{eq:anchor-map-error-identity}
\end{equation}
The first term has Frobenius norm bounded by $\|\hGamma_1\|_{\op} \|N^{\factoridx{k}}\|_F$, which is at most $C\sqrt q\,\eta_k$. The second is bounded by $\|\hGamma_1\|_{2,\infty} \|\hE^{\factoridx{k}}_{\Delta} - E^{\factoridx{k}}_{\Delta,*}\|_{2,1}$, which is at most $Cq^{-1/2}s_k\lambda_k$ by part~(i) and the correction bound just proved. Dividing by $\sqrt q$ proves the claimed rate. The same identity holds for $k=1$ with its second term equal to zero. All steps are deterministic on $\mathcal E_t$, so the simultaneous probability bound follows from the definition of that event.
\end{proof}

\subsection{Proof of Theorem~\ref{thm:uniform-alignment}}

\begin{proof}
\cblue{We first prove part~(i).} By \eqref{eq:anchor-reference-geometry}, uniform conditioning of $\widehat R^{\factoridx{k}}$, and \eqref{eq:anchor-oracle-targets}, all singular values of $M_*^{\factoridx{k}}$ lie in $[c\sqrt q,C\sqrt q]$. Hence $cq\mathbf I_r\preceq S_{M,*}\preceq Cq\mathbf I_r$. Write $\mathcal E_M^{\factoridx{k}}=\widehat M^{\factoridx{k}}-M_*^{\factoridx{k}}$ within this proof. Expanding each source product gives
\[
 \widehat S_M-S_{M,*}
 =\frac1K\sum_{k=1}^K
   \{M_*^{\factoridx{k}}\mathcal E_M^{\factoridx{k}\top}+\mathcal E_M^{\factoridx{k}}M_*^{\factoridx{k}\top}+\mathcal E_M^{\factoridx{k}}\mathcal E_M^{\factoridx{k}\top}\}.
\]
Proposition~\ref{prop:anchor-coefficients}(ii) therefore gives
\begin{align*}
  \norm{M^{\factoridx{k}}_* \cE^{\factoridx{k}\top}_M}_{\op} &\leq \norm{M^{\factoridx{k}}_*}_{\op} \norm{\cE^{\factoridx{k}}_M}_{F} \leq C q \psi_k,
\end{align*}
and
$$
  \norm{\cE^{\factoridx{k}}_M \cE^{\factoridx{k}\top}_M}_{\op} \leq \norm{\cE^{\factoridx{k}}_M}_{\op}^2 \leq Cq \psi_k^2,
$$
which yields $q^{-1}\|\widehat S_M-S_{M,*}\|_{\mathrm{op}} \leq C(\psi_{\factoridx{\mathrm{src}}}+\psi_{\factoridx{\mathrm{src}}}^2)$. For sufficiently small $\psi_{\factoridx{\mathrm{src}}}$, Weyl's inequality gives $cq\mathbf I_r\preceq\widehat S_M\preceq Cq\mathbf I_r$ as well. To control the inverse square root, we use the spectral-calculus identity
\[
 A^{-1/2}=\frac1\pi\int_0^\infty
             z^{-1/2}(A+z\mathbf I_r)^{-1}\,dz
 \quad(A\succ0).
\]
Since $(\hS_M+z \mbI_r)^{-1} - (S_{M,*}+z \mbI_r)^{-1} = (\hS_M+z\mbI_r)^{-1}(S_{M,*}-\hS_M) (S_{M,*}+z\mbI_r)^{-1}$, we have
\begin{align*}
    \norm{\hD-D_*}_{\op} &= \norm{\frac{1}{\pi} \int_0^\infty z^{-1/2} (\hS_M+z\mbI_r)^{-1}(S_{M,*}-\hS_M) (S_{M,*}+z\mbI_r)^{-1} dz}_{\op}\\
    &\leq \frac{\norm{\hS_M-S_{M,*}}_{\op}}{\pi} \int_0^\infty z^{-1/2}\norm{(\hS_M+z\mbI_r)^{-1}}_{\op} \norm{(S_{M,*}+z\mbI_r)^{-1}}_{\op} dz\\
    &\leq\frac{\|\widehat S_M-S_{M,*}\|_{\mathrm{op}}}{\pi}
        \int_0^\infty\frac{z^{-1/2}}{(cq+z)^2} dz\\
    &\leq Cq^{-3/2}\|\widehat S_M-S_{M,*}\|_{\mathrm{op}},
\end{align*}
which proves \eqref{eq:alignment-scaling-error}. The singular values of $\widehat D$ are of order $q^{-1/2}$, so those of $T=\widehat D T_{\factoridx{\mathrm{raw}}}$ are bounded above and away from zero.

\cblue{We now prove part~(ii).} For every dataset, the factor model and $M_*^{\factoridx{k}}\widehat R^{\factoridx{k}}=T_{\factoridx{\mathrm{raw}}}$ give the exact decomposition
\begin{equation}
 \widehat M^{\factoridx{k}}\hbf^{\factoridx{k}}(\bx^{\factoridx{k}})-T_{\factoridx{\mathrm{raw}}}\bff^{\factoridx{k}}
 =\mathcal E_M^{\factoridx{k}}\widehat R^{\factoridx{k}}\bff^{\factoridx{k}}+\widehat M^{\factoridx{k}}\widehat L^{\factoridx{k}}\bu^{\factoridx{k}}.
 \label{eq:alignment-factor-decomposition}
\end{equation}
Conditional on $\mathcal U$, a fresh observation retains its population distribution. The local noise bound \eqref{eq:local noise bound} therefore remains
$\E[\|\widehat L^{\factoridx{k}}\bu_{\factoridx{\mathrm{new}}}^{\factoridx{k}}\|_2^2\mid\mathcal U]\leq C/p_k$.
Also $\|\mathcal E_M^{\factoridx{k}}\|_{\mathrm{op}}\leq C\sqrt q\,\psi_k$,
$\|\widehat M^{\factoridx{k}}\|_{\mathrm{op}}\leq \|M^{\factoridx{k}}_*\|_{\op} + \norm{\cE^{\factoridx{k}}_M}_{\op} \leq C\sqrt q(1+\psi_k)$, $\|\hR^{\factoridx{k}}\|_{\op}\leq C$, $\|\hL^{\factoridx{k}}\|_{\op} \leq C/\sqrt{p_k}$ and
$\E\|\bff_{\factoridx{\mathrm{new}}}^{\factoridx{k}}\|_2^2\leq C$. Using $\|a+b\|_2^2\leq2\|a\|_2^2+2\|b\|_2^2$ in \eqref{eq:alignment-factor-decomposition} gives
\[
 q^{-1}\E[\|\widehat M^{\factoridx{k}}\hbf^{\factoridx{k}}(\bx_{\factoridx{\mathrm{new}}}^{\factoridx{k}})-T_{\factoridx{\mathrm{raw}}}\bff_{\factoridx{\mathrm{new}}}^{\factoridx{k}}\|_2^2\mid\mathcal U]
 \leq C\left\{\psi_k^2+\frac{(1+\psi_k)^2}{p_k}\right\}
 \leq C(\psi_k^2+p_k^{-1}).
\]
Multiplication by $\widehat D$, with $\|\widehat D\|_{\mathrm{op}}\leq C/\sqrt q$, proves \eqref{eq:alignment-fresh-rate} and \eqref{eq:alignment-uniform-rate}.

\cblue{For the fitting sample argument in part~(iii)}, apply the same decomposition in \eqref{eq:alignment-factor-decomposition}. Bounded factors imply $n_{\factoridx{k,\mathrm U}}^{-1}\sum_i\|\bff_{\factoridx{i,\mathrm U}}^{\factoridx{k}}\|_2^2\leq C$. On $\mathcal E_t$, \eqref{eq:local-pca-fitting-error} gives
\[
 \frac1{n_{\factoridx{k,\mathrm U}}}\sum_i
       \|\widehat L^{\factoridx{k}}\bu_{\factoridx{i,\mathrm U}}^{\factoridx{k}}\|_2^2
 \leq C\delta_k(t_K)^2.
\]
Consequently, the scaled fitting error is at most
$C\{\psi_k^2+(1+\psi_k)^2\delta_k(t_K)^2\}
\leq C\{\psi_k^2+\delta_k(t_K)^2\}$,
because $\max_k\delta_k(t_K)\leq c$. Taking the maximum proves \eqref{eq:alignment-fitting-rate}.
\end{proof}

\section{Technical results for source learning and target transfer}
\label{sec:supp-downstream}
\cblue{In this section, we detail} the regression setup, auxiliary results, and proofs supporting the source and target bounds in Section~\ref{sec:bounds-for-transfer-learning} and the rates in Section~\ref{sec:downstream-rates}.

\subsection{Regression setup and \cblue{extended} domains}
\label{sec:supp-regression-setup}

Let $\mathcal E_t^{\factoridx{\mathrm{reg}}}$ denote the $\mathcal U$-measurable event defined by correct dimension recovery, the scaling and fresh-observation guarantees in Theorem~\ref{thm:uniform-alignment}(i)--(ii), and the map bound $\|\widehat H^{\factoridx{k}}\|_{\mathrm{op}}\leq C(1+\psi_k(t))/\sqrt{p_k}$ for $k=0,\ldots,K$. The theorem and its proof give $\Pr(\mathcal E_t^{\factoridx{\mathrm{reg}}})\geq1-Ce^{-t}$. On this event, the source and target networks have input dimensions $r$ and $r+d$, respectively, and $\E[\|\hbz_{\factoridx{\mathrm{new}}}^{\factoridx{k}}-\bz_{\factoridx{\mathrm{new}}}^{\factoridx{k}}\|_2^2\mid\mathcal U]\leq Ca_k(t)$ for new observations independent of $\mathcal U$. The map bounds and Condition~\ref{ass:factor-regularity} imply the existence of a fixed \cblue{constant} $R>0$ that bounds every coordinate of both inputs. We therefore take $\mathcal Z=[-R,R]^r$ as a common input domain.

In aligned coordinates, the representation to approximate is $g_T(\bz)=g(T^{-1}\bz)$. Estimation error may place $T^{-1}\hbz_{\factoridx{\mathrm{new}}}^{\factoridx{k}}$ outside the original factor support, so the regularity conditions must also cover these evaluations. We therefore use the enlarged domain
\[
 \mathcal X_g=[-R_g,R_g]^r,\qquad R_g=\max\{C_*,C_T\sqrt r\,R\},
\]
where $C_T$ is a deterministic upper bound for $\|T^{-1}\|_{\mathrm{op}}$ on $\mathcal E_t^{\factoridx{\mathrm{reg}}}$. This fixed box contains both the factor supports from Condition~\ref{ass:factor-regularity}(ii) and all of $T^{-1}\mathcal Z$ for every realization on that event.

To specify the target domain in Condition~\ref{ass:downstream-regularity}, use the bounded extension of $g$ on $\mathcal X_g$ and fix a deterministic operator-norm bound $B_A$ for the comparison maps. Choose a fixed radius $R_v$ satisfying
\[
 R_v\geq
 \max\bigl\{\sup_{\bff\in\mathcal X_g}\|g(\bff)\|_\infty,\ B_A\sqrt d\,M_g\bigr\}.
\]
The target function $h$ admits a bounded extension to $\mathcal X_h=\mathcal X_g\times[-R_v,R_v]^d$. The domain $\mathcal X_h$ contains the true input $(\bff,g(\bff))$. It also accommodates the decoded network outputs because $v\in[-M_g,M_g]^d$ and $\|A\|_{\mathrm{op}}\leq B_A$ imply $\|Av\|_\infty\leq B_A\|v\|_2\leq B_A\sqrt d\,M_g$.

The approximate empirical minimization requirements used throughout Section~\ref{sec:bounds-for-transfer-learning} are as follows. The fitted empirical losses in \eqref{source empiricl loss} and \eqref{target empirical loss} are assumed to be within prescribed deterministic tolerances $\varepsilon_{\factoridx{\mathrm{opt},\mathrm S}},\varepsilon_{\factoridx{\mathrm{opt},0}}\geq0$ of their respective infima. Specifically, for the source fit,
\begin{align}
 \frac1K\sum_{k=1}^K\frac1{n_k}\sum_i&
 [y_i^{\factoridx{k}}-\hat\bbeta_k^\top\hat g(\hbf_i^{\factoridx{k,\mathrm{aligned}}})]^2 \notag\\
 &\leq\inf_{\{\bb_k: \norm{\bb_k}_2\leq B_\beta\}, G\in\mathcal G,}
 \frac1K\sum_{k=1}^K\frac1{n_k}\sum_i[y_i^{\factoridx{k}}-\bb_k^\top G(\hbf_i^{\factoridx{k,\mathrm{aligned}}})]^2
 +\varepsilon_{\factoridx{\mathrm{opt},\mathrm S}}.
 \label{eq:downstream-source-erm}
\end{align}

The target fit satisfies the analogous inequality over $\mathcal H$ with tolerance $\varepsilon_{\factoridx{\mathrm{opt},0}}$, holding $\hat g$ and all alignment maps fixed.

To quantify statistical estimation error, let $\mathcal N(\epsilon,\mathcal F,\|\cdot\|_\infty)$ denote the covering number of a class $\mathcal F$, with centers in the class. Define the source prediction class and its complexity by
\begin{align}
 \mathcal F_{\factoridx{\mathrm S}}
 &=\{(k,\bz)\mapsto b_k^\top G(\bz):G\in\mathcal G,\ \|b_k\|_2\leq B_\beta\},\notag\\
 H_{\factoridx{\mathrm S}}(\epsilon)&=\log\mathcal N(\epsilon,\mathcal F_{\factoridx{\mathrm S}},\|\cdot\|_{\factoridx{\infty,[K]\times\mathcal Z}}),\notag\\
 n_{\factoridx{\mathrm S}}&=K\min_{1\leq k\leq K}n_k,\qquad
 \mathfrak C_{\factoridx{\mathrm S}}(t)=\frac{H_{\factoridx{\mathrm S}}(n_{\factoridx{\mathrm S}}^{-1})+t+1}{n_{\factoridx{\mathrm S}}}.
 \label{eq:downstream-complexities}
\end{align}

The target complexity term is
\begin{align*}
 H_h(\epsilon)&=\log\mathcal N(\epsilon,\mathcal H,\|\cdot\|_{\factoridx{\infty,\mathcal Z\times[-M_g,M_g]^d}}),\\
 \mathfrak C_h(t)&=\frac{H_h(n_0^{-1})+t+1}{n_0}.
\end{align*}

\subsection{Weighted least-squares oracle inequality}

We first give the least-squares argument needed for unequal source samples. This supplies a self-contained version of the empirical-process step underlying the oracle inequalities of \citet{fan2024factor} and \citet{chai2026fine}.

\begin{lemma}[Weighted least-squares oracle inequality]
\label{lem:weighted-regression-oracle}
Let $(V_i,Z_i,\epsilon_i)$ be independent, possibly nonidentically distributed, with $Y_i=\mu_i(Z_i)+\epsilon_i$, $|\mu_i|\leq M$, and conditionally centered $\sigma$-sub-Gaussian errors $\epsilon_i$ given $(V_i,Z_i)$. Let $\mathcal F$ be a class of predictors bounded by $B$, and let $w_i>0$, $\sum_iw_i=1$, $b=\max_iw_i$. Define
\[
 R(F)=\sum_iw_i\E|F(V_i)-\mu_i(Z_i)|^2,\qquad
 R_w(F)=\sum_iw_i|F(V_i)-\mu_i(Z_i)|^2.
\]
For $0<\epsilon\leq1$ and $t\geq1$, a measurable approximate weighted least-squares minimizer $\hat F$ with optimization gap $\zeta$ satisfies, with probability at least $1-Ce^{-t}$,
\begin{equation}
 R(\hat F)+R_w(\hat F)
 \leq C\left\{\inf_{F\in\mathcal F}R(F)
 +b\big[\log\{2\mathcal N(\epsilon,\mathcal F,\|\cdot\|_\infty)\}+t\big]
 +\epsilon+\zeta\right\}.
 \label{eq:weighted-regression-oracle}
\end{equation}
Here $C$ depends only on $M,B,\sigma$. In particular, the result also holds conditional on independent preprocessing.
\end{lemma}

\begin{proof}
Take a proper $\epsilon$-net $\cF_\epsilon$ with $J$ elements. For a net element $F\in \cF_\epsilon$, write $e_i(F)=F(V_i)-\mu_i(Z_i)$ and $D=M+B$. $\abs{F(V_i)-\mu_i(Z_i)}\leq D$, and
\[
 \sum_iw_i^2\operatorname{Var}[e_i(F)^2] \leq \sum_i w_i^2 \E[e_i(F)^4] \leq D^2\sum_iw_i^2\E [e_i(F)^2]\leq D^2bR(F).
\]
Write
\[
X_i(F) = w_i \{e_i(F)^2 - \E[e_i(F)^2]\}.
\]
Then, we have $\abs{X_i(F)}\leq bD^2$ and $\sum_i E[X_i(F)^2] \leq D^2b R(F)$. By two-sided Bernstein's inequality, for every $s>0$,
$$
\rP\left(\abs{\sum_i X_i(F)}> D\sqrt{2bR(F)s} + \frac23 D^2bs\right) \leq 2e^{-s}.
$$
Define $H=\log(2J)+t$ for $t>0$. Noting that $\sum_i X_i(F) = R_w(F) - R(F)$, taking a union bound over the net with $s=H$ gives
$$
\abs{R_w(F)-R(F)} \leq  D\sqrt{2bR(F)H} + \frac23 D^2bH,
$$
simultaneously for every $F\in \cF_\epsilon$  with probability at least $1-e^{-t}$. Using $2uv\leq c u^2+c^{-1}v^2$ for any fixed sufficiently small $c>0$ with $u=\sqrt{R(F)}$ and $v=D\sqrt{bH/2}$, we have $D\sqrt{2bR(F)H}\leq cR(F) + D^2bH/(2c)$. Therefore,
\[
 |R_w(F)-R(F)|\leq cR(F)+(\frac{1}{2c}+ \frac23)D^2 b\{\log(2J)+t\},
\]
with probability at least $1-e^{-t}$. 

Write $M(F)=2\sum_i w_i \epsilon_i e_i(F)$. Conditioned on $\cD \coloneq \sigma\left(\{(V_i,Z_i)\}_i\right)$, $M(F)$ is $q_F$-sub-Gaussian with $q_F = 2\sigma \sqrt{bR_w(F)}$ since
$$
\E[\exp\{\lambda M(F)\}|\cD] \leq \exp\{2\sigma^2\lambda^2 \sum_i w_i^2 e_i(F)^2\} \leq \exp\{\frac{\lambda^2}{2} q_F^2\}.
$$
Using the conditional sub-Gaussian tail bound and a union bound argument, we have
$$
  \abs{M(F)} \leq 2\sigma\sqrt{2bR_w(F) H},
$$
simultaneously for every $F\in \cF_\epsilon$ with probability at least $1-e^{-t}$. Using $2\sigma \sqrt{2bR_w(F)H} \leq cR_w(F) + 2\sigma^2 bH/c$ for sufficiently small $c>0$ yields
$$
  \abs{M(F)} \leq cR_w(F) + \frac{2\sigma^2}{c}b[\log(2J) + t],
$$
simultaneously for every $F\in \cF_\epsilon$ with probability at least $1-e^{-t}$. 

We next extend these inequalities to any $F\in \cF$. Given that $F$, there exists an net element $F_0\in \cF_\epsilon$ such that $F_0\in \cF$ and $\norm{F-F_0}_\infty\leq \epsilon$. Therefore,
$$
  \abs{e_i(F)^2 - e_i(F_0)^2} = \abs{F(V_i)-F_0(V_i)} \abs{F(V_i)+F_0(V_i)-2\mu_i(Z_i)} \leq 2\epsilon D.
$$
Thus, $\abs{R_w(F)-R_w(F_0)}\leq 2\epsilon D$. Taking expectation gives $\abs{R(F)-R(F_0)}\leq 2\epsilon D$. That is, a sup-norm change of at most $\epsilon$ changes either squared-error risk by at most $2D\epsilon$. Then, we have
\begin{align*}
  \abs{R_w(F)-R(F)} &\leq \abs{R_w(F_0)-R(F_0)} + \abs{R_w(F)-R_w(F_0)} + \abs{R(F)-R(F_0)}\\
   &\leq c R(F_0) + (\frac{1}{2c} + \frac23)D^2 bH + 4\epsilon D\\
   &\leq cR(F) + (\frac{1}{2c} + \frac23)D^2 bH + (4+2c)\epsilon D,
\end{align*}
with probability at least $1-e^{-t}$.

For $M(\cdot)$, we have $\abs{M(F)-M(F_0)} = \abs{2\sum_i w_i \epsilon_i (F(V_i)-F_0(V_i))}\leq 2\epsilon W$, where $W\coloneq \sum_i w_i \abs{\epsilon_i}$. It remains to bound $W$. By $\rP(\abs{\epsilon_i}>u|\cD)\leq 2\exp\{-u^2/(2\sigma^2)\}$, we have for any $m\geq 2$,
$$
\begin{aligned}
\E[|\epsilon_i|^m | \mathcal D]
&=\int_0^\infty m u^{m-1}
   \mathbb P(|\epsilon_i|>u\mid\mathcal D)\,du\leq 2m\int_0^\infty u^{m-1}e^{-u^2/(2\sigma^2)}\,du \leq m!(C\sigma)^m.
\end{aligned}
$$
Define $m_i = \E(\abs{\epsilon_i}| \cD)$ and $U_i=\abs{\epsilon_i}-m_i$. By $\abs{a-b}^m \leq 2^{m-1}(\abs{a}^m + \abs{b}^m)$ and Jensen's inequality,
$$
  \E(\abs{U_i}^m| \cD)\leq 2^{m-1}[\E(\abs{\epsilon_i}^m|\cD) + \E(m_i^m)|\cD]\leq m! (C\sigma)^m.
$$
Thus, $\E(\abs{w_i U_i}^m| \cD)\leq m! C^2 \sigma^2 w_i^2 (C\sigma b)^{m-2}$, with variance parameter $C^2\sigma^2w_i^2 \leq C^2\sigma^2b$ and scale parameter $C\sigma b$. Bernstein's inequality therefore gives
$$
\sum_i w_i U_i \leq C\sigma(\sqrt{bt} + bt),
$$
with probability at least $1-e^{-t}$. Also, conditioned sub-Gaussianity implies
\[
m_i \leq \sqrt{\E(\epsilon^2_i|\cD)}\leq \sigma.
\]
Therefore,
$$
 W= \sum_i w_i m_i + \sum_i w_i U_i \leq C\sigma(1+\sqrt{bt}+bt),
$$
with probability at least $1-e^{-t}$. Since $\epsilon\leq1$, $\epsilon(1+\sqrt{bt}+bt)\leq C(\epsilon+bt)$. Therefore,
$$
\abs{M(F)-M(F_0)}\leq C\sigma (\epsilon+bt),
$$
with probability at least $1-e^{-t}$. Therefore,
\begin{align*}
  \abs{M(F)} &\leq \abs{M(F_0)} + \abs{M(F)-M(F_0)} \\
  &\leq cR_w(F_0) + \frac{2\sigma^2}{c}bH + C\sigma(\epsilon+bt)\\
  &\leq cR_w(F) + \frac{2\sigma^2}{c}bH + 2c\epsilon D + C\sigma(\epsilon + bt).
\end{align*}
with probability at least $1-Ce^{-t}$.

Choosing $c\leq 1/4$ that is small enough therefore proves, simultaneously for every $F\in\mathcal F$,
\begin{align}
 |R_w(F)-R(F)|&\leq\tfrac14R(F)+V,\notag\\
 \left|2\sum_iw_i\epsilon_i\{F(V_i)-\mu_i(Z_i)\}\right|
 &\leq\tfrac14R_w(F)+V,\qquad
 V=C\{b[\log(2J)+t]+\epsilon\},
 \label{eq:weighted-oracle-events}
\end{align}
with probability at least $1-Ce^{-t}$.

Finally, we prove these inequalities for a weighted least-squares minimizer $\hF\in \cF$. Define $L_w(G) = \sum_i w_i[Y_i-G(V_i)]^2$. By the definition of $\hF$, 
$$
  L_w(\hF)\leq \inf_{G\in \cF} L_w(G) + \zeta \leq L_w(F) + \zeta,
$$
for any $F\in \cF$. Since $Y_i-G(V_i) = \epsilon_i - e_i(G)$,
$$
  L_w(G) = \sum_i w_i \{\epsilon_i^2 - 2\epsilon_i e_i(G) + e_i(G)^2\} = \sum_i w_i \epsilon^2_i - M(G) + R_w(G).
$$
Thus, 
\begin{equation}
  R_w(\hF) \leq R_w(F) + M(\hF) - M(F) + \zeta.
\label{eq:inequality of Rw(hF) and Rw(f)}
\end{equation}
Work on the former event of \eqref{eq:weighted-oracle-events}. Then, 
$$
\abs{M(\hF)-M(F)} \leq \abs{M(\hF)} + \abs{M(F)} \leq \frac{1}{4}R_w(\hF) + \frac{1}{4}R_w(F) + 2V.
$$
Substituting into \eqref{eq:inequality of Rw(hF) and Rw(f)} gives
$$
  \frac{3}{4}R_w(\hF) \leq \frac{5}{4}R_w(F) + 2V + \zeta.
$$
By $\eqref{eq:weighted-oracle-events}$, $3R(F)/4 - V \leq R_w(F) \leq 5R(F)/4 + V$, whose upper bound implies
$$
  R_w(\hF)\leq \frac{25}{12}R(F) + \frac{13}{3}V + \frac43 \zeta.
$$
Using the lower bound gives
$$
  R(\hF) \leq \frac{4}{3}(R_w(\hF)+V)\leq \frac{25}{9}R(F) + \frac{64}{9}V + \frac{16}{9}\zeta.
$$
Combing the two inequalities, choosing a sufficiently large constant $C$ and taking infnimum for $F\in \cF$ gives
$$
R_w(\hF) + R(\hF) \leq C [\inf_{F\in \cF}R(F) + V + \zeta],
$$
which completes the proof.

\end{proof}

\subsection{Proof of Proposition~\ref{prop:source-prediction-oracle}}

\begin{proof}
Apply Lemma~\ref{lem:weighted-regression-oracle} with indices $(k,i)$, weights $w_{ki}=1/(Kn_k)$, observable inputs $(k,\hbz_i^{\factoridx{k}})$, and latent signals $\bbeta_k^\top g(\bff_i^{\factoridx{k}})$. Conditional on $\mathcal U$, the samples retain their independent population laws. Here $b=n_{\factoridx{\mathrm S}}^{-1}$; choose $\epsilon=b$. All predictions and signals are bounded by fixed constants. For any $G\in \cG$ write
\[
 G(\hbz_{\factoridx{\mathrm{new}}}^{\factoridx{k}})-g(\bff_{\factoridx{\mathrm{new}}}^{\factoridx{k}})
 =[G(\hbz_{\factoridx{\mathrm{new}}}^{\factoridx{k}})-g_T(\hbz_{\factoridx{\mathrm{new}}}^{\factoridx{k}})]
  +[g(T^{-1}\hbz_{\factoridx{\mathrm{new}}}^{\factoridx{k}})-g(\bff_{\factoridx{\mathrm{new}}}^{\factoridx{k}})].
\]
Both $T^{-1}\hbz_{\factoridx{\mathrm{new}}}^{\factoridx{k}}$ and $\bff_{\factoridx{\mathrm{new}}}^{\factoridx{k}}$ lie in $\mathcal X_g$. Applying \eqref{eq:downstream-lipschitz} there and using the bound on $\|T^{-1}\|_{\mathrm{op}}$ gives
\[
 \frac1K\sum_k\E_k|\bbeta_k^\top G(\hbz_{\factoridx{\mathrm{new}}}^{\factoridx{k}})-\bbeta_k^\top g(\bff_{\factoridx{\mathrm{new}}}^{\factoridx{k}})|^2
 \leq C\left\{\sup_{\bz\in\mathcal Z}\|G(\bz)-g_T(\bz)\|_2^2
                  +L_g^2\bar a_{\factoridx{\mathrm S}}(t)\right\}.
\]
Here, it is valid to use the true coefficients since 
$$
  \inf_{\substack{G\in \cG\\ \|\bb_k\|_2\leq B_\beta}} R(G,\{\bb_k\}_{k=1}^K) \leq \inf_{G \in \cG} R(G, \{\bbeta_k\}_{k=1}^K). 
$$

Taking the infimum and applying the lemma gives the desired result.
\end{proof}

\subsection{Approximation error without alignment}

For comparison, the ideal source signals in unaligned local coordinates $\boldsymbol w^{\factoridx{k}}=R^{\factoridx{k}}\bff^{\factoridx{k}}$, with invertible $R^{\factoridx{k}}$, are
\[
 m_k(\boldsymbol w)
 =\bbeta_k^\top g((R^{\factoridx{k}})^{-1}\boldsymbol w).
\]
The shared representation $G$ outputs $d$ features, which each source combines linearly. If different local coordinates make the signals $m_k$ span more than $d$ dimensions, they cannot all be represented exactly. The next proposition quantifies the resulting error.

\begin{proposition}[Approximation gap for a shared representation]
\label{prop:unaligned-approximation}
Let $\mu$ be a probability measure on a common input domain $\mathcal W$, and let $m_1,\ldots,m_K\in L^2(\mu)$. Define the normalized Gram matrix and its spectral tail by
\begin{equation}
 (S_\mu)_{k\ell}=\frac1K\langle m_k,m_\ell\rangle_{L^2(\mu)},
 \qquad
 \Delta_d(\mu)=\sum_{j=d+1}^K\lambda_j(S_\mu),
 \label{eq:unaligned-gram-tail}
\end{equation}
where the eigenvalues are arranged in decreasing order and the sum is zero when $d\geq K$. Then
\begin{equation}
 \inf_{\substack{G_1,\ldots,G_d\in L^2(\mu)\\
                  \boldsymbol b_1,\ldots,\boldsymbol b_K\in\bR^d}}
 \frac1K\sum_{k=1}^K
 \|m_k-\boldsymbol b_k^\top G\|_{L^2(\mu)}^2
 =\Delta_d(\mu),
 \qquad G=(G_1,\ldots,G_d)^\top.
 \label{eq:unaligned-approximation-identity}
\end{equation}
If probability measures $\rP_1,\ldots,\rP_K$ on $\mathcal W$ satisfy $\rP_k\geq c_{\factoridx{\mathrm{ov}}}\mu$ for every $k$, where $c_{\factoridx{\mathrm{ov}}}>0$, then every such representation and collection of heads satisfy
\begin{equation}
 \frac1K\sum_{k=1}^K
 \|m_k-\boldsymbol b_k^\top G\|_{L^2(\rP_k)}^2
 \geq c_{\factoridx{\mathrm{ov}}}\Delta_d(\mu).
 \label{eq:unaligned-overlap-lower}
\end{equation}
Here, the measure inequality means $\rP_k(A)\geq c_{\factoridx{\mathrm{ov}}}\mu(A)$ for every measurable set $A$.
\end{proposition}

Proposition~\ref{prop:unaligned-approximation} shows that when the unaligned signals span more than $d$ dimensions in $L^2(\mu)$, their minimum approximation error under $\mu$ is strictly positive. Under the overlap condition, a positive lower bound also holds for the actual source distributions. This error cannot be eliminated by more data or more flexible feature functions while keeping $d$ outputs. After alignment, all source signals are linear combinations of the same $d$ components of $g_T$, so the unrestricted approximation error is zero.

\begin{proof}
Fix a representation $G$ and set $V_G=\operatorname{span}\{G_1,\ldots,G_d\}\subset L^2(\mu)$. This finite-dimensional subspace is closed. Minimizing over $\boldsymbol b_k$ gives the orthogonal projection $\Pi_{V_G}m_k$, and every subspace of dimension at most $d$ can be represented by some $G$. Thus the left-hand side of \eqref{eq:unaligned-approximation-identity} equals
\[
 \inf_{\dim(V)\leq d}\frac1K\sum_{k=1}^K
 \|m_k-\Pi_Vm_k\|_{L^2(\mu)}^2.
\]
Define the positive finite-rank operator
\[
 \mathcal K_\mu h=\frac1K\sum_{k=1}^K
       \langle m_k,h\rangle_{L^2(\mu)}m_k,
 \qquad h\in L^2(\mu).
\]
Now fix a finite-dimensional subspace $V$ and set
\[
 E=V+\operatorname{span}\{m_1,\ldots,m_K\}.
\]
Both $\mathcal K_\mu$ and $\Pi_V\mathcal K_\mu$ have ranges contained in $E$. Choose an orthonormal basis $e_1,\ldots,e_\ell$ of $V$ and extend it to an orthonormal basis $e_1,\ldots,e_N$ of $E$. By the definition of the trace and Parseval's identity,
\[
 \begin{aligned}
 \operatorname{tr}(\mathcal K_\mu)
 &=\sum_{j=1}^N\langle\mathcal K_\mu e_j,e_j\rangle =\frac1K\sum_{k=1}^K\sum_{j=1}^N
       |\langle m_k,e_j\rangle|^2
 =\frac1K\sum_{k=1}^K\|m_k\|^2,
 \end{aligned}
\]
where the last equality uses $m_k\in E$. Moreover, $\Pi_V$ is self-adjoint, with $\Pi_Ve_j=e_j$ for $j\leq\ell$ and $\Pi_Ve_j=0$ for $j>\ell$. Therefore,
\[
 \begin{aligned}
 \operatorname{tr}(\Pi_V\mathcal K_\mu)
 &=\sum_{j=1}^N\langle\Pi_V\mathcal K_\mu e_j,e_j\rangle\\
 &=\sum_{j=1}^N\langle\mathcal K_\mu e_j,\Pi_Ve_j\rangle
 =\sum_{j=1}^{\ell}\langle\mathcal K_\mu e_j,e_j\rangle\\
 &=\frac1K\sum_{k=1}^K\sum_{j=1}^{\ell}
       |\langle m_k,e_j\rangle|^2
 =\frac1K\sum_{k=1}^K\|\Pi_Vm_k\|^2.
 \end{aligned}
\]
Finally, the orthogonality of $\Pi_Vm_k$ and $m_k-\Pi_Vm_k$ gives
\[
 \|m_k-\Pi_Vm_k\|^2=\|m_k\|^2-\|\Pi_Vm_k\|^2.
\]
Averaging over $k$ and substituting the two trace identities yields
\[
 \frac1K\sum_k\|m_k-\Pi_Vm_k\|_{L^2(\mu)}^2
 =\operatorname{tr}(\mathcal K_\mu)
  -\operatorname{tr}(\Pi_V\mathcal K_\mu).
\]
To identify the eigenvalues, let $J:\bR^K\to L^2(\mu)$ be
$J\boldsymbol a=K^{-1/2}\sum_k a_km_k$.
Then $J^*J=S_\mu$ and $JJ^*=\mathcal K_\mu$ with $J^*$ being the adjoint operator of $J$, so their nonzero eigenvalues agree. If $(\phi_j)$ is an orthonormal collection of eigenfunctions for the positive eigenvalues of $\mathcal K_\mu$, then
\[
 \operatorname{tr}(\Pi_V\mathcal K_\mu)
 =\sum_{j}\lambda_j(S_\mu)\|\Pi_V\phi_j\|_{L^2(\mu)}^2
 \leq\sum_{j=1}^{\min(d,K)}\lambda_j(S_\mu).
\]
Indeed, each squared projection norm lies in $[0,1]$ and their sum is at most $\dim(V)\leq d$. Subtracting this maximum from $\operatorname{tr}(\mathcal K_\mu)=\sum_j\lambda_j(S_\mu)$ proves \eqref{eq:unaligned-approximation-identity}. Finally, the measure inequalities give
\[
 \frac1K\sum_k\int|m_k-\boldsymbol b_k^\top G|^2\,d\rP_k
 \geq\frac{c_{\factoridx{\mathrm{ov}}}}{K}
       \sum_k\int|m_k-\boldsymbol b_k^\top G|^2\,d\mu
 \geq c_{\factoridx{\mathrm{ov}}}\Delta_d(\mu),
\]
which proves \eqref{eq:unaligned-overlap-lower}.
\end{proof}

\begin{proof}[Proof of Proposition~\ref{prop:unaligned-positive-gap}]
Equation~\eqref{eq:unaligned-approximation-identity} gives the stated infimum over square-integrable feature functions. For any measurable $G$ with finite risk, each prediction $\boldsymbol b_k^\top G$ belongs to $L^2(\mu)$ because $m_k\in L^2(\mu)$. These predictions span a subspace of dimension at most $d$, so a basis padded with zeros represents them using $d$ square-integrable features. Allowing all measurable $G$ therefore does not reduce the infimum. Finally, $\operatorname{rank}(S_\mu)=\dim\operatorname{span}\{m_1,\ldots,m_K\}$, so the spectral tail is positive exactly when this dimension exceeds $d$.
\end{proof}

\subsection{Comparison for estimated PCA inputs}

Proposition~\ref{prop:unaligned-approximation} concerns ideal local coordinates, while fitted PCA factors also contain projected idiosyncratic noise. To connect the two, fix a preprocessing realization on $\mathcal E_t$, so the fitted coordinate maps $\widehat R^{\factoridx{k}}$ are held fixed. Apply the proposition with $R^{\factoridx{k}}=\widehat R^{\factoridx{k}}$ and $\rP_k$ the distribution of $\widehat R^{\factoridx{k}}\bff_{\factoridx{\mathrm{new}}}^{\factoridx{k}}$ for this fixed preprocessing. Corollary~\ref{cor:unaligned-source-comparison} shows that the positive lower bound persists when the effect of this perturbation on prediction vanishes, while the aligned prediction error can tend to zero.

\begin{corollary}[Aligned versus unaligned source prediction]
\label{cor:unaligned-source-comparison}
Suppose the assumptions of Proposition~\ref{prop:source-prediction-oracle} hold along $t=t_n\to\infty$. For the conditional signals and laws above, suppose the overlap condition of Proposition~\ref{prop:unaligned-approximation} holds with a $\mathcal U$-measurable common measure $\mu$ and $\Delta_d(\mu)\geq\Delta_*>0$, with probability tending to one, where $c_{\factoridx{\mathrm{ov}}}$ and $\Delta_*$ are fixed.

Let $\mathcal R_{\factoridx{\mathrm S}}^{\factoridx{\mathrm{un}}}$ be the population source signal risk of any fitted predictor using unaligned PCA factors, a shared $d$-output representation, and linear heads with norms at most $B_\beta$. Assume the representation is $L_{\factoridx{\mathrm{un}}}$-Lipschitz on a common domain containing the ideal local and fitted PCA inputs, with deterministic $L_{\factoridx{\mathrm{un}}}$. If
\[
 E_{\factoridx{\mathrm S}}(t_n)\longrightarrow0\quad\text{in probability},
 \qquad
 L_{\factoridx{\mathrm{un}}}^2\frac1K\sum_kp_k^{-1}\longrightarrow0,
\]
then
\[
 \mathcal R_{\factoridx{\mathrm S}}\longrightarrow0\quad\text{in probability},
 \qquad
 \rP\!\left\{\mathcal R_{\factoridx{\mathrm S}}^{\factoridx{\mathrm{un}}}
 \geq c_{\factoridx{\mathrm{ov}}}\Delta_*/4\right\}\longrightarrow1.
\]
\end{corollary}

We first establish the finite-sample comparison. Conditional on preprocessing, write
\[
 \boldsymbol w_{\factoridx{\mathrm{new}}}^{\factoridx{k}}
 =\widehat R^{\factoridx{k}}\bff_{\factoridx{\mathrm{new}}}^{\factoridx{k}},
 \qquad
 m_{\factoridx{k,\mathcal U}}(\boldsymbol w)
 =\bbeta_k^\top g((\widehat R^{\factoridx{k}})^{-1}\boldsymbol w).
\]
\begin{lemma}[Finite-sample comparison of aligned and unaligned prediction]
\label{lem:unaligned-finite-comparison}
Under the assumptions of Proposition~\ref{prop:source-prediction-oracle}, fix a preprocessing realization in $\mathcal E_t^{\factoridx{\mathrm{reg}}}$ for which every $\widehat R^{\factoridx{k}}$, $1\leq k\leq K$, is invertible and
\begin{equation}
 e_{\factoridx{\mathrm{PCA}}}^2(\mathcal U)
 :=\frac1K\sum_{k=1}^K\E_k\|\widehat L^{\factoridx{k}}\bu_{\factoridx{\mathrm{new}}}^{\factoridx{k}}\|_2^2
 \leq\frac CK\sum_{k=1}^Kp_k^{-1}.
 \label{eq:unaligned-pca-deviation}
\end{equation}
The above invertibility and inequality hold on $\mathcal E_t$ by Proposition~\ref{prop:local-pca}. Define $\rP_{\factoridx{k,\mathcal U}}^{\factoridx{\mathrm{loc}}}=\operatorname{Law}(\boldsymbol w_{\factoridx{\mathrm{new}}}^{\factoridx{k}}\mid\mathcal U)$. Suppose there is a $\mathcal U$-measurable probability measure $\mu_{\factoridx{\mathcal U}}$ such that
\begin{equation}
 \rP_{\factoridx{k,\mathcal U}}^{\factoridx{\mathrm{loc}}}\geq c_{\factoridx{\mathrm{ov}}}\mu_{\factoridx{\mathcal U}}
 \quad(1\leq k\leq K),
 \label{eq:unaligned-conditional-overlap}
\end{equation}
where $c_{\factoridx{\mathrm{ov}}}>0$. Let $\Delta_{\factoridx{d,\mathcal U}}$ be the tail in \eqref{eq:unaligned-gram-tail} for the functions $m_{\factoridx{k,\mathcal U}}$ and measure $\mu_{\factoridx{\mathcal U}}$. Consider any fitted unaligned predictor
$\hat{\boldsymbol b}_k^\top\hat g_{\factoridx{\mathrm{un}}}(\hbf^{\factoridx{k}}(\bx_{\factoridx{\mathrm{new}}}^{\factoridx{k}}))$
whose shared representation has $d$ outputs and is Lipschitz with a deterministic constant $L_{\factoridx{\mathrm{un}}}$ on a common domain containing both $\boldsymbol w_{\factoridx{\mathrm{new}}}^{\factoridx{k}}$ and $\hbf^{\factoridx{k}}(\bx_{\factoridx{\mathrm{new}}}^{\factoridx{k}})$, and whose coefficients satisfy $\|\hat{\boldsymbol b}_k\|_2\leq B_\beta$. Then its population source signal risk satisfies
\begin{align}
 \mathcal R_{\factoridx{\mathrm S}}^{\factoridx{\mathrm{un}}}
 &:=\frac1K\sum_k\E_k
   |\hat{\boldsymbol b}_k^\top\hat g_{\factoridx{\mathrm{un}}}(\hbf^{\factoridx{k}}(\bx_{\factoridx{\mathrm{new}}}^{\factoridx{k}}))
       -\bbeta_k^\top g(\bff_{\factoridx{\mathrm{new}}}^{\factoridx{k}})|^2\notag\\
 &\geq
 \left[\sqrt{c_{\factoridx{\mathrm{ov}}}\Delta_{\factoridx{d,\mathcal U}}}
       -B_\beta L_{\factoridx{\mathrm{un}}}e_{\factoridx{\mathrm{PCA}}}(\mathcal U)\right]_+^2,
 \label{eq:unaligned-estimated-risk-lower}
\end{align}
where $[x]_+=\max(x,0)$. 

On the conditional source-learning event of Proposition~\ref{prop:source-prediction-oracle}, the aligned fit also satisfies $\mathcal R_{\factoridx{\mathrm S}}\leq CE_{\factoridx{\mathrm S}}(t)$. Consequently, it has strictly smaller source signal risk whenever
\begin{equation}
 CE_{\factoridx{\mathrm S}}(t)
 <\left[\sqrt{c_{\factoridx{\mathrm{ov}}}\Delta_{\factoridx{d,\mathcal U}}}
       -B_\beta L_{\factoridx{\mathrm{un}}}e_{\factoridx{\mathrm{PCA}}}(\mathcal U)\right]_+^2.
 \label{eq:unaligned-strict-source-comparison}
\end{equation}
\end{lemma}

\begin{proof}
Hold preprocessing and the fitted predictors fixed. The exact PCA identity is
\[
 \hbf^{\factoridx{k}}(\bx_{\factoridx{\mathrm{new}}}^{\factoridx{k}})=\boldsymbol w_{\factoridx{\mathrm{new}}}^{\factoridx{k}}+\widehat L^{\factoridx{k}}\bu_{\factoridx{\mathrm{new}}}^{\factoridx{k}},
 \qquad
 m_{\factoridx{k,\mathcal U}}(\boldsymbol w_{\factoridx{\mathrm{new}}}^{\factoridx{k}})=\bbeta_k^\top g(\bff_{\factoridx{\mathrm{new}}}^{\factoridx{k}}).
\]
Define the ideal-input prediction error and the change in prediction caused by the PCA noise as
\begin{align*}
 A_k&=\hat{\boldsymbol b}_k^\top\hat g_{\factoridx{\mathrm{un}}}(\boldsymbol w_{\factoridx{\mathrm{new}}}^{\factoridx{k}})
       -\bbeta_k^\top g(\bff_{\factoridx{\mathrm{new}}}^{\factoridx{k}}),\\
 D_k&=\hat{\boldsymbol b}_k^\top
       \{\hat g_{\factoridx{\mathrm{un}}}(\hbf^{\factoridx{k}}(\bx_{\factoridx{\mathrm{new}}}^{\factoridx{k}}))
                    -\hat g_{\factoridx{\mathrm{un}}}(\boldsymbol w_{\factoridx{\mathrm{new}}}^{\factoridx{k}})\}.
\end{align*}
Proposition~\ref{prop:unaligned-approximation} and \eqref{eq:unaligned-conditional-overlap} imply
\[
 \frac1K\sum_k\E_k|A_k|^2\geq c_{\factoridx{\mathrm{ov}}}\Delta_{\factoridx{d,\mathcal U}}.
\]
The coefficient and Lipschitz bounds give
\[
 |D_k|\leq B_\beta L_{\factoridx{\mathrm{un}}}\|\widehat L^{\factoridx{k}}\bu_{\factoridx{\mathrm{new}}}^{\factoridx{k}}\|_2,
 \qquad
 \frac1K\sum_k\E_k|D_k|^2
 \leq B_\beta^2L_{\factoridx{\mathrm{un}}}^2e_{\factoridx{\mathrm{PCA}}}^2(\mathcal U).
\]
Apply the reverse triangle inequality in the product $L^2$ space with norm
$\|(v_k)_k\|^2=K^{-1}\sum_k\E_k|v_k|^2$ to obtain
\[
 \sqrt{\mathcal R_{\factoridx{\mathrm S}}^{\factoridx{\mathrm{un}}}}
 =\|(A_k+D_k)_k\|
 \geq\left[\|(A_k)_k\|-\|(D_k)_k\|\right]_+.
\]
Substitution proves \eqref{eq:unaligned-estimated-risk-lower}. The local-PCA bound in \eqref{eq:unaligned-pca-deviation} follows from \eqref{eq:local-pca-fresh-error}, applied separately in each dataset and then averaged. Since the ideal input uses the same random map $\widehat R^{\factoridx{k}}$ as the fitted PCA, this perturbation is exactly $\widehat L^{\factoridx{k}}\bu_{\factoridx{\mathrm{new}}}^{\factoridx{k}}$. Finally, intersecting the deterministic lower bound with the source oracle inequality proves \eqref{eq:unaligned-strict-source-comparison}.
\end{proof}

\begin{proof}[Proof of Corollary~\ref{cor:unaligned-source-comparison}]
Intersect $\mathcal E_{t_n}\cap\mathcal E_{t_n}^{\factoridx{\mathrm{reg}}}$ with the event on which the conditional overlap condition and $\Delta_d(\mu)\geq\Delta_*$ hold. This intersection has probability tending to one. By \eqref{eq:unaligned-pca-deviation} and the assumed limit for $L_{\factoridx{\mathrm{un}}}$, the perturbation term $B_\beta L_{\factoridx{\mathrm{un}}}e_{\factoridx{\mathrm{PCA}}}(\mathcal U)$ is at most $\sqrt{c_{\factoridx{\mathrm{ov}}}\Delta_*}/2$ for all sufficiently large sample sizes on this event. Lemma~\ref{lem:unaligned-finite-comparison} therefore gives the asserted positive lower bound with probability tending to one. Proposition~\ref{prop:source-prediction-oracle} and $E_{\factoridx{\mathrm S}}(t_n)\to0$ in probability give $\mathcal R_{\factoridx{\mathrm S}}\to0$ in probability, since the conditional source-learning failure probability is $O(e^{-t_n})$.
\end{proof}

\subsection{Decoding the learned representation}

The decoder bound also accounts for amplification of input error by the learned representation.
Every admissible source network in $\cG$ has a finite Lipschitz constant. In particular,
\begin{equation}
 L_{\hat g}:=\operatorname{Lip}(\hat g)
 \leq \mathfrak L_g:=\sqrt{r d}\,W_g^{L_g^{\factoridx{\mathrm{net}}}+1}N_g^{L_g^{\factoridx{\mathrm{net}}}}.
 \label{eq:downstream-network-stability}
\end{equation}
Indeed, multiplying the operator-norm bounds $\sqrt{\hs N_g}W_g$, $N_gW_g$, and $\sqrt{dN_g}W_g$ for the first, intermediate, and last weight matrices, and using the nonexpansiveness of ReLU and clipping\, yields $\mathfrak L_g$. We use this deterministic expression for $\mathfrak L_g$ in the rate and remainder bounds below.

\begin{proposition}[A decoder for the shared representation]
\label{prop:representation-decoder}
Let
\[
\mathcal S=\sigma(\mathcal U,\mathcal D_1,\ldots,\mathcal D_K),
\]
and stack the source coefficients as
\[
 C_\beta=(\bbeta_1,\ldots,\bbeta_K)^\top,\qquad
 \widehat C_\beta=(\hat\bbeta_1,\ldots,\hat\bbeta_K)^\top,\qquad
 A_\beta=C_\beta^\dagger\widehat C_\beta.
\]
Under Condition~\ref{ass:source-diversity-coverage}, this theoretical, $\mathcal S$-measurable decoder $A_\beta$ satisfies $\|A_\beta\|_{\mathrm{op}}\leq B_\beta/\sqrt\nu$. Define
\begin{equation}
 e_{\factoridx{\mathrm{rep},0}}(A)=\E_0\|A\hat g(\hbz_{\factoridx{\mathrm{new}}}^{\factoridx{0}})-g(\bff_{\factoridx{\mathrm{new}}}^{\factoridx{0}})\|_2^2.
 \label{eq:representation-error-definition}
\end{equation}
Then, conditional on $\mathcal S$ on $\mathcal E_t^{\factoridx{\mathrm{reg}}}$,
\begin{equation}
 e_{\factoridx{\mathrm{rep},0}}(A_\beta)
 \leq\frac C\nu\left\{
 \kappa\mathcal R_{\factoridx{\mathrm S}}
 +B_\beta^2L_{\hat g}^2[\kappa\bar a_{\factoridx{\mathrm S}}(t)+a_0(t)]\right\}.
 \label{eq:representation-decoder-bound}
\end{equation}
\end{proposition}

Proposition~\ref{prop:source-prediction-oracle} bounds the average squared prediction error across the source tasks. Proposition~\ref{prop:representation-decoder} uses this bound to control the target mean-square error of the decoded representation $A_\beta\hat g(\hat{\boldsymbol z}_{\factoridx{\mathrm{new}}}^{\factoridx{0}})$. The decoder accounts for the ambiguity in the learned representation. For example, reversing the sign of one learned feature and of its coefficient in every source preserves all source predictions. To see what the source predictions determine, fix an ideal aligned input $\bz=T\bff$. If the fitted predictions agree with the true signals for every source at this input, then $\widehat C_\beta\hat g(\bz)=C_\beta g(\bff)$. Source diversity gives $C_\beta^\dagger C_\beta=\mathbf I_d$, so $A_\beta\hat g(\bz)=g(\bff)$. When predictions are imperfect and inputs are estimated, \eqref{eq:representation-decoder-bound} bounds this decoding error on the target population. The factor $1/\nu$ bounds the amplification of squared prediction errors by the decoder, $\kappa$ accounts for the change from the source to the target factor law, and $\bar a_{\factoridx{\mathrm S}}(t)$ and $a_0(t)$ account for factor estimation in the sources and target.

\begin{proof}
The diversity condition gives $\|C_\beta^\dagger\|_{\mathrm{op}}\leq(K\nu)^{-1/2}$, while the fitted coefficient bound gives $\|\widehat C_\beta\|_{\mathrm{op}}\leq\sqrt K B_\beta$. Combing these bounds yields $\norm{A_\beta}_{\op}\leq B_\beta/\sqrt{\nu}$. This proves the decoder-norm bound. 

Since $C_\beta^\dagger C_\beta=\mathbf I_d$,
\begin{align}
 A_\beta\hat g(\bz)-g_T(\bz)
 &=C_\beta^\dagger\{\widehat C_\beta\hat g(\bz)-C_\beta g_T(\bz)\},\notag\\
 \|A_\beta\hat g(\bz)-g_T(\bz)\|_2^2
 &\leq\frac1{K\nu}\sum_{k=1}^K
 |\hat\bbeta_k^\top\hat g(\bz)-\bbeta_k^\top g_T(\bz)|^2.
 \label{eq:pointwise-decoder}
\end{align}
For the ideal source inputs, write
$R_k^{\factoridx{\mathrm{ideal}}}=\E_k|\hat\bbeta_k^\top\hat g(T\bff_{\factoridx{\mathrm{new}}}^{\factoridx{k}})-\bbeta_k^\top g(\bff_{\factoridx{\mathrm{new}}}^{\factoridx{k}})|^2$. For a fresh pair $(\bff_{\factoridx{\mathrm{new}}}^{\factoridx{k}}, \bu_{\factoridx{\mathrm{new}}}^{\factoridx{k}})$ and the resulting $T\bff_{\factoridx{\mathrm{new}}}^{\factoridx{k}}$ and $\hbz_{\factoridx{\mathrm{new}}}^{\factoridx{k}}=\hH^{\factoridx{k}}(B^{\factoridx{k}} \bff_{\factoridx{\mathrm{new}}}^{\factoridx{k}}+\bu_{\factoridx{\mathrm{new}}}^{\factoridx{k}})$, we have $\E_k \norm{\hbz_{\factoridx{\mathrm{new}}}^{\factoridx{k}}-T\bff_{\factoridx{\mathrm{new}}}^{\factoridx{k}}}_2^2 \leq C a_k(t)$ from Theorem~\ref{thm:uniform-alignment}. Decompose
\begin{align*}
  \hbbeta_k^\top \hg(T\bff_{\factoridx{\mathrm{new}}}^{\factoridx{k}}) - \bbeta_k^\top g(\bff_{\factoridx{\mathrm{new}}}^{\factoridx{k}}) = \hbbeta_k^\top \hg(\hbz_{\factoridx{\mathrm{new}}}^{\factoridx{k}}) - \bbeta^\top_k g(\bff_{\factoridx{\mathrm{new}}}^{\factoridx{k}}) + \hbbeta_k^\top\{\hg(T\bff_{\factoridx{\mathrm{new}}}^{\factoridx{k}})- \hg(\hbz_{\factoridx{\mathrm{new}}}^{\factoridx{k}})\}.
\end{align*}
The second term has absolute value bounded by $B_\beta L_{\hg} \norm{T\bff_{\factoridx{\mathrm{new}}}^{\factoridx{k}} - \hbz_{\factoridx{\mathrm{new}}}^{\factoridx{k}}}_2$. Recall that $\cR_{\factoridx{\rS}}=\sum_{k=1}^K \E_k \abs{\hbbeta_k^\top \hg(\hbz_{\factoridx{\mathrm{new}}}^{\factoridx{k}}) - \bbeta_k^\top g(\bff_{\factoridx{\mathrm{new}}}^{\factoridx{k}})}^2/K$. Applying $(a+b)^2\leq 2a^2 + 2b^2$, taking expectation and averaging over k therefore give
$$
   \frac1K\sum_kR_k^{\factoridx{\mathrm{ideal}}}
 \leq2\mathcal R_{\factoridx{\mathrm S}}
       +CB_\beta^2L_{\hat g}^2\bar a_{\factoridx{\mathrm S}}(t).
$$
Since $g_T(T\bff)=g(\bff)$, setting $\bz=T\bff_{\factoridx{\mathrm{new}}}^{\factoridx{0}}$ gives, by \eqref{eq:pointwise-decoder},
\[
 \norm{A_\beta \hg(T\bff_{\factoridx{\mathrm{new}}}^{\factoridx{0}}) - g(\bff_{\factoridx{\mathrm{new}}}^{\factoridx{0}})}_2^2\leq \sum_{k=1}^K q_k(\bff_{\factoridx{\mathrm{new}}}^{\factoridx{0}}) / (K\nu)
\]
where $q_k\coloneq \abs{\hbbeta_k^\top \hg(T\bff) - \bbeta_k^\top g(\bff)}^2 \geq 0$. The coverage condition $\rP_{\bff^{\factoridx{0}}} \leq \kappa \rP_{\bff^{\factoridx{k}}}$ implies for every nonnegative measurable function $q$, $\E_0 q \leq \kappa \E_k q$. Therefore, $\E_0 q_k(\bff_{\factoridx{\mathrm{new}}}^{\factoridx{0}}) \leq \kappa \E_k q_k(\bff_{\factoridx{\mathrm{new}}}^{\factoridx{k}})$. This yields
$$
  \E_0\|A_\beta\hat g(T\bff_{\factoridx{\mathrm{new}}}^{\factoridx{0}})-g(\bff_{\factoridx{\mathrm{new}}}^{\factoridx{0}})\|_2^2 \leq\frac\kappa\nu\frac1K\sum_kR_k^{\factoridx{\mathrm{ideal}}}.
$$
Using the docomposition
$$
  A_\beta \hg(\hbz_{\factoridx{\mathrm{new}}}^{\factoridx{0}}) - g(\bff_{\factoridx{\mathrm{new}}}^{\factoridx{0}}) = \{A_\beta \hg(T\bff_{\factoridx{\mathrm{new}}}^{\factoridx{0}}) - g(\bff_{\factoridx{\mathrm{new}}}^{\factoridx{0}}) \} + A_\beta\{ \hg(\hbz_{\factoridx{\mathrm{new}}}^{\factoridx{0}}) -\hg(T\bff_{\factoridx{\mathrm{new}}}^{\factoridx{0}}) \},
$$
gives
\begin{align*}
    e_{\factoridx{\mathrm{rep},0}}(A_\beta) &\leq \frac{2\kappa}{\nu}\frac1K\sum_kR_k^{\factoridx{\mathrm{ideal}}} + 2\norm{A_\beta}_{\op}^2 L^2_{\hg} \E_0 \norm{\hbz_{\factoridx{\mathrm{new}}}^{\factoridx{0}}-T\bff_{\factoridx{\mathrm{new}}}^{\factoridx{0}}}_2^2\\
    &\leq \frac{2\kappa}{\nu}\frac1K\sum_kR_k^{\factoridx{\mathrm{ideal}}} + C\norm{A_\beta}_{\op}^2 L^2_{\hg} a_0(t).
\end{align*}
Finally, using $\norm{A_\beta}_{\op}^2\leq B^2_\beta/\nu$ gives
\begin{align*}
    e_{\factoridx{\mathrm{rep},0}}(A_\beta) &\leq \frac{2\kappa}{\nu} \{2\cR_{\factoridx{\rS}} + CB^2_\beta L^2_{\hg} \bar{a}_{\factoridx{\rS}}(t) \} + \frac{CB^2_\beta}{\nu} L^2_{\hg} a_0(t)\\
    &\leq \frac C\nu\left\{\kappa\mathcal R_{\factoridx{\mathrm S}} + B_\beta^2L_{\hat g}^2[\kappa\bar a_{\factoridx{\mathrm S}}(t)+a_0(t)]\right\},
\end{align*}
which is the desired result.
\end{proof}

\subsection{Conditional and joint target prediction bounds}

\begin{proposition}[Conditional target oracle inequality]
\label{prop:conditional-target-oracle}
Under Condition~\ref{ass:downstream-regularity} and the fitting setup in Supplementary Section~\ref{sec:supp-regression-setup}, conditional on $\mathcal S$ on $\mathcal E_t^{\factoridx{\mathrm{reg}}}$, with probability at least $1-Ce^{-t}$ over the target labeled sample,
\begin{align}
 \mathcal R_0(\hat m_0)+\hat{\mathcal R}_0(\hat m_0)
 &\leq C\left\{\inf_{v\in\mathcal H}\E_0
       |v(\hbz_{\factoridx{\mathrm{new}}}^{\factoridx{0}},\hat g(\hbz_{\factoridx{\mathrm{new}}}^{\factoridx{0}}))-m_0(\bff_{\factoridx{\mathrm{new}}}^{\factoridx{0}})|^2
       +\mathfrak C_h(t)+\varepsilon_{\factoridx{\mathrm{opt},0}}\right\}.
 \label{eq:target-conditional-oracle}
\end{align}
For a fixed $\mathcal S$-measurable $A$ with $\|A\|_{\mathrm{op}}\leq B_A$, the infimum is at most $C\{\mathcal A_h(T,A)+L_{h,f}^2a_0(t)+L_{h,g}^2e_{\factoridx{\mathrm{rep},0}}(A)\}$.
\end{proposition}

In \eqref{eq:downstream-lipschitz}, $L_{h,f}$ and $L_{h,g}$ measure sensitivity to the factor and representation inputs, respectively. This separates the two effects that Assumption~6(2) of \citet{chai2026fine} controls with a single Lipschitz constant. In their scalar example $h(f,v)=b(f)+a(f)v$, the smallest admissible $L_{h,g}$ is $\sup_f|a(f)|$.

For fixed $\bff_{\factoridx{\mathrm{new}}}^{\factoridx{0}}$, replacing $g(\bff_{\factoridx{\mathrm{new}}}^{\factoridx{0}})$ by $A\hat g(\hbz_{\factoridx{\mathrm{new}}}^{\factoridx{0}})$ changes the target prediction by at most $L_{h,g}\|A\hat g(\hbz_{\factoridx{\mathrm{new}}}^{\factoridx{0}})-g(\bff_{\factoridx{\mathrm{new}}}^{\factoridx{0}})\|_2$. Squaring and averaging gives the term $L_{h,g}^2e_{\factoridx{\mathrm{rep},0}}(A)$ in Proposition~\ref{prop:conditional-target-oracle}. The upper bound in \eqref{eq:downstream-full-risk} further separates errors from network approximation $\cA_h(T,A_\beta)$, statistical estimation $\mathfrak C_h(t)$, optimization $\varepsilon_{\factoridx{\mathrm{opt}, 0}}$, factor alignment $a_0(t)$, and source learning $[\kappa E_{\factoridx{\mathrm S}}(t)+B_\beta^2 L_{\hat g}^2\{\kappa\bar a_{\factoridx{\mathrm S}}(t)+a_0(t)\}]$. The result also covers the case $L_{h,g}=0$. In this case, $h(f,v)=h_0(f)$ throughout the input box and $h_{T,A}(\bz,v)=h_0(T^{-1}\bz)$ for every admissible $A$. We may therefore take $A=0$ in the approximation bound following \eqref{eq:target-conditional-oracle} without invoking Condition~\ref{ass:source-diversity-coverage}. The displayed bound then contains no source-learning contribution and therefore does not guarantee a transfer improvement through the representation input.

We prove Proposition~\ref{prop:conditional-target-oracle} first and then derive Theorem~\ref{thm:downstream-transfer}.

\begin{proof}
\cblue{We first prove Proposition~\ref{prop:conditional-target-oracle}.} Conditional on $\mathcal S$, the target data are independent of the frozen feature map $\hat g$ and the preprocessing. A sup-norm $\epsilon$-net for $\mathcal H$ on $\mathcal Z\times[-M_g,M_g]^d$ gives an $\epsilon$-net for
$x\mapsto v(\widehat H^{\factoridx{0}}x,\hat g(\widehat H^{\factoridx{0}}x))$ by evaluation at those fixed inputs. Hence the target covering number is bounded by $\exp\{H_h(\epsilon)\}$, without adding the complexity of $\hat g$. Lemma~\ref{lem:weighted-regression-oracle}, with equal weights $1/n_0$ and $\epsilon=1/n_0$, proves \eqref{eq:target-conditional-oracle}.

For any candidate target network $v\in\mathcal H$, 
\begin{align*}
  v(\hbz_{\factoridx{\mathrm{new}}}^{\factoridx{0}}, \hg(\hbz_{\factoridx{\mathrm{new}}}^{\factoridx{0}})) - h(\bff_{\factoridx{\mathrm{new}}}^{\factoridx{0}}, g(\bff_{\factoridx{\mathrm{new}}}^{\factoridx{0}})) &= v(\hbz_{\factoridx{\mathrm{new}}}^{\factoridx{0}}, \hg(\hbz_{\factoridx{\mathrm{new}}}^{\factoridx{0}})) - h_{T,A}(\hbz_{\factoridx{\mathrm{new}}}^{\factoridx{0}}, \hg(\hbz_{\factoridx{\mathrm{new}}}^{\factoridx{0}}))\\
  &\quad + h_{T,A}(\hbz_{\factoridx{\mathrm{new}}}^{\factoridx{0}}, \hg(\hbz_{\factoridx{\mathrm{new}}}^{\factoridx{0}})) - h(\bff_{\factoridx{\mathrm{new}}}^{\factoridx{0}}, g(\bff_{\factoridx{\mathrm{new}}}^{\factoridx{0}})).
\end{align*}
Since $(\hbz_{\factoridx{\mathrm{new}}}^{\factoridx{0}},\hat g(\hbz_{\factoridx{\mathrm{new}}}^{\factoridx{0}}))\in\mathcal Z\times[-M_g,M_g]^d$, the first difference is bounded in absolute value by $\|v-h_{T,A}\|_\infty$. In the second difference, both $(T^{-1}\hbz_{\factoridx{\mathrm{new}}}^{\factoridx{0}},A\hat g(\hbz_{\factoridx{\mathrm{new}}}^{\factoridx{0}}))$ and $(\bff_{\factoridx{\mathrm{new}}}^{\factoridx{0}},g(\bff_{\factoridx{\mathrm{new}}}^{\factoridx{0}}))$ belong to $\mathcal X_h$, so \eqref{eq:downstream-lipschitz} gives
\[
\begin{aligned}
 &\abs{h_{T,A}(\hbz_{\factoridx{\mathrm{new}}}^{\factoridx{0}}, \hg(\hbz_{\factoridx{\mathrm{new}}}^{\factoridx{0}})) - h(\bff_{\factoridx{\mathrm{new}}}^{\factoridx{0}}, g(\bff_{\factoridx{\mathrm{new}}}^{\factoridx{0}}))}\\
 &\quad\leq L_{h,f} \norm{T^{-1} \hbz_{\factoridx{\mathrm{new}}}^{\factoridx{0}} - \bff_{\factoridx{\mathrm{new}}}^{\factoridx{0}}}_2 + L_{h, g}\norm{A\hg(\hbz_{\factoridx{\mathrm{new}}}^{\factoridx{0}}) - g(\bff_{\factoridx{\mathrm{new}}}^{\factoridx{0}})}_2.
\end{aligned}
\]
Since $T^{-1}\hbz_{\factoridx{\mathrm{new}}}^{\factoridx{0}} - \bff_{\factoridx{\mathrm{new}}}^{\factoridx{0}} = T^{-1}(\hbz_{\factoridx{\mathrm{new}}}^{\factoridx{0}} - T\bff_{\factoridx{\mathrm{new}}}^{\factoridx{0}})$, we have
\[
\begin{aligned}
 &|v(\hbz_{\factoridx{\mathrm{new}}}^{\factoridx{0}},\hat g(\hbz_{\factoridx{\mathrm{new}}}^{\factoridx{0}}))-m_0(\bff_{\factoridx{\mathrm{new}}}^{\factoridx{0}})|\\
 &\quad\leq \|v-h_{T,A}\|_\infty
 +L_{h,f}\|T^{-1}\|_{\mathrm{op}}\|\hbz_{\factoridx{\mathrm{new}}}^{\factoridx{0}}-T\bff_{\factoridx{\mathrm{new}}}^{\factoridx{0}}\|_2
 +L_{h,g}\|A\hat g(\hbz_{\factoridx{\mathrm{new}}}^{\factoridx{0}})-g(\bff_{\factoridx{\mathrm{new}}}^{\factoridx{0}})\|_2.
\end{aligned}
\]
Applying $(a+b+c)^2\leq 3(a^2 + b^2 + c^2)$ and taking expectation over a fresh target observation gives 
\begin{align*}
  &\E_0\abs{v(\hbz_{\factoridx{\mathrm{new}}}^{\factoridx{0}}, \hg(\hbz_{\factoridx{\mathrm{new}}}^{\factoridx{0}})) - m_0(\bff_{\factoridx{\mathrm{new}}}^{\factoridx{0}})}^2\\
   &\quad\leq 3\norm{v-h_{T,A}}_\infty^2 + 3L^2_{h,f}\norm{T^{-1}}_{\op}^2 \E_0\norm{\hbz_{\factoridx{\mathrm{new}}}^{\factoridx{0}} - T\bff_{\factoridx{\mathrm{new}}}^{\factoridx{0}}}_2^2\\
   &\qquad+ 3L^2_{h,g} \E_0 \norm{A\hg(\hbz_{\factoridx{\mathrm{new}}}^{\factoridx{0}})-g(\bff_{\factoridx{\mathrm{new}}}^{\factoridx{0}})}_2^2.
\end{align*}
The last two term do not depends on candidate $v$. Recall that $e_{\factoridx{\mathrm{rep},0}}(A)=\E_0\|A\hat g(\hbz_{\factoridx{\mathrm{new}}}^{\factoridx{0}})-g(\bff_{\factoridx{\mathrm{new}}}^{\factoridx{0}})\|_2^2$ and on the alignment event, $\norm{T^{-1}}_{\op}\leq C$, $\E_0\norm{\hbz_{\factoridx{\mathrm{new}}}^{\factoridx{0}}-T\bff_{\factoridx{\mathrm{new}}}^{\factoridx{0}}}_2^2\leq C a_0(t)$. Taking the infmimun over $v\in \cH$ therefore gives $C\{\mathcal A_h(T,A)+L_{h,f}^2a_0(t)+L_{h,g}^2e_{\factoridx{\mathrm{rep},0}}(A)\}$.

\cblue{To prove Theorem~\ref{thm:downstream-transfer}}, set $A=A_\beta$ and substitute Propositions~\ref{prop:source-prediction-oracle} and \ref{prop:representation-decoder}. Finally, let $\cE_{\factoridx{\rS}}$ and $\cE_0$ be the success events for the source and target oracle inequalities, respectively. By the definition of $\mathcal E_t^{\factoridx{\mathrm{reg}}}$,
\[
  \rP((\cE_t^{\factoridx{\mathrm{reg}}})^c)\leq C_{\factoridx{\rU}}e^{-t}.
\]
On $\cE_t^{\factoridx{\mathrm{reg}}}$, Proposition~\ref{prop:source-prediction-oracle} and the conditional target argument above give
\begin{align*}
  \rP(\cE_{\factoridx{\rS}}^c\mid\mathcal U)\leq C_{\factoridx{\rS}}e^{-t},\qquad
  \rP(\cE_0^c\mid\mathcal S)\leq C_0e^{-t}.
\end{align*}
The constants are uniform over all conditioning realizations in $\cE_t^{\factoridx{\mathrm{reg}}}$. Since $\cE_t^{\factoridx{\mathrm{reg}}}\in\mathcal U$, the tower property gives
\[
  \rP(\cE_t^{\factoridx{\mathrm{reg}}}\cap\cE_{\factoridx{\rS}}^c)
  =\E\!\left[\mathbf1_{\factoridx{\cE_t^{\factoridx{\mathrm{reg}}}}}\rP(\cE_{\factoridx{\rS}}^c\mid\mathcal U)\right]
  \leq C_{\factoridx{\rS}}e^{-t}.
\]
For the target failure event, use $\mathcal U\subseteq\mathcal S$ to obtain
\begin{align*}
  \rP(\cE_t^{\factoridx{\mathrm{reg}}}\cap\cE_{\factoridx{\rS}}\cap\cE_0^c)
  &\leq\rP(\cE_t^{\factoridx{\mathrm{reg}}}\cap\cE_0^c)\\
  &=\E\!\left[\mathbf1_{\factoridx{\cE_t^{\factoridx{\mathrm{reg}}}}}\rP(\cE_0^c\mid\mathcal S)\right]
  \leq C_0e^{-t}.
\end{align*}
Combining these bounds gives
\[
  \rP\!\left((\cE_t^{\factoridx{\mathrm{reg}}}\cap\cE_{\factoridx{\rS}}\cap\cE_0)^c\right)
  \leq(C_{\factoridx{\rU}}+C_{\factoridx{\rS}}+C_0)e^{-t},
\]
which proves the stated joint probability.
\end{proof}

\subsection{Composition models and network choices}
\label{sec:supp-rate-preparation}

\cblue{In this subsection, we detail} the composition class and network choices used in Theorem~\ref{thm:downstream-rates}. We use the H{\"o}lder smoothness convention in Definition~\ref{def:holder smoothness}.

\begin{definition}[Hierarchical composition model]
\label{def:downstream-holder}
Let $a,\ell\in\mathbb N_+$, $C>0$, and let $\mathcal P\subset[1,\infty)\times\mathbb N_+$ be a nonempty finite set of smoothness--input dimension pairs. On a fixed input box $\mathcal X\subset\bR^a$, define $\mathcal H_{\factoridx{\mathrm{comp}}}(a,\ell,\mathcal P,C)$ recursively as follows.
\begin{enumerate}
\item For $\ell=1$, a scalar function $F$ belongs to $\mathcal H_{\factoridx{\mathrm{comp}}}(a,1,\mathcal P,C)$ if and only if there exist $(\beta,q)\in\mathcal P$, a coordinate-selection map $\pi:[q]\to[a]$, and a $(\beta,C)$-smooth function $\phi\in\mathcal F_{q,\beta,C}$ such that
\[
 F(x)=\phi(x_{\pi(1)},\ldots,x_{\pi(q)}),\qquad x\in\mathcal X.
\]
\item For $\ell>1$, a scalar function $F$ belongs to $\mathcal H_{\factoridx{\mathrm{comp}}}(a,\ell,\mathcal P,C)$ if and only if there exist $(\beta,q)\in\mathcal P$, a $(\beta,C)$-smooth function $\phi\in\mathcal F_{q,\beta,C}$, and functions $F_1,\ldots,F_q\in\mathcal H_{\factoridx{\mathrm{comp}}}(a,\ell-1,\mathcal P,C)$ such that
\[
 F(x)=\phi(F_1(x),\ldots,F_q(x)),\qquad x\in\mathcal X.
\]
\end{enumerate}
\end{definition}

Under Condition~\ref{ass:downstream-composition}, the following bounds hold with $\gamma_g=\gamma(\mathcal P_g)$ and $\gamma_h=\gamma(\mathcal P_h)$.

\begin{lemma}[Approximation and covering bounds]
\label{lem:downstream-approximation}
Choose the fixed output clipping levels so that $M_g\geq\sup_{\bff\in\mathcal X_g}\|g(\bff)\|_\infty$ and, with $\mathcal X_h$ chosen for this $M_g$ as in Condition~\ref{ass:downstream-regularity}, $M_h\geq\sup_{(\bff,v)\in\mathcal X_h}|h(\bff,v)|$. Under Condition~\ref{ass:downstream-composition}, there are sufficiently large fixed network depths and constants $c_g,c_h$ such that choosing polynomial weight caps $W_g\asymp N_g^{c_g}$ and $W_h\asymp N_h^{c_h}$ gives, uniformly on $\mathcal E_t^{\factoridx{\mathrm{reg}}}$ and for $\|A\|_{\mathrm{op}}\leq B_\beta/\sqrt\nu$,
\begin{align}
 \mathcal A_g(T)&\leq CN_g^{-4\gamma_g},&
 \mathcal A_h(T,A)&\leq CN_h^{-4\gamma_h},\notag\\
 H_{\factoridx{\mathrm S}}(\epsilon)&\leq C(N_g^2+Kd)\log(CN_g/\epsilon),&
 H_h(\epsilon)&\leq CN_h^2\log(CN_h/\epsilon),\quad 0<\epsilon\leq1.
 \label{eq:downstream-approximation-entropy}
\end{align}
\end{lemma}

\paragraph*{Width choices for the explicit rates}
Use the depths, clipping levels, and polynomial weight caps of Lemma~\ref{lem:downstream-approximation}. For Theorem~\ref{thm:downstream-rates}, choose
\begin{equation}
N_g\asymp\left(\frac{n_{\factoridx{\mathrm S}}}{\log(e n_{\factoridx{\mathrm S}})}\right)^{1/(4\gamma_g+2)},\qquad
 N_h\asymp\left(\frac{n_0}{\log(e n_0)}\right)^{1/(4\gamma_h+2)}.
 \label{eq:downstream-network-widths}
\end{equation}
These widths balance approximation and statistical estimation in the source and target bounds.

\begin{proof}
\emph{Step 1: approximation of one component function.}
Choose one decomposition of each $g_j$ and $h$ satisfying Condition~\ref{ass:downstream-composition}. Write $D^\alpha\phi$ for a partial derivative of a component function $\phi$. Definition~1 of \citet{fan2024factor} writes $\beta=s+\alpha_0$, where $s\in\mathbb N_0$ and $\alpha_0\in(0,1]$. For noninteger $\beta$, this agrees with Definition~\ref{def:holder smoothness}. For integer $\beta=m$, it requires derivatives of order $m-1$ to be Lipschitz. Our derivative bound implies this requirement: for $\|\eta\|_1=m-1$, the mean value theorem applied along coordinate directions gives
\[
 |D^\eta\phi(x)-D^\eta\phi(z)|
 \leq C_{\factoridx{\mathrm H}}\sum_{i=1}^q|x_i-z_i|
 \leq C_{\factoridx{\mathrm H}}\sqrt q\,\|x-z\|_2,
 \qquad x,z\in\mathcal B_\phi.
\]
In particular, since $\beta\geq1$, every component function is $C_{\factoridx{\mathrm H}}\sqrt q$-Lipschitz. The bounds in \eqref{eq:composition-uniform-regularity} also control its value and all Taylor coefficients used in the approximation.

We use the first part of Theorem~4 of \citet{fan2024factor}, which approximates a scalar $q$-variate $(\beta,C)$-smooth function on $[0,1]^q$. After an affine rescaling of the fixed box $\mathcal B_\phi$, it supplies, for each integer $N\geq2$, a scalar ReLU network $\phi_N$ such that
\[
 \|\phi_N-\phi\|_{\factoridx{\infty,\mathcal B_\phi}}
 \leq C_1N^{-2\beta/q},\qquad
 \operatorname{depth}(\phi_N)\leq L_*,
 \qquad \operatorname{width}(\phi_N)\leq C_2N,
\]
with every weight and bias bounded by $C_3N^{c_{\factoridx{\mathrm{wt}}}}$ for a fixed exponent $c_{\factoridx{\mathrm{wt}}}>0$. These constants do not depend on $N$. The affine rescaling constants of the fixed boxes are included in the domain constants allowed in the lemma. Their construction in Section~I.3 of the supplementary material uses bounds on the Taylor coefficients. Our Condition~\ref{ass:downstream-composition} supplies common bounds on these coefficients and on smoothness. With these regularity and domain constants fixed, the constants above can be chosen uniformly over the component functions under consideration.

\emph{Step 2: approximation of a hierarchical composition.}
\cblue{Following the composition argument in the proof of Proposition 3.4 of \citet{fan2024noise}, applied to the component approximants from Step 1 with intermediate inputs clipped to their prescribed boxes, we obtain a ReLU network \(F_N\) satisfying
\[
\|F_N-F\|_\infty\leq CN^{-2\gamma},
\qquad
\gamma=\min_{(\beta,q)\in\mathcal P}\frac{\beta}{q}.
\]
Since the composition depth and arity are fixed, the resulting network has fixed depth, width \(O(N)\), and polynomially bounded weights. The constants are uniform under the assumed common regularity and domain bounds.}

\emph{Step 3: the source and target approximation errors.}
Apply Step~2 to each $g_j$ with budget $N_g$ and place the resulting scalar networks in parallel. Since $d$ is fixed, the vector network $g_N=(g_{1,N},\ldots,g_{d,N})$ has the same architecture orders and satisfies, on the factor-coordinate box $\mathcal X_g$,
\[
 \sup_{f\in\mathcal X_g}\|g_N(f)-g(f)\|_2^2
 \leq\sum_{j=1}^d
       \|g_{j,N}-g_j\|_{\factoridx{\infty,\mathcal X_g}}^2
 \leq CN_g^{-4\gamma_g}.
\]
Recall that $T^{-1}\mathcal Z\subseteq\mathcal X_g$. Define
\[
 G_N(\bz)=\operatorname{clip}_{M_g}\{g_N(T^{-1}\bz)\}.
\]
If the first affine map of $g_N$ is $W_1f+b_1$, this precomposition replaces $W_1$ by $W_1T^{-1}$. On $\mathcal E_t^{\factoridx{\mathrm{reg}}}$, the fixed dimension and uniformly bounded $\|T^{-1}\|_{\mathrm{op}}$ imply $\|W_1T^{-1}\|_{\max}\leq C\|W_1\|_{\max}$. Thus $G_N\in\mathcal G$ for sufficiently large fixed depth and polynomial cap. Since $g_T(\bz)$ lies within the output clipping range,
\[
 \mathcal A_g(T)
 \leq\sup_{\bz\in\mathcal Z}\|G_N(\bz)-g_T(\bz)\|_2^2
 \leq CN_g^{-4\gamma_g}.
\]
For the target, Step~2 supplies a scalar network $h_N$ with
$\|h_N-h\|_{\factoridx{\infty,\mathcal X_h}}\leq CN_h^{-2\gamma_h}$ on the enlarged target box $\mathcal X_h$. For every $(\bz,v)\in\mathcal Z\times[-M_g,M_g]^d$, Condition~\ref{ass:downstream-regularity} gives $(T^{-1}\bz,Av)\in\mathcal X_h$ and the chosen $M_h$ bounds $|h(T^{-1}\bz,Av)|$. Define
\[
 H_N(\bz,v)=\operatorname{clip}_{M_h}\{h_N(T^{-1}\bz,Av)\}.
\]
Absorb $\operatorname{diag}(T^{-1},A)$ into its first affine map. The same argument, using $\|A\|_{\mathrm{op}}\leq B_\beta/\sqrt\nu$, shows that $H_N\in\mathcal H$ and
\[
 \mathcal A_h(T,A)
 \leq\sup_{(\bz,v)\in\mathcal Z\times[-M_g,M_g]^d}
       |H_N(\bz,v)-h_{T,A}(\bz,v)|^2
 \leq CN_h^{-4\gamma_h}.
\]
The constants and architecture bounds are uniform over the stated $T$ and $A$.

\emph{Step 4: a covering bound for a bounded network class.}
Consider a network $F_\theta$ with input dimension $a$, output dimension $b$, $L$ hidden layers of width $N$, parameter cap $W\geq1$, and inputs in $[-R,R]^a$. Its number of weights and biases is
\[
 P=N(a+1)+(L-1)N(N+1)+b(N+1)\leq CN^2
\]
when $a,b,L$ are fixed. Put $Q=\max\{a,b,N\}+1$ and $B=Q(W+1)$. The hidden activations at layer $s$ have coordinate magnitudes bounded by $(R+1)B^s$, by induction over layers. For two parameter vectors with $\|\theta-\theta'\|_\infty\leq\delta$, let $d_s$ be the supremum of the coordinatewise activation difference at layer $s$. The triangle inequality and the nonexpansiveness of ReLU give
\[
 d_0=0,\qquad
 d_s\leq B d_{s-1}+Q\delta(R+1)B^{s-1},
 \quad s=1,\ldots,L+1,
\]
where the last layer is affine. Induction and $Q\leq B$ imply
\[
 \sup_x\|F_\theta(x)-F_{\theta'}(x)\|_\infty
 \leq D_N\delta,\qquad
 D_N=(R+1)(L+1)B^{L+1}.
\]
Output clipping preserves this bound.

Partition each coordinate of $[-W,W]^P$ into intervals of length at most $\delta=\epsilon/D_N$, and select one admissible parameter vector from each nonempty cell. The resulting functions form a proper $\epsilon$-net: two parameter vectors in the same cell are at distance at most $\delta$, and every center belongs to the network class. Thus
\[
 \log\mathcal N(\epsilon)
 \leq P\log\left(1+\frac{2WD_N}{\epsilon}\right)
 \leq CN^2\log(CN/\epsilon),\qquad 0<\epsilon\leq1,
\]
where the final inequality uses fixed depth and $W\asymp N^c$ for a fixed exponent $c$. Applying this result with $a=r+d$, $b=1$ and $N=N_h$ gives the stated bound for $H_h(\epsilon)$.

\emph{Step 5: adding the source heads.}
Let $D_g$ be the constant $D_N$ in Step~4 for the source network, whose output dimension is $d$. Discretize jointly its $P_g$ parameters and the $Kd$ coordinates of $(b_1,\ldots,b_K)$, and select admissible representatives from the nonempty cells. If the coordinate differences in one cell are at most $\delta$, then, uniformly in $k$ and $\bz$,
\begin{align*}
 |b_k^\top G_\theta(\bz)-(b_k')^\top G_{\theta'}(\bz)|
 &\leq \|b_k\|_2\|G_\theta(\bz)-G_{\theta'}(\bz)\|_2
       +\|b_k-b_k'\|_1\|G_{\theta'}(\bz)\|_\infty\\
 &\leq (B_\beta\sqrt d\,D_g+dM_g)\delta.
\end{align*}
Let $D_{\factoridx{\mathrm S}}=B_\beta\sqrt d\,D_g+dM_g$ and
$W_{\factoridx{\mathrm S}}=\max\{W_g,B_\beta,1\}$. Choosing $\delta=\epsilon/(1+D_{\factoridx{\mathrm S}})$ yields
\[
 H_{\factoridx{\mathrm S}}(\epsilon)
 \leq(P_g+Kd)\log\left(1+
       \frac{2W_{\factoridx{\mathrm S}}(1+D_{\factoridx{\mathrm S}})}{\epsilon}\right)
 \leq C(N_g^2+Kd)\log(CN_g/\epsilon).
\]
Representatives remain within the Euclidean head constraints because they are selected from admissible joint parameter vectors. Finally, evaluating a target network at $(\hbz,\hat g(\hbz))$ with the source network frozen restricts its input set and cannot increase its covering number. This completes all four bounds in \eqref{eq:downstream-approximation-entropy}.
\end{proof}

\subsection{Proof of Theorem~\ref{thm:downstream-rates}}

\begin{proof}
Fix $t\geq1$. We first evaluate the approximation and complexity terms for the chosen widths, and then substitute them into Theorem~\ref{thm:downstream-transfer}.

\emph{Step 1: the source learning terms.}
By \eqref{eq:downstream-complexities} and Lemma~\ref{lem:downstream-approximation}, evaluated at $\epsilon=n_{\factoridx{\mathrm S}}^{-1}$,
\[
 \mathfrak C_{\factoridx{\mathrm S}}(t)
 \leq C\frac{(N_g^2+Kd)\log(CN_g n_{\factoridx{\mathrm S}})+t+1}{n_{\factoridx{\mathrm S}}}.
\]
The prescribed width satisfies $N_g\leq Cn_{\factoridx{\mathrm S}}^{1/(4\gamma_g+2)}$ for sufficiently large $n_{\factoridx{\mathrm S}}$. Hence
\[
\log(CN_g n_{\factoridx{\mathrm S}})\leq C\log(e n_{\factoridx{\mathrm S}}).
\]
Since $t\geq1$, we can also absorb $1$ into $t$, obtaining
\[
 \mathfrak C_{\factoridx{\mathrm S}}(t)
 \leq C\left\{
       \frac{N_g^2\log(e n_{\factoridx{\mathrm S}})}{n_{\factoridx{\mathrm S}}}
       +\frac{Kd\log(e n_{\factoridx{\mathrm S}})+t}{n_{\factoridx{\mathrm S}}}
       \right\}.
\]
Together with $\mathcal A_g(T)\leq CN_g^{-4\gamma_g}$, the source approximation and network estimation terms are therefore bounded by
\[
 C\left\{N_g^{-4\gamma_g}
       +\frac{N_g^2\log(e n_{\factoridx{\mathrm S}})}{n_{\factoridx{\mathrm S}}}\right\}.
\]
Balancing the two terms gives $N_g^{4\gamma_g+2}\asymp n_{\factoridx{\mathrm S}}/\log(e n_{\factoridx{\mathrm S}})$, which is the stated width choice. More explicitly,
\begin{align*}
 N_g^{-4\gamma_g}
 &\asymp
 \left(\frac{\log(e n_{\factoridx{\mathrm S}})}{n_{\factoridx{\mathrm S}}}\right)^{4\gamma_g/(4\gamma_g+2)}
 =\rho_g,\\
 \frac{N_g^2\log(e n_{\factoridx{\mathrm S}})}{n_{\factoridx{\mathrm S}}}
 &\asymp
 \left(\frac{\log(e n_{\factoridx{\mathrm S}})}{n_{\factoridx{\mathrm S}}}\right)^{1-2/(4\gamma_g+2)}
 =\rho_g.
\end{align*}
The $Kd$ head parameters contribute the separate term $Kd\log(e n_{\factoridx{\mathrm S}})/n_{\factoridx{\mathrm S}}$. It follows from \eqref{eq:source-approximation-error} that, uniformly on the alignment event,
\begin{align*}
 E_{\factoridx{\mathrm S}}(t)
 &=\mathcal A_g(T)+\mathfrak C_{\factoridx{\mathrm S}}(t)
       +L_g^2\bar a_{\factoridx{\mathrm S}}(t)+\varepsilon_{\factoridx{\mathrm{opt},\mathrm S}}\\
 &\leq C\left\{
       \rho_g+\frac{Kd\log(e n_{\factoridx{\mathrm S}})+t}{n_{\factoridx{\mathrm S}}}
       +L_g^2\bar a_{\factoridx{\mathrm S}}(t)+\varepsilon_{\factoridx{\mathrm{opt},\mathrm S}}
       \right\}
 =C Q_{\factoridx{\mathrm S}}(t).
\end{align*}

\emph{Step 2: the target learning terms.}
Applying the target covering bound at $\epsilon=n_0^{-1}$ gives
\[
 \mathfrak C_h(t)
 \leq C\frac{N_h^2\log(CN_h n_0)+t+1}{n_0}
 \leq C\left\{\frac{N_h^2\log(e n_0)}{n_0}+\frac{t}{n_0}\right\},
\]
where we used $N_h\leq Cn_0^{1/(4\gamma_h+2)}$ and $t\geq1$. For the stated choice of $N_h$,
\[
\begin{aligned}
 N_h^{-4\gamma_h}
 &\asymp\left(\frac{\log(e n_0)}{n_0}\right)^{4\gamma_h/(4\gamma_h+2)}
 =\rho_h,\\
 \frac{N_h^2\log(e n_0)}{n_0}
 &\asymp\left(\frac{\log(e n_0)}{n_0}\right)^{1-2/(4\gamma_h+2)}
 =\rho_h.
\end{aligned}
\]
Lemma~\ref{lem:downstream-approximation} is uniform over $\|A\|_{\mathrm{op}}\leq B_\beta/\sqrt\nu$, so it applies to $A=A_\beta$ by Proposition~\ref{prop:representation-decoder}. Consequently,
\[
 \mathcal A_h(T,A_\beta)+\mathfrak C_h(t)
       +\varepsilon_{\factoridx{\mathrm{opt},0}}
 \leq C\{\rho_h+t/n_0+\varepsilon_{\factoridx{\mathrm{opt},0}}\}.
\]

\emph{Step 3: substitution into the transfer bound.}
On the joint success event of Theorem~\ref{thm:downstream-transfer}, drop the nonnegative empirical risk from the left-hand side of \eqref{eq:downstream-full-risk}. This yields
\begin{align*}
 \mathcal R_0(\hat m_0)\leq C\Big\{&
       \mathcal A_h(T,A_\beta)+\mathfrak C_h(t)
       +\varepsilon_{\factoridx{\mathrm{opt},0}}+L_{h,f}^2a_0(t)\\
 &+\frac{L_{h,g}^2}{\nu}
       \big[\kappa E_{\factoridx{\mathrm S}}(t)
       +B_\beta^2L_{\hat g}^2
           \{\kappa\bar a_{\factoridx{\mathrm S}}(t)+a_0(t)\}\big]\Big\}.
\end{align*}
Insert the bounds from Steps~1--2 and use $L_{\hat g}\leq\mathfrak L_g$ from \eqref{eq:downstream-network-stability}. Since all terms are nonnegative, enlarging $C$ gives
\begin{align*}
 \mathcal R_0(\hat m_0)\leq C\Big\{&
       \rho_h+t/n_0+\varepsilon_{\factoridx{\mathrm{opt},0}}
       +L_{h,f}^2a_0(t)\\
 &+\frac{L_{h,g}^2}{\nu}
       \big[\kappa Q_{\factoridx{\mathrm S}}(t)
       +B_\beta^2\mathfrak L_g^2
           \{\kappa\bar a_{\factoridx{\mathrm S}}(t)+a_0(t)\}\big]\Big\},
\end{align*}
which is \eqref{eq:downstream-explicit-rate}. These are deterministic inequalities on the existing success event, so no additional union bound is needed. The probability remains at least $1-Ce^{-t}$.

\emph{Step 4: consistency.}
Under the stated uniform bounds on the regularity, coverage, and inverse-diversity constants, expand $Q_{\factoridx{\mathrm S}}(t)$ in \eqref{eq:downstream-explicit-rate} and collect terms. On the same event,
\begin{align*}
 \mathcal R_0(\hat m_0)\leq C\Big\{&
       \rho_g+\rho_h
       +\frac{Kd\log(e n_{\factoridx{\mathrm S}})+t}{n_{\factoridx{\mathrm S}}}
       +\frac{t}{n_0}
       +\varepsilon_{\factoridx{\mathrm{opt},\mathrm S}}
       +\varepsilon_{\factoridx{\mathrm{opt},0}}\\
 &+(1+\mathfrak L_g^2)
       \{\bar a_{\factoridx{\mathrm S}}(t)+a_0(t)\}\Big\}.
\end{align*}
Indeed, the terms involving $L_g^2\bar a_{\factoridx{\mathrm S}}(t)$ and $L_{h,f}^2a_0(t)$ are bounded by a constant times $\bar a_{\factoridx{\mathrm S}}(t)+a_0(t)$, and the remaining alignment terms are bounded by a constant times $\mathfrak L_g^2\{\bar a_{\factoridx{\mathrm S}}(t)+a_0(t)\}$.

Denote the displayed upper bound by $B_{\factoridx{\mathrm{risk}}}(t)$. Because $\gamma_g,\gamma_h>0$, we have $\rho_g,\rho_h\to0$ as $n_{\factoridx{\mathrm S}},n_0\to\infty$. The head-complexity term vanishes by $Kd\log(e n_{\factoridx{\mathrm S}})/n_{\factoridx{\mathrm S}}\to0$, the confidence terms vanish by $t/n_{\factoridx{\mathrm S}}+t/n_0\to0$, the optimization terms vanish by assumption, and the last term vanishes by \eqref{eq:downstream-alignment-growth}. For any fixed $\epsilon>0$,
\[
 \rP\{\mathcal R_0(\hat m_0)>\epsilon\}
 \leq Ce^{-t}+\rP\{B_{\factoridx{\mathrm{risk}}}(t)>\epsilon\}
 \longrightarrow0,
\]
with $t\to\infty$. This proves $\mathcal R_0(\hat m_0)\to0$ in probability.
\end{proof}

\subsection{Proof of Theorem~\ref{thm:transfer-minimax}}
\label{sec:supp-transfer-minimax}

\begin{proof}
\emph{Shared-signal subclass and sampling model.} Following the distribution-family formulation of \citet{chai2026fine}, write $\boldsymbol p=(p_0,\ldots,p_K)$. Prescribe row-sparsity bounds $\bar{\boldsymbol s}=(\bar s_0,\ldots,\bar s_K)$ with $\bar s_1=0$ and nonnegative dependence bounds $\bar{\boldsymbol\tau}=(\bar\tau_0,\ldots,\bar\tau_K)$. The family of covariate laws is
\begin{equation}
\begin{aligned}
 &\mathcal P_{\factoridx{\mathrm{sh}}}(\boldsymbol p,r,q,\bar{\boldsymbol s},\bar{\boldsymbol\tau})\\
 &\quad=\Big\{\boldsymbol\mu=(\mu^{\factoridx{0}},\ldots,\mu^{\factoridx{K}}):\quad
       \mu^{\factoridx{k}}=\mathcal L(\bff^{\factoridx{k}},\bu^{\factoridx{k}},\bx^{\factoridx{k}}),\quad k=0,\ldots,K,\\
 &\qquad \bff^{\factoridx{k}}\sim\operatorname{Unif}([-1,1]^r),\quad
       \E_{\mu^{\factoridx{k}}}\bu^{\factoridx{k}}=0,\quad
       \operatorname{supp}_{\mu^{\factoridx{k}}}(\bu^{\factoridx{k}})\subseteq[-C_*,C_*]^{p_k},\\
 &\qquad \bx^{\factoridx{k}}=B^{\factoridx{k}}\bff^{\factoridx{k}}+\bu^{\factoridx{k}},\quad
       \|B^{\factoridx{k}}\|_{\max}\leq C_*,\quad
       c_*p_k\mathbf I_r\preceq B^{\factoridx{k}\top}B^{\factoridx{k}}\preceq C_*p_k\mathbf I_r,\\
 &\qquad \text{the weak-dependence bounds in Condition~\ref{ass:factor-regularity}(iv) hold},\\
 &\qquad B^{\factoridx{k}}_{1:q,\cdot}=\BS+\Delta^{\factoridx{k}},\quad
       \Delta^{\factoridx{1}}=0,\quad s_k=|\mathcal S_k|\leq\bar s_k,\\
 &\qquad \text{Conditions~\ref{ass:factor-regularity}\ref*{item:anchor-conditioning} and~\ref{ass:anchor-geometry} hold},\quad
       \tau_{\factoridx{k,\mathcal I}}\leq\bar\tau_k\ \text{for every }k\Big\}.
\end{aligned}
\label{eq:transfer-covariate-family}
\end{equation}
Here $\mathcal S_k$ is the row support of $\Delta^{\factoridx{k}}$. The family is nonempty. The bounds $c_*,C_*$ in this definition and Condition~\ref{ass:factor-regularity}, as well as all other regularity constants, are fixed uniformly over the entire family. We abbreviate it by $\mathcal P_{\factoridx{\mathrm{sh}}}$. The loading matrices and covariate laws are fixed independently of the regression parameters.

For $\boldsymbol\mu\in\mathcal P_{\factoridx{\mathrm{sh}}}$, take $d=1$, $\beta_k=1$ for $k=1,\ldots,K$, and $h(f,v)=\theta v$ with $\theta\in[1/2,2]$. The source samples have equal labeled sizes totaling $n_{\factoridx{\mathrm S}}$. The shared function $g$ ranges over a fixed bounded $r$-variate H\"older ball centered at zero on $\mathcal X_g$, with positive radius, finite smoothness $\beta\geq1$, a common smoothness constant, and the common derivative bound \eqref{eq:composition-uniform-regularity} for $\phi=g$ and $q=r$. The response noises are i.i.d.\ $\mathcal N(0,\sigma^2)$ with fixed $\sigma^2>0$, independent of all factors and idiosyncratic variables. The datasets are independent and follow the sample splitting in Condition~\ref{ass:downstream-regularity}. Within dataset $k$, the latent tuples underlying the labeled and covariate-only samples are independent draws from $\mu^{\factoridx{k}}$. The outer expectation in the theorem averages over all fitting samples.

\emph{(i). Uniform expected-risk upper bound.}
Here $\nu=\kappa=1$, and the decoder is the scalar $A_\beta=K^{-1}\sum_k\hat\beta_k$, with $|A_\beta|\leq B_\beta$. Each source function has a one-level decomposition with pair $(\beta,r)$ satisfying Condition~\ref{ass:downstream-composition} with the same constants throughout the ball. The linear target maps also satisfy that condition uniformly for $\theta\in[1/2,2]$. The target comparator $h_{T,A_\beta}(\bz,v)=\theta A_\beta v$ belongs to $\mathcal H_{\factoridx{\mathrm{lin}}}$, so its approximation error $\cA_h$ is zero. A grid for the single coefficient gives $H_h(\epsilon)\leq C\log(C/\epsilon)$. Moreover, for every $\boldsymbol\mu\in\mathcal P_{\factoridx{\mathrm{sh}}}$,
\[
 \psi_k(t)=\delta_k(t_K)+\tau_{\factoridx{k,\mathcal I}}
                 +\frac{s_k}{q}\lambda_k
 \leq\delta_k(t_K)+\bar\tau_k+\frac{\bar s_k}{q}\lambda_k.
\]
Thus $D_{\factoridx{\mathrm{rem}}}(t)$ bounds
$(1+\mathfrak L_g^2)\max_k a_k(t)+\varepsilon_{\factoridx{\mathrm{opt},\mathrm S}}+\varepsilon_{\factoridx{\mathrm{opt},0}}$ uniformly over the family. Combining Theorem~\(\ref{thm:downstream-transfer}\) with the source-rate calculation in the proof of Theorem~\(\ref{thm:downstream-rates}\), and using \(\mathcal A_h(T,A_\beta)=0\) and \(\mathfrak C_h(t)\leq C\{\log(e n_0)+t\}/n_0\) for \(\mathcal H_{\factoridx{\mathrm{lin}}}\), give
\begin{align*}
 \mathcal R_0(\hat m_0)\leq C\Big\{&
 \left(\frac{\log(e n_{\factoridx{\mathrm S}})}{n_{\factoridx{\mathrm S}}}\right)^\alpha
 +\frac{\log(e n_{\factoridx{\mathrm S}})+t}{n_{\factoridx{\mathrm S}}}
 +\frac{\log(e n_0)+t}{n_0}
 +D_{\factoridx{\mathrm{rem}}}(t)\Big\}
 =:B(t)
\end{align*}
outside an event of probability $Ce^{-t}$, with constants common to all $\boldsymbol\mu,g,\theta$.

For each parameter triple, let $\mathcal E_{\boldsymbol\mu,g,\theta}(t)$ be its success event. Output clipping and the bounded true signal give $0\leq\mathcal R_0(\hat m_0)\leq4M_h^2$ on every fitting sample. Splitting the expectation over this event and its complement gives
\begin{align*}
 &\sup_{\boldsymbol\mu,g,\theta}
       \E_{\boldsymbol\mu,g,\theta}\mathcal R_0(\hat m_0)\\
 &\quad\leq B(t)+4M_h^2\sup_{\boldsymbol\mu,g,\theta}
       \rP_{\boldsymbol\mu,g,\theta}
           \{\mathcal E_{\boldsymbol\mu,g,\theta}(t)^c\}
 \leq B(t)+Ce^{-t},
\end{align*}
where we use a uniform failure bound for each parameter triple. Since $n_{\factoridx{\mathrm S}}\geq n_0$ and $t=c\log(e n_0)$,
\[
 \frac{\log(e n_{\factoridx{\mathrm S}})+t}{n_{\factoridx{\mathrm S}}}
 \leq C\frac{\log(e n_{\factoridx{\mathrm S}})}{n_{\factoridx{\mathrm S}}}
 \leq C\left(\frac{\log(e n_{\factoridx{\mathrm S}})}{n_{\factoridx{\mathrm S}}}\right)^\alpha,
 \qquad e^{-t}\leq n_0^{-1}.
\]
Also $(\log(e n_0)+t)/n_0\leq C\log(e n_0)/n_0$. These inequalities prove \eqref{eq:transfer-minimax-upper}.

\emph{(ii). Transfer minimax lower bound.}
Fix an admissible covariate-law tuple $\boldsymbol\mu_\star\in\mathcal P_{\factoridx{\mathrm{sh}}}$. Write $\rP_f=\operatorname{Unif}([-1,1]^r)$ for the common factor law. Give the estimator all $n_{\factoridx{\mathrm S}}+n_0$ labeled observations, their true training factors, the loading matrices, and the fixed covariate laws. The additional information can only reduce the minimax risk. Conditional on the factors, the covariate laws are independent of $g$ and $\theta$. Following the two-submodel argument in the proof of Theorem~4 of \citet{chai2026fine}, we vary $g$ and $\theta$ separately.

To relate the oracle regression risk to the observed-covariate risk, let $\mathcal D$ denote all data available to a candidate predictor $\check m_{\factoridx{\mathcal D}}$. Under the disclosed fixed law, define
\[
 \check q_{\factoridx{\mathcal D}}(f)
 =\E_{\mu_\star^{\factoridx{0}}}
       [\check m_{\factoridx{\mathcal D}}(B^{\factoridx{0}}f+\bu_{\factoridx{\mathrm{new}}}^{\factoridx{0}})\mid\bff_{\factoridx{\mathrm{new}}}^{\factoridx{0}}=f,\mathcal D].
\]
The conditional law of the fresh $\bu_{\factoridx{\mathrm{new}}}^{\factoridx{0}}$ given $\bff_{\factoridx{\mathrm{new}}}^{\factoridx{0}}$ is fixed independently of $g,\theta$. Jensen's inequality yields
\[
 \|\check q_{\factoridx{\mathcal D}}-\theta g\|_{L_2(\rP_f)}^2
 \leq\mathcal R_0(\check m_{\factoridx{\mathcal D}}).
\]
After taking expectations, this inequality carries any lower bound for the oracle regression risk over either submodel to the original prediction problem.

First, fix $\theta=1$. All $n_{\factoridx{\mathrm S}}+n_0$ responses then have conditional mean $g(\bff)$ and variance $\sigma^2$, and the factors are independent with law $\rP_f$. We apply the H\"older lower-bound construction used in the proof of Theorem~5 of \citet{fan2024factor}.

Choose $J\asymp\ell^{-r}$ disjoint cubes of side length $\ell$ in $[-1,1]^r$ and a fixed nonzero smooth bump $\phi$ supported strictly inside a unit cube. For $\omega\in\{0,1\}^J$, set
\[
 g_\omega(f)=b_0+c_2\ell^\beta
       \sum_{j=1}^J\omega_j\phi((f-v_j)/\ell),
\]
where $v_j$ are the cube origins. Fixed sufficiently small $b_0,c_2>0$ place every function in the given H\"older ball. Indeed, a derivative of order $j\leq\lfloor\beta\rfloor$ of a scaled bump has magnitude at most $Cc_2\ell^{\beta-j}$, and its order-$\lfloor\beta\rfloor$ H\"older seminorm is bounded independently of $\ell$. The disjoint supports give common bounds for their sum. The bumps extend smoothly by zero outside their supporting cubes, so the same bounds hold on $\mathcal X_g$. If two indices differ in one bit, their squared $L_2(P_f)$ distance is of order $\ell^{2\beta+r}$, and the KL divergence of the joint oracle training-data laws is
\[
 \frac{n_{\factoridx{\mathrm S}}+n_0}{2\sigma^2}
       \|g_\omega-g_{\omega'}\|_{L_2(P_f)}^2.
\]
Choose $\ell\asymp(n_{\factoridx{\mathrm S}}+n_0)^{-1/(2\beta+r)}$ with a small constant so that this divergence is at most $1/8$. Pinsker's inequality then bounds the total variation by $1/4$.

Let $C_j$ be the cube with origin $v_j$ and write $\|v\|_j^2=\int_{C_j}|v(f)|^2\,d \rP_f(f)$. On $C_j$, the other bumps vanish, so $g_\omega$ coincides with one of the two functions $g_{j,a}(f)=b_0+a c_2\ell^\beta\phi((f-v_j)/\ell)$, according as $\omega_j=a\in\{0,1\}$. Their squared separation is the same for every $j$. Indeed, the change of variables $u=(f-v_j)/\ell$ gives
\[
 \Delta_\ell^2:=\|g_{j,1}-g_{j,0}\|_j^2
 =2^{-r}c_2^2\ell^{2\beta+r}\int_{[0,1]^r}\phi(u)^2\,du
 \asymp\ell^{2\beta+r}.
\]
Given any oracle regression estimator $\check q$, let $\hat\omega_j$ minimize $\|\check q-g_{j,a}\|_j$ over $a\in\{0,1\}$, choosing zero in case of a tie. If $\hat\omega_j\ne\omega_j$, the triangle inequality and the minimizing property give
$$
 \Delta_\ell
 \leq \|g_{j,1-\omega_j}-\check q\|_j+\|\check q-g_{j,\omega_j}\|_j
 \leq 2\|\check q-g_{j,\omega_j}\|_j .
$$
Thus a wrong decision on $C_j$ costs at least $\Delta_\ell^2/4$ in squared error. Since the cubes are disjoint, summing these local errors gives
\[
 \|\check q-g_\omega\|_{L_2(P_f)}^2
 \geq \frac{\Delta_\ell^2}{4}\sum_{j=1}^J
       \mathbf 1\{\hat\omega_j\ne\omega_j\}.
\]

Write $\rP_\omega$ for the oracle training-data law under $g_\omega$. Fix $j$ and the other $J-1$ bits, and let $\omega^{(0)}$ and $\omega^{(1)}$ denote the two indices with those fixed bits and $j$-th bit zero and one, respectively. For the event $A_j=\{\hat\omega_j=1\}$, the sum of the error probabilities in this pair satisfies
\[
 \rP_{\omega^{(0)}}(A_j)+P_{\omega^{(1)}}(A_j^c)
 =1-\{\rP_{\omega^{(1)}}(A_j)-\rP_{\omega^{(0)}}(A_j)\}
 \geq 1-\operatorname{TV}(\rP_{\omega^{(0)}},\rP_{\omega^{(1)}})
 \geq \frac34 ,
\]
where the last inequality uses the bound for adjacent indices above. Varying the other $J-1$ bits partitions $\{0,1\}^J$ into $2^{J-1}$ such pairs. Hence, for each $j$,
\[
 2^{-J}\sum_{\omega\in\{0,1\}^J}\rP_\omega(\hat\omega_j\ne\omega_j)
 \geq 2^{-J}2^{J-1}\cdot\frac34=\frac38 .
\]

The maximal expected loss is at least its average over the binary cube. Writing $\E_\omega$ for expectation under $\rP_\omega$ and applying the two preceding bounds yields
\begin{align*}
 \sup_\omega \E_\omega\|\check q-g_\omega\|_{L_2(\rP_f)}^2
 &\geq 2^{-J}\sum_\omega \E_\omega\|\check q-g_\omega\|_{L_2(\rP_f)}^2\\
 &\geq \frac{\Delta_\ell^2}{4}\sum_{j=1}^J
        2^{-J}\sum_\omega \rP_\omega(\hat\omega_j\ne\omega_j)
 \geq \frac{3}{32}J\Delta_\ell^2 .
\end{align*}
Since $J\Delta_\ell^2\asymp\ell^{2\beta}$, the chosen bandwidth and the oracle comparison give $\mathfrak M_{\factoridx{\mathrm{tr}}}(n_{\factoridx{\mathrm S}},n_0)\geq c_{\factoridx{\mathrm g}}(n_{\factoridx{\mathrm S}}+n_0)^{-\alpha}$.

Second, fix and reveal a constant function $g(f)\equiv b$ for a sufficiently small fixed $b>0$ inside the same H\"older ball. Every source response then has mean $b$, independent of $\theta$, whereas each target response has mean $\theta b$. Choose
\[
 \theta_\pm=1\pm\frac{a_*}{\sqrt{n_0}},
\]
where $0<a_*\leq\frac12$ such that $\frac{2a_*^2b^2}{\sigma^2}\leq\frac18$. Both parameters belong to $[1/2,2]$. If $Q_+,Q_-$ are the corresponding complete oracle-data laws, then
\[
 \operatorname{KL}(Q_+,Q_-)
 =\frac{n_0b^2(\theta_+-\theta_-)^2}{2\sigma^2}
 =\frac{2a_*^2b^2}{\sigma^2}\leq\frac18,
\]
and therefore $\operatorname{TV}(Q_+,Q_-)\leq 1/4$ by Pinsker's inequality. The squared distance between their target regression functions is
\[
 d_0^2:=\|\theta_+b-\theta_-b\|_{L_2(P_f)}^2
       =\frac{4a_*^2b^2}{n_0}.
\]
Decode the sign by choosing the nearer target function in $L_2(P_f)$. A wrong decision implies squared prediction error at least $d_0^2/4$, and the sum of the two testing-error probabilities is at least $1-\operatorname{TV}(Q_+,Q_-)$. Thus every oracle predictor has maximum expected risk at least
\[
 \frac{d_0^2}{8}\{1-\operatorname{TV}(Q_+,Q_-)\}
 \geq\frac{3d_0^2}{32}
 \geq c_{\theta}n_0^{-1}.
\]
This proves $\mathfrak M_{\factoridx{\mathrm{tr}}}(n_{\factoridx{\mathrm S}},n_0)\geq c_{\theta}n_0^{-1}$. Combining the two submodels by $\max\{A,B\}\geq(A+B)/2$ gives
\[
 \mathfrak M_{\factoridx{\mathrm{tr}}}(n_{\factoridx{\mathrm S}},n_0)
 \geq\frac{\min\{c_{\factoridx{\mathrm g}},c_{\theta}\}}2
       \left\{(n_{\factoridx{\mathrm S}}+n_0)^{-\alpha}+n_0^{-1}\right\},
\]
which establishes \eqref{eq:transfer-minimax-lower}.

\emph{(iii). Minimax attainment.}
When $n_{\factoridx{\mathrm S}}\geq n_0$, we have
$n_{\factoridx{\mathrm S}}\leq n_{\factoridx{\mathrm S}}+n_0\leq2n_{\factoridx{\mathrm S}}$. Therefore, under \eqref{eq:transfer-minimax-remainder}, the upper bound in \eqref{eq:transfer-minimax-upper} differs from the two terms in \eqref{eq:transfer-minimax-lower} by at most factors $\{\log(e n_{\factoridx{\mathrm S}})\}^{\alpha}$ and $\log(e n_0)$, respectively. Since the proposed estimator is among the competitors in the minimax infimum, these bounds prove the claimed optimality up to logarithmic factors.

\end{proof}

\clearpage

\section{Computation of \cblue{anchor-based alignment}}
\label{sec:supp-anchor-computation}

  This section gives the computational details for Section~\ref{sec:loading-deviation-correction}.

  For each $k\neq1$, including the target $k=0$, estimate \cblue{$M^{\factoridx{k}}_*\in\bR^{\hat s\times\hr}$} and \cblue{$E_{\Delta,*}^{\factoridx{k}}\in\bR^{q\times\hr}$} by minimizing the penalized alignment criterion
  \begin{equation}
    (\widehat M^{\factoridx{k}},\widehat E_\Delta^{\factoridx{k}})
      \in\operatorname*{arg\,min}_{M,E}
      \left\{\frac{1}{2n_{\factoridx{k,\mathrm U}}}
        \|\mbX_{\factoridx{\mathrm U}}^{\factoridx{k,\rI}}-\widehat{\mbF}_{\factoridx{\mathrm U}}^{\factoridx{k}}(\widehat\Gamma_1 M+E)^\top\|_F^2
        +\lambda_k\|E\|_{2,1}\right\},
    \label{eq:two-stage-anchor-objective}
  \end{equation}
  where $\lambda_k>0$ is chosen separately for dataset $k$. The matrix $\widehat{E}_\Delta^{\factoridx{k}}$ represents loading deviations in the local PCA coordinates. The orthogonality of the least-squares residual in \eqref{eq:two-stage-local-regression} and the normalization of $\widehat{\mbF}_{\factoridx{\mathrm U}}^{\factoridx{k}}$ imply that, after dropping a term independent of $(M,E)$, \eqref{eq:two-stage-anchor-objective} is equivalent to \eqref{eq:two-stage-coefficient-objective}.

  The objective in \eqref{eq:two-stage-anchor-objective} is similar to the multivariate mean-shift regression formulation of \citet{she2017robust}, applied here to the estimated anchor loadings. Each row of $E$ represents a dataset-specific deviation in the loading vector of one anchor variable. As in their Theorem 2(i), minimizing over these row deviations yields a Huber loss applied to the Euclidean norm of each residual row.

  Using this equivalence, we solve the convex problem in \eqref{eq:two-stage-coefficient-objective} by first minimizing over $E$ in closed form and then optimizing the resulting differentiable objective in $M$ alone. Let $\bfr_j^{\factoridx{k}}(M)$ be row $j$ of $\hC^{\factoridx{k}}-\widehat\Gamma_1 M$. For fixed $M$, the unique minimizing correction has rows
  \begin{equation}
    E_j^{\factoridx{k}}(M)=
    \begin{cases}
      0,&\|\bfr_j^{\factoridx{k}}(M)\|_2\leq\lambda_k,\\[1mm]
      \left(1-\dfrac{\lambda_k}{\|\bfr_j^{\factoridx{k}}(M)\|_2}\right)\bfr_j^{\factoridx{k}}(M),
        &\|\bfr_j^{\factoridx{k}}(M)\|_2>\lambda_k.
    \end{cases}
    \label{eq:two-stage-row-threshold}
  \end{equation}
  Substituting this expression into \eqref{eq:two-stage-coefficient-objective} yields a Huber loss:
  \begin{equation}
    \begin{aligned}
      \widehat M^{\factoridx{k}}&\in\operatorname*{arg\,min}_M\ell_k(M),
      \qquad \ell_k(M)=\sum_{j=1}^{q}\rho_{\lambda_k}(\|\bfr_j^{\factoridx{k}}(M)\|_2),\\
      \rho_{\lambda_k}(t)&=
      \begin{cases}
        t^2/2,&0\leq t\leq\lambda_k,\\
        \lambda_k t-\lambda_k^2/2,&t>\lambda_k.
      \end{cases}
    \end{aligned}
    \label{eq:two-stage-huber-objective}
  \end{equation}

  \citet{mateos2012robust} derive a similar equivalence between a rowwise $\ell_2$ penalty and a Huber loss on the residual norm in robust PCA. The gradient is $\nabla\ell_k(M)=-\widehat\Gamma_1^\top W^{\factoridx{k}}(M)$, where the $j$th row of $W^{\factoridx{k}}(M)$ is $\bfr_j^{\factoridx{k}}(M)-E_j^{\factoridx{k}}(M)$\cblue{. That} is, the residual \cblue{is} clipped to have Euclidean norm at most $\lambda_k$. In practice, we minimize the objective using L-BFGS-B with this analytic gradient, initialized at $M=\widehat\Gamma_1^\top\hC^{\factoridx{k}}$. We then recover $\widehat E_\Delta^{\factoridx{k}}$ using \eqref{eq:two-stage-row-threshold}. The first-order condition with respect to $M$ gives \eqref{eq:two-stage-corrected-map}.

  In practice, for each $k\neq1$, we select $\lambda_k$ separately by cross-validation within $\cD_{\factoridx{k,\mathrm U}}$. Within each training fold, we refit local PCA and solve \eqref{eq:two-stage-coefficient-objective}, holding the reference dimension $\hs$ and basis $\hGamma_1$ estimated from $\cD_{\factoridx{1,\mathrm U}}$ fixed. We then refit on all of $\cD_{\factoridx{k,\mathrm U}}$ using the selected $\lambda_k$. This procedure is described in Supplementary Section~\ref{sec:supp-simulation-training}.

\section{Simulation settings}
\label{sec:supp-simulation-settings}

\subsection{Data-generating process}
\label{sec:supp-simulation-dgp}

The $K=5$ sources have $p_k=500+100(k-1)$ covariates each, and the target has $p_0=1000$. In each dataset, $r=5$ latent factors generate the covariates through
  \begin{equation*}
    \bx_i^{\factoridx{k}}=B^{\factoridx{k}}\bff_i^{\factoridx{k}}+\bu_i^{\factoridx{k}},
    \qquad k=0,1,\ldots,K,
  \end{equation*}
  The source and target responses satisfy
  \begin{align*}
    y_i^{\factoridx{k}}&=\bbeta_k^\top g(\bff_i^{\factoridx{k}})+\epsilon_i^{\factoridx{k}}, \qquad k=1,\ldots,K, \\
    y_i^{\factoridx{0}}&=h(\bff^{\factoridx{0}}_i, g(\bff^{\factoridx{0}}_i)) + \epsilon_i^{\factoridx{0}},
  \end{align*}
  where $g$ contains $d=3$ shared nonlinear features,
  \begin{equation}
    g(\bff)=\bigl(f_1+\operatorname{sigmoid}(f_2),\ \sin(f_3),\ f_4f_5^2\bigr)^\top.
  \end{equation}
  In the \textbf{linearly shared} setting, the target mean is $h(\bff^{\factoridx{0}},g(\bff^{\factoridx{0}}))=\bbeta_0^\top g(\bff^{\factoridx{0}})$. In the \textbf{additive residual} setting, it is $h(\bff^{\factoridx{0}},g(\bff^{\factoridx{0}}))=\bbeta_0^\top g(\bff^{\factoridx{0}})+\cos(f_2^{\factoridx{0}})+f_5^{\factoridx{0}}$. We draw each source coefficient $\bbeta_k$ uniformly from the sphere with squared radius $0.3+0.3(k-1)/K$ and the target coefficient $\bbeta_0$ from the sphere with squared radius $0.6$.

The first $q=20$ covariates are anchors, with loadings $B^{\factoridx{k}}_{1:q,\cdot}=\BS+\Delta^{\factoridx{k}}$. We draw the entries of $\BS$ and all non-anchor loadings independently from $\mathcal U(-\sqrt{3},\sqrt{3})$. Source~1 is the reference, with $\Delta^{\factoridx{1}}=0$. In each other dataset, we independently select four anchor rows uniformly without replacement. The entries of $\Delta^{\factoridx{k}}$ in these rows are independently $+1$ or $-1$ with equal probability, and all remaining entries are zero.

To generate bounded, correlated factors with different scales across datasets, let $R_\rho=(\rho^{|a-b|})_{a,b=1}^r$ with $\rho=0.6$, let $L$ be its lower triangular Cholesky factor, and set $a_k=1+0.2k$ and $b=\sqrt{3}$. We generate mutually independent basic random variables and noise terms across observations, with
  \begin{equation}
    \begin{aligned}
      z_{ij}^{\factoridx{k}}&\overset{\mathrm{iid}}{\sim}\mathcal U(-1,1),
      &\bff_i^{\factoridx{k}}&=b a_k L\bz_i^{\factoridx{k}},
      &LL^\top&=R_\rho,\\
      u_{ij}^{\factoridx{k}}&\overset{\mathrm{iid}}{\sim}\mathcal U(-1,1),
      &\epsilon_i^{\factoridx{k}}&\sim\cN(0,0.25).
    \end{aligned}
  \end{equation}
  Thus $\Sigma_f^{\factoridx{k}}=a_k^2R_\rho$. The factor supports $b a_kL[-1,1]^r$ are nested, and the ratio of the target density to the $k$th source density on the target support is $a_k^r$. Hence the coverage requirement in Condition~\ref{ass:source-diversity-coverage} holds with $\kappa=(1+0.2K)^r=32$. Conditional on the loadings and regression coefficients, the covariate-only, labeled, and test samples are independent within each dataset.

\subsection{Factor estimation and network training}
\label{sec:supp-simulation-training}

\cblue{We use thresholds $a_{r,k}=a_s=0.1$ for every dataset.} We fit local PCA and carry out AFA using each dataset's covariate-only sample. For AFA, we solve \eqref{eq:two-stage-coefficient-objective} by L-BFGS-B and select $\lambda_k$ separately in each nonreference dataset by three-fold cross-validation over $50$ logarithmically spaced values in $[0.001,1]$. In each fold, we refit local PCA and re-estimate the AFA maps and loading deviations on the other two folds, keep the source-1 reference basis fixed, and \cblue{calculate} the squared reconstruction error of held-out anchors using both the shared loadings and the fitted deviations. We refit with the selected penalty on the full covariate-only sample and apply the source-based whitening transformation \eqref{eq:two-stage-whitening}. The PCA projections and anchor-based maps remain fixed during \cblue{network} training.

The shared network $G$ has four hidden layers of width $300$ and a linear output of dimension $\hat d=3$. We fit $G$ and a linear coefficient vector for each source end-to-end via stochastic gradient descent by minimizing \eqref{source empiricl loss}. The target network $H$ takes the target factor coordinates and their learned representation as inputs. It has two hidden layers of width $100$ and a scalar linear output. During target fitting, we freeze $\hat g$, including its batch-normalization statistics, and disable its dropout.

Both networks use batch normalization before each hidden ReLU activation, dropout with probability $0.2$ after it, and Adam with learning rate $10^{-3}$ and no weight decay. We reserve $20\%$ of each labeled sample for validation. Each source minibatch pools equal numbers of observations from the five sources, up to $64$ per source, so that batch normalization uses common statistics. Target minibatches contain at most $64$ observations. We train for at most $200$ epochs. After epoch $100$, we stop if validation loss fails to improve for ten consecutive epochs. We retain the checkpoint with the smallest validation loss over all completed epochs.

\section{\cblue{Sensitivity analysis}}
\label{sec:supp-sensitivity}
\subsection{Sensitivity to the number of anchors}
\label{sec:supp-anchor-count}

We evaluate AFA and AFA-TL with $q\in\{20,30,40,50,100\}$ anchors using the covariate dimensions and sample-size grids of Figure~\ref{fig:simulation_sample_size}. Source~1 is unperturbed. Each other dataset has five perturbed anchor rows, so $s_k/q=5/q$ falls from $25\%$ to $5\%$. For alignment, $n_{\factoridx{\mathrm U}}$ varies from $100$ to $2000$ unlabeled observations per source. For prediction, $n_0$ varies from $50$ to $1000$ target labels, with $500$ labels per source and $100$ unlabeled observations per dataset.

In Figure~\ref{fig:supp-anchor-count}, larger $q$ gives lower mean alignment MSE at every $n_{\factoridx{\mathrm U}}$, consistent with the $(s_k/q)\lambda_k$ term in Theorem~\ref{thm:uniform-alignment}. Increasing $q$ from $20$ to $100$ lowers alignment MSE from $0.0071$ to $0.0007$ at $n_{\factoridx{\mathrm U}}=100$ and from $0.0008$ to $0.0005$ at $n_{\factoridx{\mathrm U}}=2000$.

\begin{figure}[htbp]
  \centering
  \includegraphics[width=\textwidth]{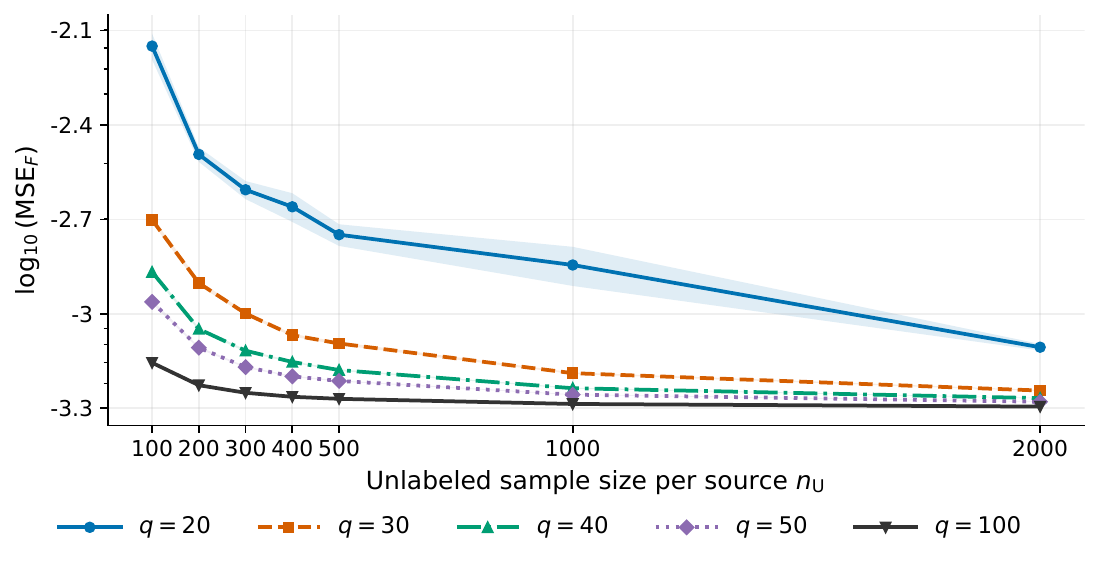}
  \caption{Mean source factor-alignment MSE for AFA by unlabeled sample size and anchor count $q$. Bands show one Monte Carlo standard error on either side of the mean over 100 replications.}
  \label{fig:supp-anchor-count}
\end{figure}

In Tables~\ref{tab:supp-anchor-count-shared} and~\ref{tab:supp-anchor-count-augmented}, mean target test MSE falls with $n_0$ for every $q$. \cblue{For linearly shared response, $q=100$ gives the lowest mean at all sample sizes, and for additive residual response, it gives the lowest mean at six of the seven sample sizes.}

\begin{table}[htbp]
  \centering
  \caption{Target test MSE of AFA-TL for the linearly shared response by labeled target sample size $n_0$ and anchor count $q$. Entries are means over 100 replications, with Monte Carlo standard errors in parentheses. Bold marks the smallest mean in each row.}
  \label{tab:supp-anchor-count-shared}
  \normalsize
  \setlength{\tabcolsep}{3pt}
\begin{tabular*}{\linewidth}{@{\extracolsep{\fill}}rccccc@{}}
\toprule
$n_0$ & $q=20$ & $q=30$ & $q=40$ & $q=50$ & $q=100$ \\
\midrule
50 & \makecell[c]{$0.4891$\\$(0.0201)$} & \makecell[c]{$0.4781$\\$(0.0160)$} & \makecell[c]{$0.4884$\\$(0.0193)$} & \makecell[c]{$0.4813$\\$(0.0175)$} & \makecell[c]{$\mathbf{0.4695}$\\$(0.0155)$} \\[3pt]
100 & \makecell[c]{$0.3779$\\$(0.0077)$} & \makecell[c]{$0.3760$\\$(0.0063)$} & \makecell[c]{$0.3887$\\$(0.0144)$} & \makecell[c]{$0.3762$\\$(0.0081)$} & \makecell[c]{$\mathbf{0.3595}$\\$(0.0052)$} \\[3pt]
200 & \makecell[c]{$0.3365$\\$(0.0054)$} & \makecell[c]{$0.3306$\\$(0.0033)$} & \makecell[c]{$0.3258$\\$(0.0027)$} & \makecell[c]{$0.3263$\\$(0.0029)$} & \makecell[c]{$\mathbf{0.3217}$\\$(0.0024)$} \\[3pt]
300 & \makecell[c]{$0.3171$\\$(0.0035)$} & \makecell[c]{$0.3127$\\$(0.0025)$} & \makecell[c]{$0.3113$\\$(0.0021)$} & \makecell[c]{$0.3124$\\$(0.0030)$} & \makecell[c]{$\mathbf{0.3107}$\\$(0.0023)$} \\[3pt]
400 & \makecell[c]{$0.3065$\\$(0.0028)$} & \makecell[c]{$0.3026$\\$(0.0022)$} & \makecell[c]{$0.3052$\\$(0.0020)$} & \makecell[c]{$0.3040$\\$(0.0021)$} & \makecell[c]{$\mathbf{0.3001}$\\$(0.0019)$} \\[3pt]
500 & \makecell[c]{$0.3010$\\$(0.0028)$} & \makecell[c]{$0.2978$\\$(0.0021)$} & \makecell[c]{$0.3000$\\$(0.0018)$} & \makecell[c]{$0.3006$\\$(0.0023)$} & \makecell[c]{$\mathbf{0.2971}$\\$(0.0022)$} \\[3pt]
1000 & \makecell[c]{$0.2885$\\$(0.0018)$} & \makecell[c]{$0.2858$\\$(0.0017)$} & \makecell[c]{$0.2871$\\$(0.0015)$} & \makecell[c]{$0.2859$\\$(0.0017)$} & \makecell[c]{$\mathbf{0.2851}$\\$(0.0017)$} \\[3pt]
\bottomrule
\end{tabular*}
\end{table}

\begin{table}[htbp]
  \centering
  \caption{Target test MSE of AFA-TL for the response with additive residual $\cos(f_2^{\factoridx{0}})+f_5^{\factoridx{0}}$ by labeled target sample size $n_0$ and anchor count $q$. Entries are means over 100 replications, with Monte Carlo standard errors in parentheses. Bold marks the smallest mean in each row.}
  \label{tab:supp-anchor-count-augmented}
  \normalsize
  \setlength{\tabcolsep}{3pt}
\begin{tabular*}{\linewidth}{@{\extracolsep{\fill}}rccccc@{}}
\toprule
$n_0$ & $q=20$ & $q=30$ & $q=40$ & $q=50$ & $q=100$ \\
\midrule
50 & \makecell[c]{$0.6921$\\$(0.0263)$} & \makecell[c]{$0.7259$\\$(0.0533)$} & \makecell[c]{$0.7613$\\$(0.0443)$} & \makecell[c]{$\mathbf{0.6834}$\\$(0.0238)$} & \makecell[c]{$0.6944$\\$(0.0272)$} \\[3pt]
100 & \makecell[c]{$0.4810$\\$(0.0113)$} & \makecell[c]{$0.4918$\\$(0.0150)$} & \makecell[c]{$0.4655$\\$(0.0067)$} & \makecell[c]{$0.4651$\\$(0.0096)$} & \makecell[c]{$\mathbf{0.4527}$\\$(0.0065)$} \\[3pt]
200 & \makecell[c]{$0.3878$\\$(0.0047)$} & \makecell[c]{$0.3813$\\$(0.0036)$} & \makecell[c]{$0.3785$\\$(0.0028)$} & \makecell[c]{$0.3813$\\$(0.0041)$} & \makecell[c]{$\mathbf{0.3782}$\\$(0.0043)$} \\[3pt]
300 & \makecell[c]{$0.3528$\\$(0.0035)$} & \makecell[c]{$0.3510$\\$(0.0030)$} & \makecell[c]{$0.3515$\\$(0.0036)$} & \makecell[c]{$0.3521$\\$(0.0030)$} & \makecell[c]{$\mathbf{0.3465}$\\$(0.0029)$} \\[3pt]
400 & \makecell[c]{$0.3365$\\$(0.0029)$} & \makecell[c]{$0.3350$\\$(0.0024)$} & \makecell[c]{$0.3360$\\$(0.0025)$} & \makecell[c]{$0.3367$\\$(0.0024)$} & \makecell[c]{$\mathbf{0.3331}$\\$(0.0027)$} \\[3pt]
500 & \makecell[c]{$0.3276$\\$(0.0028)$} & \makecell[c]{$0.3244$\\$(0.0023)$} & \makecell[c]{$0.3241$\\$(0.0020)$} & \makecell[c]{$0.3255$\\$(0.0022)$} & \makecell[c]{$\mathbf{0.3225}$\\$(0.0022)$} \\[3pt]
1000 & \makecell[c]{$0.3054$\\$(0.0018)$} & \makecell[c]{$0.3009$\\$(0.0017)$} & \makecell[c]{$0.3025$\\$(0.0017)$} & \makecell[c]{$0.3019$\\$(0.0017)$} & \makecell[c]{$\mathbf{0.2998}$\\$(0.0015)$} \\[3pt]
\bottomrule
\end{tabular*}
\end{table}

\subsection{\cblue{Sensitivity to the representation dimension}}
\label{sec:supp-representation-dimension}

\cblue{To test the sensitivity of AFA-TL to the representation dimension $\hat d$, we vary the fitted representation dimension over $\hat d\in\{1,2,3,4,5,10\}$ while the true shared feature dimension remains $d=3$. The source network has $\hat d$ outputs, and the target network receives $5+\hat d$ inputs. The other settings remain those of Section~\ref{sec:supp-simulation-training}.}

Tables~\ref{tab:supp-representation-dimension-shared} and~\ref{tab:supp-representation-dimension-augmented} show that $\hat d=1$ gives the largest mean MSE at every sample size in both response settings. At $n_0=50$, it gives $0.6268$ versus $0.4837$ for $\hat d=3$ in the linearly shared setting, and $0.7646$ versus $0.6938$ in the additive-residual setting. The choices $\hat d=2,3,4,5,10$ perform more similarly. At $n_0=1000$, the means for $\hat d\geq3$ range from $0.2864$ to $0.2881$ and from $0.3032$ to $0.3042$, respectively. This stability under overestimation is consistent with the unchanged rate orders for fixed $\hat d\geq d$ discussed in Section~\ref{sec: discussin}.

\begingroup
\color{blue}
\begin{table}[htbp]
  \centering
  \caption{Target test MSE of AFA-TL for the linearly shared response by labeled target sample size $n_0$ and representation dimension $\hat d$. Entries are means over 100 common replications, with Monte Carlo standard errors in parentheses. Bold marks the smallest mean in each row.}
  \label{tab:supp-representation-dimension-shared}
  \normalsize
  \setlength{\tabcolsep}{2pt}
\begin{tabular*}{\linewidth}{@{\extracolsep{\fill}}r@{\hspace{6pt}}cccccc@{}}
\toprule
$n_0$ & $\hat d=1$ & $\hat d=2$ & $\hat d=3$ & $\hat d=4$ & $\hat d=5$ & $\hat d=10$ \\
\midrule
50 & \makecell[c]{$0.6268$\\$(0.0377)$} & \makecell[c]{$0.4933$\\$(0.0187)$} & \makecell[c]{$0.4837$\\$(0.0196)$} & \makecell[c]{$0.4914$\\$(0.0247)$} & \makecell[c]{$\mathbf{0.4756}$\\$(0.0200)$} & \makecell[c]{$0.4801$\\$(0.0165)$} \\[3pt]
100 & \makecell[c]{$0.4752$\\$(0.0231)$} & \makecell[c]{$0.3776$\\$(0.0062)$} & \makecell[c]{$0.3762$\\$(0.0068)$} & \makecell[c]{$0.3724$\\$(0.0063)$} & \makecell[c]{$\mathbf{0.3682}$\\$(0.0062)$} & \makecell[c]{$0.3733$\\$(0.0069)$} \\[3pt]
200 & \makecell[c]{$0.3868$\\$(0.0127)$} & \makecell[c]{$0.3378$\\$(0.0040)$} & \makecell[c]{$0.3316$\\$(0.0042)$} & \makecell[c]{$0.3313$\\$(0.0046)$} & \makecell[c]{$\mathbf{0.3289}$\\$(0.0036)$} & \makecell[c]{$0.3320$\\$(0.0039)$} \\[3pt]
300 & \makecell[c]{$0.3486$\\$(0.0076)$} & \makecell[c]{$0.3189$\\$(0.0029)$} & \makecell[c]{$0.3149$\\$(0.0027)$} & \makecell[c]{$0.3156$\\$(0.0031)$} & \makecell[c]{$0.3155$\\$(0.0027)$} & \makecell[c]{$\mathbf{0.3126}$\\$(0.0024)$} \\[3pt]
400 & \makecell[c]{$0.3352$\\$(0.0061)$} & \makecell[c]{$0.3078$\\$(0.0024)$} & \makecell[c]{$0.3044$\\$(0.0022)$} & \makecell[c]{$0.3048$\\$(0.0021)$} & \makecell[c]{$\mathbf{0.3028}$\\$(0.0022)$} & \makecell[c]{$0.3045$\\$(0.0025)$} \\[3pt]
500 & \makecell[c]{$0.3241$\\$(0.0053)$} & \makecell[c]{$0.3002$\\$(0.0022)$} & \makecell[c]{$0.2984$\\$(0.0022)$} & \makecell[c]{$0.2990$\\$(0.0023)$} & \makecell[c]{$\mathbf{0.2978}$\\$(0.0021)$} & \makecell[c]{$0.2994$\\$(0.0024)$} \\[3pt]
1000 & \makecell[c]{$0.3023$\\$(0.0034)$} & \makecell[c]{$0.2896$\\$(0.0018)$} & \makecell[c]{$0.2881$\\$(0.0017)$} & \makecell[c]{$0.2878$\\$(0.0016)$} & \makecell[c]{$\mathbf{0.2864}$\\$(0.0017)$} & \makecell[c]{$0.2881$\\$(0.0016)$} \\[3pt]
\bottomrule
\end{tabular*}
\end{table}

\begin{table}[htbp]
  \centering
  \caption{Target test MSE of AFA-TL for the response with additive residual $\cos(f_2^{(0)})+f_5^{(0)}$ by labeled target sample size $n_0$ and representation dimension $\hat d$. Entries are means over 100 common replications, with Monte Carlo standard errors in parentheses. Bold marks the smallest mean in each row.}
  \label{tab:supp-representation-dimension-augmented}
  \normalsize
  \setlength{\tabcolsep}{2pt}
\begin{tabular*}{\linewidth}{@{\extracolsep{\fill}}r@{\hspace{6pt}}cccccc@{}}
\toprule
$n_0$ & $\hat d=1$ & $\hat d=2$ & $\hat d=3$ & $\hat d=4$ & $\hat d=5$ & $\hat d=10$ \\
\midrule
50 & \makecell[c]{$0.7646$\\$(0.0327)$} & \makecell[c]{$0.6913$\\$(0.0234)$} & \makecell[c]{$0.6938$\\$(0.0292)$} & \makecell[c]{$0.6906$\\$(0.0207)$} & \makecell[c]{$\mathbf{0.6582}$\\$(0.0174)$} & \makecell[c]{$0.6828$\\$(0.0215)$} \\[3pt]
100 & \makecell[c]{$0.5451$\\$(0.0215)$} & \makecell[c]{$0.4824$\\$(0.0099)$} & \makecell[c]{$0.4791$\\$(0.0094)$} & \makecell[c]{$0.4739$\\$(0.0070)$} & \makecell[c]{$0.4660$\\$(0.0075)$} & \makecell[c]{$\mathbf{0.4637}$\\$(0.0069)$} \\[3pt]
200 & \makecell[c]{$0.4217$\\$(0.0108)$} & \makecell[c]{$0.3864$\\$(0.0040)$} & \makecell[c]{$\mathbf{0.3807}$\\$(0.0038)$} & \makecell[c]{$0.3852$\\$(0.0039)$} & \makecell[c]{$0.3823$\\$(0.0038)$} & \makecell[c]{$0.3815$\\$(0.0039)$} \\[3pt]
300 & \makecell[c]{$0.3767$\\$(0.0069)$} & \makecell[c]{$0.3552$\\$(0.0034)$} & \makecell[c]{$0.3519$\\$(0.0030)$} & \makecell[c]{$0.3540$\\$(0.0028)$} & \makecell[c]{$0.3542$\\$(0.0030)$} & \makecell[c]{$\mathbf{0.3504}$\\$(0.0026)$} \\[3pt]
400 & \makecell[c]{$0.3580$\\$(0.0055)$} & \makecell[c]{$0.3373$\\$(0.0026)$} & \makecell[c]{$0.3362$\\$(0.0025)$} & \makecell[c]{$\mathbf{0.3357}$\\$(0.0023)$} & \makecell[c]{$0.3368$\\$(0.0027)$} & \makecell[c]{$0.3380$\\$(0.0027)$} \\[3pt]
500 & \makecell[c]{$0.3423$\\$(0.0048)$} & \makecell[c]{$0.3265$\\$(0.0023)$} & \makecell[c]{$0.3259$\\$(0.0022)$} & \makecell[c]{$\mathbf{0.3242}$\\$(0.0021)$} & \makecell[c]{$0.3267$\\$(0.0021)$} & \makecell[c]{$0.3258$\\$(0.0023)$} \\[3pt]
1000 & \makecell[c]{$0.3168$\\$(0.0033)$} & \makecell[c]{$0.3040$\\$(0.0017)$} & \makecell[c]{$\mathbf{0.3032}$\\$(0.0015)$} & \makecell[c]{$0.3041$\\$(0.0016)$} & \makecell[c]{$0.3042$\\$(0.0017)$} & \makecell[c]{$0.3042$\\$(0.0015)$} \\[3pt]
\bottomrule
\end{tabular*}
\end{table}
\endgroup

\clearpage
\begingroup
\small
\setlength{\bibsep}{0pt}
\renewcommand{\baselinestretch}{1.70}\selectfont
\putbib[citation]
\endgroup
\end{bibunit}

\clearpage
\endgroup 

\begin{thebibliography}{39}
\providecommand{\natexlab}[1]{#1}
\providecommand{\url}[1]{\texttt{#1}}
\expandafter\ifx\csname urlstyle\endcsname\relax
  \providecommand{\doi}[1]{doi: #1}\else
  \providecommand{\doi}{doi: \begingroup \urlstyle{rm}\Url}\fi

\bibitem[Asparouhov and Muthén(2014)]{asparouhov2014alignment}
T.~Asparouhov and B.~Muthén.
\newblock Multiple-group factor analysis alignment.
\newblock \emph{Struct. Equ. Model.}, 21\penalty0 (4):\penalty0 495--508, 2014.

\bibitem[Bai(2003)]{bai2003inferential}
J.~Bai.
\newblock Inferential theory for factor models of large dimensions.
\newblock \emph{Econometrica}, 71\penalty0 (1):\penalty0 135--171, 2003.

\bibitem[Bai and Ng(2008)]{bai2008forecasting}
J.~Bai and S.~Ng.
\newblock Forecasting economic time series using targeted predictors.
\newblock \emph{J. Econom.}, 146\penalty0 (2):\penalty0 304--317, 2008.

\bibitem[Bai et~al.(2020)Bai, Han, and Shi]{BAI2020}
J.~Bai, X.~Han, and Y.~Shi.
\newblock Estimation and inference of change points in high-dimensional factor models.
\newblock \emph{J. Econom.}, 219\penalty0 (1):\penalty0 66--100, 2020.

\bibitem[Bastani(2020)]{bastani2021predicting}
H.~Bastani.
\newblock Predicting with proxies: Transfer learning in high dimension.
\newblock \emph{Manag. Sci.}, 67\penalty0 (5):\penalty0 2964--2984, 2020.

\bibitem[Bellot and van~der Schaar(2019)]{bellot2019boosting}
A.~Bellot and M.~van~der Schaar.
\newblock Boosting transfer learning with survival data from heterogeneous domains.
\newblock In \emph{AISTATS}, volume~89, pages 57--65, 2019.

\bibitem[Bishop and Yu(2014)]{bishop2014completion}
W.~E. Bishop and B.~M. Yu.
\newblock Deterministic symmetric positive semidefinite matrix completion.
\newblock In \emph{NeurIPS}, volume~27, 2014.

\bibitem[Cai et~al.(2022)Cai, Liu, and Xia]{cai2022individual}
T.~Cai, M.~Liu, and Y.~Xia.
\newblock Individual data protected integrative regression analysis of high-dimensional heterogeneous data.
\newblock \emph{J. Am. Stat. Assoc.}, 117\penalty0 (540):\penalty0 2105--2119, 2022.

\bibitem[Cai and Wei(2021)]{cai2021transfer}
T.~T. Cai and H.~Wei.
\newblock Transfer learning for nonparametric classification: Minimax rate and adaptive classifier.
\newblock \emph{Ann. Stat.}, 49\penalty0 (1):\penalty0 100 -- 128, 2021.

\bibitem[Chai et~al.(2026)Chai, Fan, Gao, and Yin]{chai2026fine}
J.~Chai, J.~Fan, C.~Gao, and Q.~Yin.
\newblock Smart fine-tuning factor augmented neural lasso.
\newblock \emph{arXiv preprint arXiv: 2604.12288}, 2026.

\bibitem[Fan and Gu(2024)]{fan2024factor}
J.~Fan and Y.~Gu.
\newblock Factor augmented sparse throughput deep relu neural networks for high dimensional regression.
\newblock \emph{J. Am. Stat. Assoc.}, 119\penalty0 (548):\penalty0 2680--2694, 2024.

\bibitem[Fan et~al.(2017)Fan, Xue, and Yao]{fan2017sufficient}
J.~Fan, L.~Xue, and J.~Yao.
\newblock Sufficient forecasting using factor models.
\newblock \emph{J. Econom.}, 201\penalty0 (2):\penalty0 292--306, 2017.

\bibitem[Feng et~al.(2018)Feng, Jiang, Hannig, and Marron]{feng2018ajive}
Q.~Feng, M.~Jiang, J.~Hannig, and J.~Marron.
\newblock Angle-based joint and individual variation explained.
\newblock \emph{J. Multivar. Anal.}, 166:\penalty0 241--265, 2018.

\bibitem[Fu and Jiang(2026)]{fu2025transfer}
B.~Fu and D.~Jiang.
\newblock Transfer learning for high-dimensional factor-augmented sparse linear model.
\newblock \emph{arXiv preprint arXiv:2511.12435}, 2026.

\bibitem[Gentner et~al.(2003)Gentner, Loewenstein, and Thompson]{gentner2003learning}
D.~Gentner, J.~Loewenstein, and L.~Thompson.
\newblock Learning and transfer: A general role for analogical encoding.
\newblock \emph{J. Educ. Psychol.}, 95:\penalty0 393--408, 2003.

\bibitem[Gick and Holyoak(1983)]{gick1983schema}
M.~L. Gick and K.~J. Holyoak.
\newblock Schema induction and analogical transfer.
\newblock \emph{Cogn. Psychol.}, 15\penalty0 (1):\penalty0 1--38, 1983.

\bibitem[Gu et~al.(2026)Gu, Liao, and Cai]{gu2026unveiling}
Y.~Gu, K.~Liao, and T.~Cai.
\newblock Unveiling invariant and transferable latent factors across heterogeneous environments via atlas.
\newblock \emph{arXiv preprint arXiv: 2607.18209}, 2026.

\bibitem[Hallin and Liška(2007)]{HallinLiska2007}
M.~Hallin and R.~Liška.
\newblock Determining the number of factors in the general dynamic factor model.
\newblock \emph{J. Am. Stat. Assoc.}, 102\penalty0 (478):\penalty0 603--617, 2007.

\bibitem[He et~al.(2024)He, Liu, Zhang, and Huang]{he2024representation}
B.~He, H.~Liu, X.~Zhang, and J.~Huang.
\newblock Representation transfer learning for semiparametric regression.
\newblock \emph{arXiv preprint arXiv:2406.13197}, 2024.

\bibitem[Jiao et~al.(2025)Jiao, Lin, Luo, and Yang]{jiao2024deep}
Y.~Jiao, H.~Lin, Y.~Luo, and J.~Z. Yang.
\newblock Deep transfer learning: Model framework and error analysis.
\newblock \emph{arXiv preprint arXiv:2410.09383}, 2025.

\bibitem[Kohler and Langer(2021)]{kohler2021}
M.~Kohler and S.~Langer.
\newblock On the rate of convergence of fully connected deep neural network regression estimates.
\newblock \emph{Ann. Stat.}, 49\penalty0 (4):\penalty0 2231 -- 2249, 2021.

\bibitem[Kose et~al.(2003)Kose, Otrok, and Whiteman]{kose2003international}
M.~A. Kose, C.~Otrok, and C.~H. Whiteman.
\newblock International business cycles: World, region, and country-specific factors.
\newblock \emph{Am. Econ. Rev.}, 93\penalty0 (4):\penalty0 1216–1239, 2003.

\bibitem[Li et~al.(2022)Li, Cai, and Li]{li2022transfer}
S.~Li, T.~T. Cai, and H.~Li.
\newblock Transfer learning for high-dimensional linear regression: Prediction, estimation and minimax optimality.
\newblock \emph{J. R. Stat. Soc. Ser. B}, 84\penalty0 (1):\penalty0 149--173, 2022.

\bibitem[Li et~al.(2023)Li, Cai, and Li]{li2023transfer}
S.~Li, T.~T. Cai, and H.~Li.
\newblock Transfer learning in large-scale gaussian graphical models with false discovery rate control.
\newblock \emph{J. Am. Stat. Assoc.}, 118\penalty0 (543):\penalty0 2171--2183, 2023.

\bibitem[Lock et~al.(2013)Lock, Hoadley, Marron, and Nobel]{lock2013jive}
E.~F. Lock, K.~A. Hoadley, J.~S. Marron, and A.~B. Nobel.
\newblock Joint and individual variation explained ({JIVE}) for integrated analysis of multiple data types.
\newblock \emph{Ann. Appl. Stat.}, 7\penalty0 (1):\penalty0 523--542, 2013.

\bibitem[Lu et~al.(2015)Lu, Behbood, Hao, Zuo, Xue, and Zhang]{lu2015transfer}
J.~Lu, V.~Behbood, P.~Hao, H.~Zuo, S.~Xue, and G.~Zhang.
\newblock Transfer learning using computational intelligence: A survey.
\newblock \emph{Knowl.-Based Syst.}, 80:\penalty0 14--23, 2015.

\bibitem[Marcellino et~al.(2003)Marcellino, Stock, and Watson]{marcellino2003macroeconomic}
M.~Marcellino, J.~H. Stock, and M.~W. Watson.
\newblock Macroeconomic forecasting in the euro area: Country specific versus area-wide information.
\newblock \emph{Eur. Econ. Rev.}, 47\penalty0 (1):\penalty0 1--18, 2003.

\bibitem[Negahban et~al.(2012)Negahban, Ravikumar, Wainwright, and Yu]{negahban2012unified}
S.~N. Negahban, P.~Ravikumar, M.~J. Wainwright, and B.~Yu.
\newblock A unified framework for high-dimensional analysis of $m$-estimators with decomposable regularizers.
\newblock \emph{Stat. Sci.}, 27\penalty0 (4):\penalty0 538 -- 557, 2012.

\bibitem[Qin et~al.(2025)Qin, Xie, Li, and Bai]{qin2025adaptive}
C.~Qin, J.~Xie, T.~Li, and Y.~Bai.
\newblock An adaptive transfer learning framework for functional classification.
\newblock \emph{J. Am. Stat. Assoc.}, 120\penalty0 (550):\penalty0 1201--1213, 2025.

\bibitem[Redmond(2002)]{redmond2002communities}
M.~Redmond.
\newblock {Communities and Crime}.
\newblock UCI Machine Learning Repository, 2002.
\newblock {DOI}: https://doi.org/10.24432/C53W3X.

\bibitem[Schmidt-Hieber(2020)]{Schmidt2020}
J.~Schmidt-Hieber.
\newblock Nonparametric regression using deep neural networks with relu activation function.
\newblock \emph{Ann. Stat.}, 48\penalty0 (4):\penalty0 1875 -- 1897, 2020.

\bibitem[She and Chen(2017)]{she2017robust}
Y.~She and K.~Chen.
\newblock Robust reduced-rank regression.
\newblock \emph{Biometrika}, 104\penalty0 (3):\penalty0 633--647, 2017.

\bibitem[Shuo~Liu(2024)]{liu2024unified}
S.~Shuo~Liu.
\newblock Unified transfer learning in high-dimensional linear regression.
\newblock In \emph{AISTATS}, volume 238, pages 1036--1044, 2024.

\bibitem[Stock and Watson(2002)]{stock2002forecasting}
J.~H. Stock and M.~W. Watson.
\newblock Forecasting using principal components from a large number of predictors.
\newblock \emph{J. Am. Stat. Assoc.}, 97\penalty0 (460):\penalty0 1167--1179, 2002.

\bibitem[Tian and Feng(2023)]{tian2023transfer}
Y.~Tian and Y.~Feng.
\newblock Transfer learning under high-dimensional generalized linear models.
\newblock \emph{J. Am. Stat. Assoc.}, 118\penalty0 (544):\penalty0 2684--2697, 2023.

\bibitem[Torrey and Shavlik(2010)]{torrey2010transfer}
L.~Torrey and J.~Shavlik.
\newblock Transfer learning.
\newblock In \emph{Handbook of research on machine learning applications and trends: algorithms, methods, and techniques}, pages 242--264. IGI Global Scientific Publishing, 2010.

\bibitem[Tripuraneni et~al.(2020)Tripuraneni, Jordan, and Jin]{tripuraneni2020theory}
N.~Tripuraneni, M.~Jordan, and C.~Jin.
\newblock On the theory of transfer learning: The importance of task diversity.
\newblock In \emph{NeurIPS}, volume~33, pages 7852--7862, 2020.

\bibitem[Zheng and Tang(2026)]{zheng2026chain}
R.~Zheng and M.~Tang.
\newblock Chain-linked multiple matrix integration via embedding alignment.
\newblock \emph{J. Am. Stat. Assoc.}, 121\penalty0 (554):\penalty0 1256--1268, 2026.

\bibitem[Zhou et~al.(2023)Zhou, Cai, and Lu]{zhou2023multisource}
D.~Zhou, T.~Cai, and J.~Lu.
\newblock Multi-source learning via completion of block-wise overlapping noisy matrices.
\newblock \emph{J. Mach. Learn. Res.}, 24\penalty0 (221):\penalty0 1--43, 2023.

\end{thebibliography}


\begin{thebibliography}{7}
\providecommand{\natexlab}[1]{#1}
\providecommand{\url}[1]{\texttt{#1}}
\expandafter\ifx\csname urlstyle\endcsname\relax
  \providecommand{\doi}[1]{doi: #1}\else
  \providecommand{\doi}{doi: \begingroup \urlstyle{rm}\Url}\fi

\bibitem[Chai et~al.(2026)Chai, Fan, Gao, and Yin]{chai2026fine}
J.~Chai, J.~Fan, C.~Gao, and Q.~Yin.
\newblock Smart fine-tuning factor augmented neural lasso.
\newblock \emph{arXiv preprint arXiv: 2604.12288}, 2026.

\bibitem[Fan and Gu(2024)]{fan2024factor}
J.~Fan and Y.~Gu.
\newblock Factor augmented sparse throughput deep relu neural networks for high dimensional regression.
\newblock \emph{J. Am. Stat. Assoc.}, 119\penalty0 (548):\penalty0 2680--2694, 2024.

\bibitem[Fan et~al.(2019)Fan, Wang, Wang, and Zhu]{fan2019distributed}
J.~Fan, D.~Wang, K.~Wang, and Z.~Zhu.
\newblock Distributed estimation of principal eigenspaces.
\newblock \emph{Ann. Stat.}, 47\penalty0 (6):\penalty0 3009 -- 3031, 2019.

\bibitem[Fan et~al.(2024)Fan, Gu, and Zhou]{fan2024noise}
J.~Fan, Y.~Gu, and W.-X. Zhou.
\newblock How do noise tails impact on deep relu networks?
\newblock \emph{Ann. Stat.}, 52\penalty0 (4):\penalty0 1845 -- 1871, 2024.

\bibitem[Mateos and Giannakis(2012)]{mateos2012robust}
G.~Mateos and G.~B. Giannakis.
\newblock Robust pca as bilinear decomposition with outlier-sparsity regularization.
\newblock \emph{IEEE Trans. Signal Process.}, 60\penalty0 (10):\penalty0 5176--5190, 2012.

\bibitem[Negahban et~al.(2012)Negahban, Ravikumar, Wainwright, and Yu]{negahban2012unified}
S.~N. Negahban, P.~Ravikumar, M.~J. Wainwright, and B.~Yu.
\newblock A unified framework for high-dimensional analysis of $m$-estimators with decomposable regularizers.
\newblock \emph{Stat. Sci.}, 27\penalty0 (4):\penalty0 538 -- 557, 2012.

\bibitem[She and Chen(2017)]{she2017robust}
Y.~She and K.~Chen.
\newblock Robust reduced-rank regression.
\newblock \emph{Biometrika}, 104\penalty0 (3):\penalty0 633--647, 2017.

\end{thebibliography}
\end{document}